\pdfoutput=1
\documentclass[10pt,twocolumn,letterpaper]{article}

\usepackage[pagenumbers]{cvpr}

\input{preamble}
\setkeys{Gin}{draft=false}

\usepackage{mathtools}
\usepackage{multirow}
\usepackage{tabularx}
\usepackage{stfloats}
\extrafloats{48}

\definecolor{cvprblue}{rgb}{0.21,0.49,0.74}
\PassOptionsToPackage{hyphens}{url}
\usepackage[pagebackref,breaklinks,colorlinks,allcolors=cvprblue,hypertexnames=false]{hyperref}
\hypersetup{
  pdftitle={Proxy2Policy: From a Single Image to Robot Policies via a Proxy Scene},
  pdfauthor={Aoxiang Gu, Wenlong Dong, Chao Tang, Dehao Huang, Guangcheng Chen, Zhitian Chen, Yanci Wen, Bolin Zou, Hong Zhang}
}

\newcommand{\method}{Proxy2Policy}

\newcolumntype{Y}{>{\raggedright\arraybackslash}X}

\title{Proxy2Policy: From a Single Image to Robot Policies via a Proxy Scene}

\author{
Aoxiang Gu$^{1}$, Wenlong Dong$^{1}$, Chao Tang$^{2}$, Dehao Huang$^{1}$, Guangcheng Chen$^{1}$,\\
Zhitian Chen$^{1}$, Yanci Wen$^{1}$, Bolin Zou$^{1}$, Hong Zhang$^{1}$\\[4pt]
$^{1}$Southern University of Science and Technology \qquad $^{2}$Samsung Robotics eXperience
}

\begin{document}
\raggedbottom
\twocolumn[{\renewcommand\twocolumn[1][]{#1}\maketitle
\vspace*{-24pt}
\begin{center}
\centering
\captionsetup{type=figure}
\includegraphics[width=\textwidth]{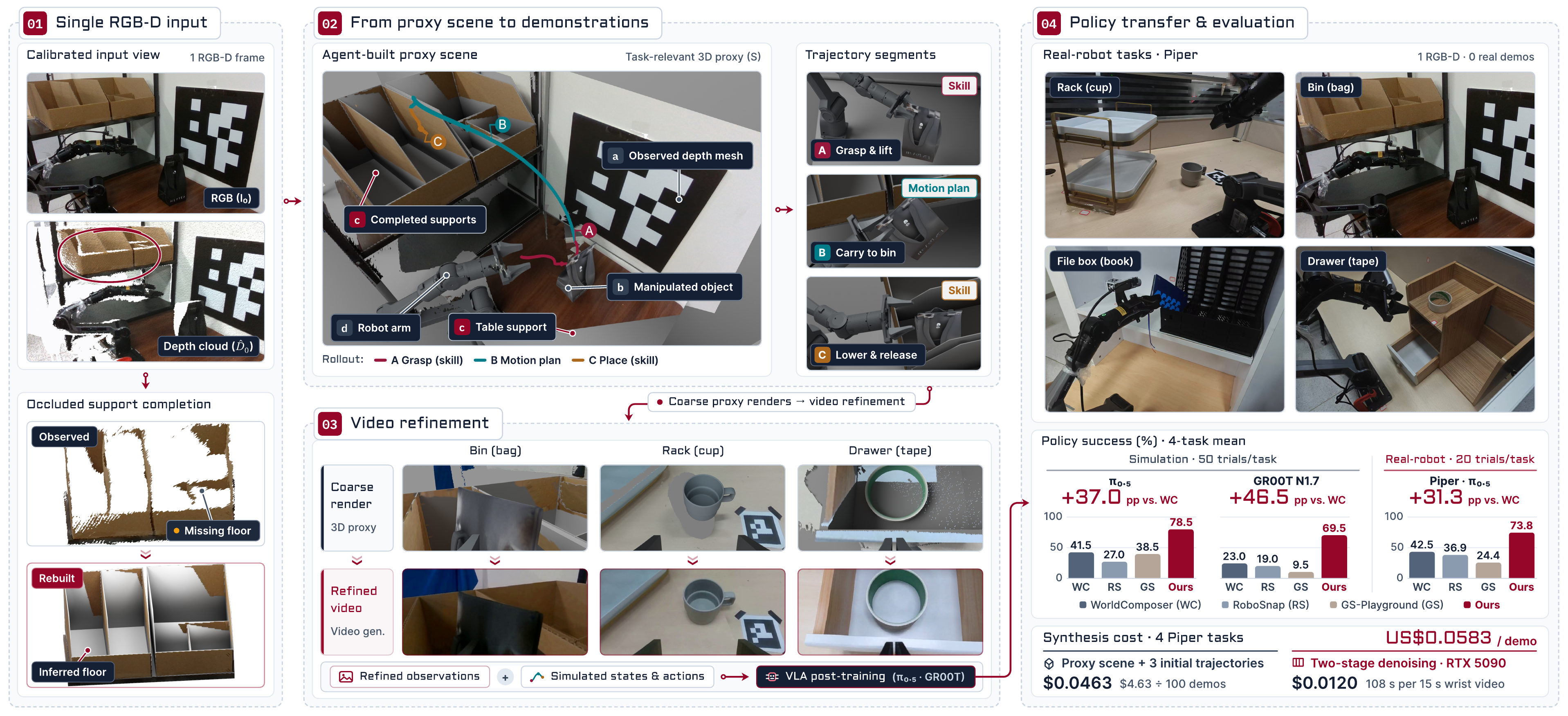}\par
\captionof{figure}{\textbf{\method{} overview.}
\textbf{(01)}~From a single RGB-D frame, \method{} decouples trajectories from observations: trajectories come from a simple 3D proxy completing occluded supports, and observations from video generation.
\textbf{(02)}~VLM agents refine the proxy~$\mathcal{S}$ (\textbf{a--d}) until simulation succeeds, then chain object-centric skills (\textbf{A, C}) via motion planning (\textbf{B}).
\textbf{(03)}~Video refinement turns coarse proxy renderings into high-fidelity, action-aligned videos for VLA post-training.
\textbf{(04)}~Without real demonstrations, \method{} outperforms WorldComposer (WC) by over 37 points in simulation on two VLA policies and reaches 73.8\% success on four real-world Piper tasks.}
\label{fig:problem}
\end{center}
\vspace*{-6pt}
}]
\begin{abstract}
Synthesizing demonstrations in reconstructed scenes reduces costly manual data collection for robot policy learning.
For scalable deployment, we study demonstration synthesis from a single RGB-D image.
However, effective demonstration synthesis requires both reliable physical interaction for trajectory generation and high-fidelity visual rendering for policy learning. Existing methods use one reconstructed scene for both, which a single view cannot faithfully recover.
We propose \textbf{Proxy2Policy} to decouple them: trajectories from a simplified 3D proxy, visual observations from video generation. It \textbf{(1)~constructs a proxy scene}, where VLM agents model task-relevant geometry until simulated trials succeed; \textbf{(2)~augments manipulation trajectories}, where object-centric skills from successful trials are transferred to new layouts and connected via motion planning; and~\textbf{(3)~generates observations}, where the video generation model turns coarse proxy renderings along these trajectories into high-fidelity observations.
For trajectories, our proxy scenes reach 99.0\% replay success in simulation (vs.\ at most 64.5\% for single-view baselines).
For observations, our video generation halves perceptual error (LPIPS 0.23 vs.\ 0.46), and with trajectories fixed, policies trained on these observations outperform the best baseline by 37.0 ($\pi_{0.5}$) and 46.5 (GR00T N1.7) points in simulation.
For real-robot deployment, policies trained on our full demonstrations reach 73.8\% mean success on four tasks, $1.7\times$ the best baseline (42.5\%).
\end{abstract}

\section{Introduction}
\label{sec:intro}
Pretrained vision-language-action (VLA) policies such as $\pi_{0.5}$~\cite{physicalintelligence2025pi05} and GR00T N1.7~\cite{nvidia2025gr00tn1,nvidia2026gr00tn17} generalize across objects and scenes, yet reliable deployment in a target workspace still demands post-training via supervised fine-tuning~\cite{kim2025oft} or online reinforcement learning~\cite{physicalintelligence2025pistar06,xu2026rltoken}, which remains costly on physical robots due to extensive interaction, human intervention, and resets~\cite{khazatsky2024droid,fu2024mobilealoha,luo2025hilserl,chen2025conrft}.
Real-to-Sim-to-Real (R2S2R) pipelines shift this burden by reconstructing a target scene in simulation and synthesizing post-training demonstrations within it~\cite{torne2024rialto,han2025re3sim,lu2026worldcomposer,zhang2026robosnap,ranawaka2026simfoundry}; to scale deployment without per-scene multi-view scans, we study how to synthesize demonstrations from one RGB-D image.
Demonstrations require reliable physical interactions to generate trajectories and high-fidelity observations to train policies.

Existing single- and limited-view R2S2R methods~\cite{zhao2025rola,gu2025igen,zhang2026robosnap,lu2026worldcomposer,ranawaka2026simfoundry} use one scene representation for both, which a single view cannot faithfully recover beyond open tabletops.
Physically, realistic workspaces contain multilevel, articulated structures such as shelves, cabinets, and drawers: their occluded supports and interiors are missing from the input view, and their visible parts are fused into static meshes without joints, so trajectories that place objects inside or open these structures cannot be generated.
Visually, the policy camera moves away from the capture pose: methods that animate only the foreground over the input image~\cite{li2024simplerenv,fang2025rebot,zhao2025rola} distort once the viewpoint shifts, while sparse-view 3D reconstructions~\cite{gsplayground2026code,lu2026worldcomposer,zhang2026robosnap,ranawaka2026simfoundry} hold up nearby but produce holes, blur, and floaters as the camera moves away.
Geometric errors corrupt trajectories and rendering artifacts degrade observations, limiting real-world policy success.

To address this, we propose \textbf{\method{}}, a three-stage pipeline that decouples physical simulation for trajectory generation from visual synthesis for policy learning (Fig.~\ref{fig:problem}): a simplified 3D proxy scene supports physical interaction, while a generative video model synthesizes high-fidelity observations.
Given the RGB-D image and a task instruction, it \textbf{(1)~constructs a proxy scene}, where VLM agents keep the raw depth as background and model only task-relevant geometry, such as manipulated objects~\cite{chen2026sam3d}, occluded supports, and articulated joints, until simulated trials succeed~\cite{lu2026aspire};
\textbf{(2)~augments manipulation trajectories}, segmenting successful trials into object-centric atomic skills (e.g., grasping, placing, and closing), transforming them to new object poses, and connecting them via collision-free motion planning~\cite{garrett2025skillmimicgen,sundaralingam2023curobo};
and~\textbf{(3)~generates observations}, where the video generation model~\cite{viggle2026meridian} turns coarse proxy renderings along these trajectories into high-fidelity observations.
These observations, simulated states, and actions form post-training demonstrations without real-robot interaction.

Experiments beyond open tabletops validate each part of this design (Fig.~\ref{fig:simulation}).
For trajectories, our proxy scenes reach 99.0\% replay success across four simulated tasks (vs.\ at most 64.5\% for single-view baselines), whereas raw depth alone often fails under heavy occlusion.
For observations, our video generation halves perceptual error (LPIPS 0.23 vs.\ 0.46; Fig.~\ref{fig:q2-background-comparison}) and suppresses the long-horizon spatial drift of recent world and video models; with trajectories fixed, $\pi_{0.5}$ and GR00T N1.7 policies trained on these observations outperform the best baseline by 37.0 and 46.5 percentage points and nearly double the success achieved with unrefined proxy renderings.
On real robots, policies trained on our full demonstrations reach 73.8\% mean success on four AgileX Piper tasks, $1.7\times$ the best baseline (42.5\%).

Our main contributions are as follows:
\begin{enumerate}[leftmargin=*,itemsep=1pt,topsep=2pt]
    \item \textbf{Decoupled single-view demonstration synthesis.}
    We obtain trajectories from a simplified 3D proxy and observations from video generation, so neither requires a faithful reconstruction of the scene.
    \item \textbf{Agentic proxy construction and trajectory augmentation.}
    Without teleoperation, VLM agents model task-relevant geometry, including occluded supports and articulated joints, until simulated trials succeed, from which object-centric skills are segmented, transformed to new object poses, and connected via motion planning.
    \item \textbf{Proxy-guided observation generation.}
    A video model turns coarse proxy renderings into high-fidelity observations. Paired with simulated actions, these train policies reaching $1.7\times$ the best baseline's success on real robots.
\end{enumerate}

\section{Related work}
\label{sec:relatedwork}

\subsection{Robot policy learning}
Imitation learning trains visuomotor policies from demonstrations~\cite{zhao2023act,chi2023diffusion,ze2024dp3}, and vision-language-action (VLA) policies pretrained on large-scale robot datasets~\cite{openx2023,khazatsky2024droid,walke2023bridgedata,bu2025agibot} further generalize across objects and scenes~\cite{brohan2022rt1,brohan2023rt2,octo2024,kim2024openvla,liu2024rdt1b,black2024pi0,physicalintelligence2025pi05,nvidia2025gr00tn1,nvidia2026gr00tn17}. Adapting these generalist policies to a target workspace still requires post-training: supervised fine-tuning~\cite{kim2025oft} relies on human demonstrations from teleoperation or handheld interfaces~\cite{fu2024mobilealoha,chi2024umi}, whereas online reinforcement learning~\cite{physicalintelligence2025pistar06,xu2026rltoken,luo2025hilserl,chen2025conrft} demands physical rollouts, human interventions, and resets. Simulation scales data generation at low cost~\cite{mu2025robotwin,chen2025robotwin2,yin2026geniesim30,maddukuri2025simandreal}, yet even with domain randomization~\cite{tobin2017domain}, generic simulated layouts do not match a target workspace. From a single RGB-D image, \method{} synthesizes target-workspace demonstrations for post-training $\pi_{0.5}$ and GR00T N1.7 without human collection or real-robot interaction.

\subsection{Real-to-Sim-to-Real data generation}
R2S2R methods reconstruct a target scene and use it both to generate trajectories in simulation and to render observations for policy learning. Dense multi-view and walkthrough pipelines~\cite{torne2024rialto,qureshi2024splatsim,li2024robogsim,han2025re3sim,xia2025drawer,jain2025polaris} let one scene serve both roles well, with accurate geometry and high-fidelity rendering, but require per-workspace scanning. Under limited observations, early methods sacrifice one role for the other: ACDC~\cite{dai2025acdc} retrieves approximate CAD assets that support interaction but lose the target geometry and appearance, while fixed-backdrop pipelines (SIMPLER, ReBot, RoLA, IGen)~\cite{li2024simplerenv,fang2025rebot,zhao2025rola,gu2025igen} keep the real image for rendering but essentially paste rendered simulated foregrounds onto the captured image (or its point cloud) as a static backdrop, locking observations to the capture pose. Recent methods (WorldComposer, GS-Playground, RoboSnap, SimFoundry)~\cite{lu2026worldcomposer,gsplayground2026code,zhang2026robosnap,ranawaka2026simfoundry} pursue both by reconstructing a 3DGS background from a single image or a short video and modeling objects as separate meshes. Yet the physical interaction geometry for trajectory generation remains unreliable: occluded supports are missing, and these methods often recover only static geometry. The visual rendering for policy learning also loses fidelity: 3DGS backgrounds distort at novel views, and reconstructed object meshes carry distorted textures that are rendered directly. \method{} instead decouples the two roles: trajectories come from a simplified 3D proxy, where VLM agents model task-relevant geometry until simulated trials succeed, and observations come from a video generation model that turns coarse proxy renderings along these trajectories into high-fidelity observations.

\subsection{Manipulation trajectory augmentation}
Generating trajectories for a target workspace requires both task behavior and physical interaction geometry.
Demonstration augmentation adapts seed demonstrations to new configurations via skill transfer, trajectory optimization, and motion planning, sometimes editing point clouds for observations~\cite{mandlekar2023mimicgen,jiang2025dexmimicgen,garrett2025skillmimicgen,xue2025demogen,lin2025cpgen}.
Automated methods reduce reliance on teleoperated seeds via visual value maps or constraints~\cite{huang2023voxposer,huang2024rekep}, generated simulation tasks~\cite{wang2024robogen,hua2024gensim2}, or agentic frameworks that synthesize manipulation data through closed-loop simulation and execution feedback~\cite{gong2025anytask,jing2025humanoidgen,fu2026capx,lu2026aspire}.
However, they still depend on available interaction geometry: single-view observations miss occluded supports and articulated joints, while procedural scenes need not match the target workspace.
Given one RGB-D image and instruction, \method{} uses VLM agents to iteratively model task-relevant proxy geometry---including occluded supports and articulated joints---until simulated trials succeed, extracting object-centric skills from successful trials to seed motion planning.

\section{Methodology}
\label{sec:method}
\label{sec:method-setup}
\begin{figure*}[!t]
\centering
\includegraphics[width=\textwidth]{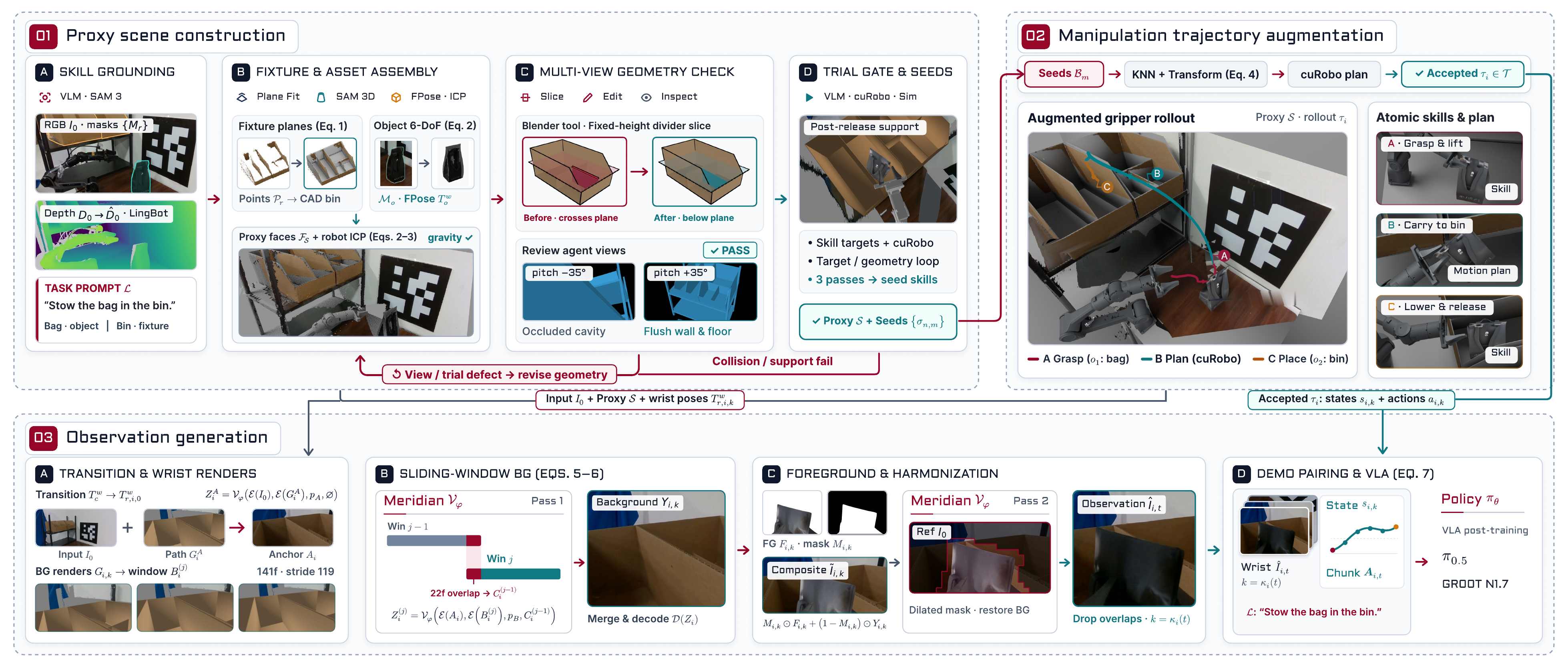}
\caption{\textbf{Overview of \method{} on the Piper bag-to-bin task.}
\textbf{Stage~01:} VLM agents ground task regions from $(I_0,\widehat D_0)$ and $\mathcal L$, register the SAM~3D mesh, and iteratively model fixtures (Eqs.~\eqref{eq:rgbd-backprojection}--\eqref{eq:proxy-faces}) until simulated trials succeed on proxy $\mathcal S$.
\textbf{Stage~02:} object-centric skill transformation (Eq.~\eqref{eq:skill-transfer}) and cuRobo extend seed skills to new layouts.
\textbf{Stage~03:} Meridian ($\mathcal V_\varphi$) refines coarse proxy renderings along $T_{r,i,k}^w$ into observations paired with $s_{i,k}$ and $\mathbf A_{i,t}$.}
\label{fig:method}
\end{figure*}

\noindent\textbf{Problem formulation.}
Before execution, a calibrated fixed camera captures an RGB image $I_0$ and aligned depth map $D_0$ of the target workspace. For physical captures, LingBot-Depth~\cite{tan2026lingbotdepth} refines $D_0$ with $I_0$ into repaired depth $\widehat D_0$ to suppress missing values and noise ($\widehat D_0=D_0$ in simulation). Given $(I_0,\widehat D_0)$ and instruction $\mathcal L$, we synthesize demonstrations for VLA post-training via supervised fine-tuning for real-robot transfer. A demonstration logs a successful rollout pairing $\mathcal L$, observations $o_t$ from a wrist-mounted camera (wrist camera), robot states $s_t$, and $H$-step future action chunks $\mathbf A_t$ to train $\pi_\theta(\mathbf A_t\mid \mathcal L,o_t,s_t)$, requiring physically valid trajectories and spatially consistent wrist observations.

\begin{figure}[!t]
\refstepcounter{methodalg}\label{alg:method}
\setcounter{methodalgln}{0}
\begingroup
\hypersetup{allcolors=black}
\definecolor{methodwine}{HTML}{950629}
\definecolor{methodrule}{HTML}{B9C4CB}
\newcommand{\algstage}[2]{\par\addvspace{2pt}\noindent
  \begingroup\setlength{\fboxsep}{1.5pt}\colorbox{methodwine}{\makebox[1.45em][c]{\color{white}\ttfamily\bfseries #1}}\hspace{0.55em}\raisebox{-1.64bp}{\includegraphics[scale=0.9112,page=\number\numexpr#1\relax]{img/algorithm-stage-view-synthesis.pdf}}\hspace{0.65em}{\color{methodrule}\leaders\hrule height 2.8pt depth -2.4pt\hfill}\kern0pt
  \par\endgroup\nobreak\vspace{1pt}}
\newcommand{\algstep}[2]{\stepcounter{methodalgln}\noindent\hangindent=\dimexpr 2.6em+#1em\relax\hangafter=1\hspace*{0.8em}\makebox[1.3em][r]{\arabic{methodalgln}}\hspace{0.5em}\hspace*{#1em}#2\par}
\hrule height 0.8pt
\vspace{1.5pt}
\noindent\includegraphics[scale=0.83022]{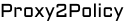}\hfill
\raisebox{1.66bp}{\fontsize{7.5pt}{8.8pt}\selectfont\textbf{Algorithm~\themethodalg}}\par
\vspace{1pt}\hrule height 0.4pt\vspace{1.5pt}
{\fontsize{7.5pt}{8.8pt}\selectfont\raggedright
\noindent\textbf{Input} \enspace Calibrated view $(I_0,D_0)$, joints $\mathbf q_0$, task $\mathcal L$, robot CAD, hand--eye $T_r^e$.\\
\textbf{Output} \enspace Proxy scene $\mathcal S$ and dataset $\mathcal D_{\mathrm{syn}}$ for training $\pi_\theta$.\par
\algstage{01}{Proxy scene construction}
\algstep{0}{Repair $D_0\!\to\!\widehat D_0$; VLM splits $\mathcal L$ into $M$ skills; SAM~3 masks $\{M_r\}$.}
\algstep{0}{SAM~3D $\mathcal M_o$; scale; FoundationPose $T_o^c$; robot ICP (Eq.~\eqref{eq:asset-poses}).}
\algstep{0}{\textbf{Repeat:} fit/revise fixtures via $\mathcal P_r$ (Eq.~\eqref{eq:rgbd-backprojection}); assemble $\mathcal S$ (Eq.~\eqref{eq:proxy-faces}).}
\algstep{0.6}{Review $\mathcal S$ across views; plan with cuRobo, simulate skill trials.}
\algstep{0}{\textbf{Until} $N_{\mathrm{seed}}$ trials succeed; collect seed skills $\{\sigma_{n,m}\}$.}
\algstage{02}{Manipulation trajectory augmentation}
\algstep{0}{$\mathcal B_m\leftarrow\{\sigma_{n,m}\}_{n=1}^{N_{\mathrm{seed}}}$ ($m\le M$);\quad $\mathcal T,\mathcal D_{\mathrm{syn}}\leftarrow\varnothing$.}
\algstep{0}{\textbf{For} each sampled object layout $i$:}
\algstep{0.6}{\textbf{For} $m\le M$: $\sigma_m^\star\sim\mathrm{Unif}(\mathrm{KNN}_{K_m}(T_{o_m}^{w,\rm new},\mathcal B_m))$; Eq.~\eqref{eq:skill-transfer}.}
\algstep{0.6}{cuRobo-link skills, simulate $\tau_i$; \textbf{if} $\mathrm{Pass}_{\mathcal L}(\tau_i)=1$: $\mathcal T\leftarrow\mathcal T\cup\{\tau_i\}$.}
\algstage{03}{Observation generation}
\algstep{0}{\textbf{For} $\tau_i\in\mathcal T$: render $G_i^A$ ($T_c^w\!\to\!T_{r,i,0}^w$), $(G_{i,k},F_{i,k},M_{i,k})$ ($T_{r,i,k}^w$).}
\algstep{0.6}{$Z_i^A\leftarrow\mathcal V_\varphi(\mathcal E(I_0),\mathcal E(G_i^A),p_A,\varnothing)$;\; $A_i\leftarrow\mathcal D(Z_i^A)$.}
\algstep{0.6}{\textbf{For} $j=1,\dots,J_i$: 141-frame window $B_i^{(j)}$ of $(G_{i,k})_k$ (22-frame overlap, $C_i^{(0)}=\mathrm{Tail}(Z_i^A)$):}
\algstep{1.3}{$Z_i^{(j)}\leftarrow\mathcal V_\varphi(\mathcal E(A_i),\mathcal E(B_i^{(j)}),p_B,C_i^{(j-1)})$;\; $C_i^{(j)}\leftarrow\mathrm{Tail}(Z_i^{(j)})$.}
\algstep{0.6}{Merge overlaps, decode $Y_i$, composite $\widetilde I_{i,k}$; optional masked repair gives $\widehat I_{i,t}$ (else $\widetilde I$).}
\algstep{0.6}{\textbf{For} retained frame $t$: $\mathcal D_{\mathrm{syn}}\leftarrow\mathcal D_{\mathrm{syn}}\cup\{d_{i,t}\}$ (Eq.~\eqref{eq:action-pairing}).}
}
\vspace{1.5pt}\hrule height 0.8pt
\endgroup
\end{figure}

\noindent\textbf{Overview.}
\method{} decouples these roles into three stages (Fig.~\ref{fig:method}, Alg.~\ref{alg:method}): it \textbf{(1)~constructs a proxy scene} $\mathcal S$ from $(I_0,\widehat D_0)$, where VLM agents decompose $\mathcal L$ into ordered object-centric atomic skills and iteratively model task-relevant geometry until simulated trials succeed; \textbf{(2)~augments manipulation trajectories}, transforming object-centric skills from successful trials to sampled layouts via relative object poses and collision-free motion planning; and \textbf{(3)~generates observations}, where a video model turns coarse proxy renderings along accepted rollouts into high-fidelity wrist observations paired with states and actions.

\makeatletter
\@ifundefined{c@methodalg}{\newcounter{methodalg}}{}
\@ifundefined{c@methodalgln}{\newcounter{methodalgln}}{}
\makeatother

\subsection{Proxy scene construction}
\label{sec:method-proxy}
\noindent\textbf{Skill-driven region grounding.}
Given $I_0$ and $\mathcal L$, a VLM agent decomposes the task into ordered atomic skills---each executing one continuous interaction relative to a reference object---to identify regions needing explicit geometry. For \emph{placing tape into a drawer and closing it}, \textbf{grasping} requires the tape roll's shape, graspable region, and height above its support; \textbf{placing} requires the drawer opening and inner walls as collision constraints with floor support upon release; and \textbf{closing} shifts interaction to the drawer, requiring its contact surface for pushing plus its prismatic axis and travel limits relative to the cabinet. Prompting SAM~3~\cite{carion2026sam3} with point clicks on $I_0$, the agent overlays each mask onto $I_0$ to verify target coverage and boundary separation, falling back to 2D contour polygons if rejected to output role-annotated masks $\{M_r\}$ for object, fixture, robot, and support regions indexed by $r$.

\noindent\textbf{Parametric fixture modeling.}
Using masks $M_r$ and repaired depth $\widehat D_0$, a modeling agent back-projects valid-depth pixels $\mathbf u\in\Omega_D$ ($\tilde{\mathbf u}=(u,v,1)^\top$) into the world frame:
\begin{equation}
 \mathcal P_r = \left\{ R_c^w\!\left[\widehat D_0(\mathbf u)\,\mathbf K_c^{-1}\tilde{\mathbf u}\right]+\mathbf t_c^w \;\middle|\; \mathbf u\in M_r\cap\Omega_D \right\},
 \label{eq:rgbd-backprojection}
\end{equation}
with intrinsics $\mathbf K_c$ and transform $T_a^b=(R_a^b,\mathbf t_a^b)$ ($a\to b$). Each interactive fixture is an assembly of thin box panels (plane $(\mathbf n,d)$, extent, thickness): visible panels are fitted to local planes queried from $\mathcal P_r$, and occluded ones (\eg, drawer floors, sink basins) are inferred parallel or orthogonal to them, bounded by observed rims and openings. Rendering candidates against $\mathcal P_r$ from virtual views, the agent revises panels that deviate from observed points or intrude into skill motion channels. Articulated fixtures (\eg, drawers, cabinets) add a prismatic or revolute joint along the fitted front normal or hinge edge, with travel bounded by the interior.

\noindent\textbf{Object registration and scene assembly.}
For each movable object, SAM~3D Objects~\cite{chen2026sam3d} reconstructs a mesh $\mathcal M_o$ from $I_0$ and its verified mask. Estimating 3D bounding-box dimensions (length, width, height) from masked depth points rescales $\mathcal M_o$ to metric units, after which FoundationPose~\cite{wen2024foundationpose,ranawaka2026simfoundry} uses $(I_0,\widehat D_0)$ and the mask to refine its 6-DoF camera pose $T_o^c$. Posing robot link CAD meshes via $\operatorname{FK}_\ell(\mathbf q_0)$ at synchronized joint readings $\mathbf q_0$, ICP against masked arm points recovers base pose $T_b^w$, yielding world poses
\begin{equation}
 T_o^w = T_c^w T_o^c, \qquad T_\ell^w = T_b^w\,\operatorname{FK}_\ell(\mathbf q_0).
 \label{eq:asset-poses}
\end{equation}
Valid background depth pixels are triangulated (discarding faces across depth discontinuities) into $\mathcal F_D$; replacing raw depth faces $\mathcal F_{\mathrm{rep}}$ in modeled object and fixture footprints with $\mathcal F_{\mathrm{fix}}$ and $\mathcal F_{\mathrm{obj}}$ forms
\begin{equation}
 \mathcal F_{\mathcal S}=(\mathcal F_D\setminus\mathcal F_{\mathrm{rep}})\cup\mathcal F_{\mathrm{fix}}\cup\mathcal F_{\mathrm{obj}},
 \label{eq:proxy-faces}
\end{equation}
and we verify that placed objects settle stably under gravity.

\noindent\textbf{Iterative trial-guided modeling and seed extraction.}
All agents are GPT-6 Astra instances that edit the proxy in Blender via Python scripts. A review agent inspects contacts, supports, and motion channels across self-selected views, returning defects to the modeling agent. Once the scene passes review, a trajectory agent observes robot--object geometry across views to propose end-effector targets and gripper commands per skill, with cuRobo~\cite{sundaralingam2023curobo} planning collision-free transitions. In closed-loop simulation, motion errors update targets, whereas collision blockages or support failures return to the modeling agent to revise geometry until simulated trials succeed, collecting skill segments from $N_{\mathrm{seed}}$ successful trials.

\subsection{Manipulation trajectory augmentation}
\label{sec:method-demos}
Across $M$ ordered skills, $N_{\mathrm{seed}}=3$ successful trials populate skill libraries $\mathcal B_m=\{\sigma_{n,m}\}_{n=1}^{N_{\mathrm{seed}}}$. On a sampled layout, ranking $\mathcal B_m$ by reference-object $o_m$ pose distance gives $\mathcal N_m=\operatorname{KNN}_{K_m}(T_{o_m}^{w,\mathrm{new}},\mathcal B_m)$, drawing $\sigma_m^\star\sim\operatorname{Uniform}(\mathcal N_m)$ ($K_m=1$ picks the nearest). Transforming skills by preserving poses relative to $o_m$~\cite{garrett2025skillmimicgen} maps step $k$ to
\begin{equation}
 T_{e,k}^{w,\mathrm{new}} = T_{o_m}^{w,\mathrm{new}}\bigl(T_{o_m}^{w,\mathrm{seed}}\bigr)^{-1} T_{e,k}^{w,\mathrm{seed}}.
 \label{eq:skill-transfer}
\end{equation}
Shifting a grasped object while fixing its container moves grasp and lift with the object while keeping placement aligned to the container, even across distinct seed trials.

cuRobo plans the initial approach and collision-free inter-skill transitions on the updated proxy geometry. Physics simulation retains only rollouts satisfying the task predicate, $\mathcal T=\{\tau_i\mid\operatorname{Pass}_{\mathcal L}(\tau_i)=1\}$, logging pre-action states $s_{i,k}$, actions $a_{i,k}$, and poses $T_{e,i,k}^w$ ($0\le k\le K_i$).

\subsection{Observation generation}
\label{sec:method-visual}
\label{sec:method-policy}
\noindent\textbf{Geometry-guided video generation.}
We employ Meridian~\cite{viggle2026meridian} on MiniMax-H3 with dual visual conditions for appearance and rendered proxy geometry. With video VAE $(\mathcal E,\mathcal D)$ and frozen denoiser $\mathcal V_\varphi$ carrying geometry-conditioning and 3-step distilled LoRA adapters, generating from appearance $R$, geometry $G$, prompt $p$, and context $C$ gives
\begin{equation}
 Z = \mathcal V_\varphi\bigl(
  \underbrace{\mathcal E(R)}_{\text{appearance}},\,
  \underbrace{\mathcal E(G)}_{\text{geometry}},\,
  p,\,C
 \bigr), \quad Y = \mathcal D(Z),
 \label{eq:video-paradigm}
\end{equation}
yielding latents $Z$ and video $Y$ (supplement for details).

\noindent\textbf{Viewpoint approach from the input camera.}
At step $k$ of $\tau_i$, wrist pose $T_{r,i,k}^w=T_{e,i,k}^w T_r^e$ (calibrated hand--eye $T_r^e$) and intrinsics $\mathbf K_r$ render background proxy $\mathcal S_{i,k}^{\mathrm{bg}}$---excluding robot and object while tracking articulated fixture motion---into $G_{i,k}=\operatorname{Render}\bigl(\mathcal S_{i,k}^{\mathrm{bg}},\mathbf K_r,(T_{r,i,k}^w)^{-1}\bigr)$. Because capture pose $T_c^w$ differs from initial wrist pose $T_{r,i,0}^w$, interpolating $T_c^w\to T_{r,i,0}^w$ renders virtual-path geometry $G_i^A$ to transfer real appearance from $I_0$ into a viewpoint-approach clip $A_i=\mathcal D(Z_i^A)$ via $Z_i^A=\mathcal V_\varphi\bigl(\mathcal E(I_0),\mathcal E(G_i^A),p_A,\varnothing\bigr)$, used solely as an appearance reference and excluded from training.

\noindent\textbf{Sliding-window background synthesis.}
Rollout renders $(G_{i,k})_{k=0}^{K_i}$ split into 141-frame windows $B_i^{(j)}$ ($j=1,\dots,J_i$) with 22-frame overlap (stride 119), sharing approach clip $A_i$ while updating $B_i^{(j)}$ and overlap context:
\begin{equation}
\begin{aligned}
 Z_i^{(j)} &= \mathcal V_\varphi\bigl(\mathcal E(A_i),\,\mathcal E\bigl(B_i^{(j)}\bigr),\,p_B,\,C_i^{(j-1)}\bigr), \\
 C_i^{(j)} &= \operatorname{Tail}\bigl(Z_i^{(j)}\bigr), \qquad C_i^{(0)} = \operatorname{Tail}(Z_i^A).
\end{aligned}
\label{eq:video-refinement}
\end{equation}
The overlap is measured in geometry frames. Window $j+1$ receives the compressed VAE latent tail $C_i^{(j)}$ from window $j$. Sharing $A_i$ anchors global appearance; concatenating latents (keeping overlaps once) and decoding once via $\mathcal D$ yields continuous background $Y_i$.

\noindent\textbf{Foreground composition and demonstration pairing.}
Rendered robot/object RGB $F_{i,k}$ and mask $M_{i,k}$ composite onto $Y_{i,k}$ as $\widetilde I_{i,k}=M_{i,k}\odot F_{i,k}+(1-M_{i,k})\odot Y_{i,k}$. Optionally (used in real-robot experiments), a second masked foreground repair (harmonization) pass runs the same sliding-window pass on $\widetilde I_i$ and $I_0$, updating latents inside the dilated gripper-and-object mask while restoring background latents outside it per step. Discarding overlap duplicates and last-window padding from the resulting sequence, $\kappa_i(t)$ maps retained frame $t$ to its source step, pairing wrist view $\widehat I_{i,t}$ (policy input $o_t$) with state and strided actions:
\begin{equation}
 d_{i,t}=\bigl(\mathcal L,\widehat I_{i,t},s_{i,\kappa_i(t)},\mathbf A_{i,t}\bigr), \quad
 \mathbf A_{i,t}[h]=a_{i,\kappa_i(t)+h\delta},
 \label{eq:action-pairing}
\end{equation}
for $0\le h<H$, $\kappa_i(t)+h\delta\le K_i$, preserving control stride $\delta$ under subsampling for VLA post-training. Per-policy $H$ and $\delta$ are listed in the supplementary material.

\raggedbottom
\section{Experiments}
\label{sec:experiments}

We address four questions:
\textbf{Q1:} Does our proxy scene support reliable physical interaction for trajectory generation?
\textbf{Q2:} Does our video generation improve visual fidelity and policy post-training over prior R2S2R methods?
\textbf{Q3:} Does proxy guidance suppress long-horizon spatial drift?
\textbf{Q4:} Can we deploy real-robot policies from a single RGB-D image?

\begin{table*}[!t]
\centering
\scriptsize
\setlength{\tabcolsep}{1.3pt}
\caption{\textbf{Proxy-scene geometry and trajectory replay.} 10\,mm surface agreement ($C_{10}$, \%), capped normal-ray error ($E_{\mathrm{cap}}$, mm) on primary source (\textbf{A}) and target (\textbf{B}) supports, and 50-trajectory open-loop replay success ($R$, \%). \textbf{\method{}} constructs proxy scenes that model task-relevant geometry and occluded supports for reliable trajectory replay where single-view baselines fail.}
\label{tab:geometry}
\begin{tabular*}{\textwidth}{@{}l@{\extracolsep{\fill}}ccccc ccccc ccccc ccccc c@{}}
\toprule
& \multicolumn{5}{c}{\textbf{Drawer (Banana)}} & \multicolumn{5}{c}{\textbf{Sink (Bowl)}} & \multicolumn{5}{c}{\textbf{Cabinet (Cola)}} & \multicolumn{5}{c}{\textbf{Shelf (Bag)}} & \textbf{Mean} \\
\cmidrule(lr){2-6}\cmidrule(lr){7-11}\cmidrule(lr){12-16}\cmidrule(lr){17-21}\cmidrule(l){22-22}
& \multicolumn{2}{c}{\textbf{$C_{10}$}\,$\uparrow$} & \multicolumn{2}{c}{\textbf{$E_{\mathrm{cap}}$ (mm)}\,$\downarrow$} & \textbf{$R$}\,$\uparrow$ & \multicolumn{2}{c}{\textbf{$C_{10}$}\,$\uparrow$} & \multicolumn{2}{c}{\textbf{$E_{\mathrm{cap}}$ (mm)}\,$\downarrow$} & \textbf{$R$}\,$\uparrow$ & \multicolumn{2}{c}{\textbf{$C_{10}$}\,$\uparrow$} & \multicolumn{2}{c}{\textbf{$E_{\mathrm{cap}}$ (mm)}\,$\downarrow$} & \textbf{$R$}\,$\uparrow$ & \multicolumn{2}{c}{\textbf{$C_{10}$}\,$\uparrow$} & \multicolumn{2}{c}{\textbf{$E_{\mathrm{cap}}$ (mm)}\,$\downarrow$} & \textbf{$R$}\,$\uparrow$ & \textbf{$R$}\,$\uparrow$ \\
\cmidrule(lr){2-3}\cmidrule(lr){4-5}\cmidrule{6-6}\cmidrule(lr){7-8}\cmidrule(lr){9-10}\cmidrule{11-11}\cmidrule(lr){12-13}\cmidrule(lr){14-15}\cmidrule{16-16}\cmidrule(lr){17-18}\cmidrule(lr){19-20}\cmidrule{21-21}\cmidrule(l){22-22}
\textbf{Method} & \textbf{A} & \textbf{B} & \textbf{A} & \textbf{B} & \textbf{\%} & \textbf{A} & \textbf{B} & \textbf{A} & \textbf{B} & \textbf{\%} & \textbf{A} & \textbf{B} & \textbf{A} & \textbf{B} & \textbf{\%} & \textbf{A} & \textbf{B} & \textbf{A} & \textbf{B} & \textbf{\%} & \textbf{\%} \\
\midrule
WorldComposer & 44.26 & 8.18 & 39.97 & 19.11 & 54 & 48.05 & 3.05 & 24.14 & 48.43 & 58 & 64.11 & 47.39 & 21.20 & 18.85 & 2 & 1.05 & 0.12 & 58.34 & 85.62 & 0 & 28.5 \\
RoboSnap & 0.00 & 0.00 & \textbf{16.41} & 45.28 & 82 & 49.49 & \textbf{87.30} & 14.67 & \textbf{4.99} & 0 & 47.80 & 0.00 & 19.35 & 69.43 & 94 & 0.00 & 0.00 & 100.00 & 99.99 & 82 & 64.5 \\
GS-Playground & 0.00 & \textbf{100.00} & 62.90 & 3.26 & 0 & 6.71 & 3.81 & 48.82 & 61.67 & 14 & 21.17 & 38.28 & 34.94 & 20.11 & 32 & 5.86 & 0.00 & 73.99 & 54.98 & 0 & 11.5 \\
\rowcolor{ourshl}\textbf{\method{}} & \textbf{82.20} & \textbf{100.00} & 16.77 & \textbf{0.03} & \textbf{100} & \textbf{100.00} & 58.42 & \textbf{0.94} & 11.07 & \textbf{100} & \textbf{97.09} & \textbf{97.14} & \textbf{3.23} & \textbf{2.92} & \textbf{98} & \textbf{99.56} & \textbf{96.26} & \textbf{1.15} & \textbf{3.85} & \textbf{98} & \cellcolor{ourshldark}\textbf{99.0} \\
\bottomrule
\end{tabular*}
\end{table*}

\subsection{Experimental setup}
\label{sec:setup}
\begin{figure*}[!t]
\centering
\includegraphics[width=0.92\textwidth]{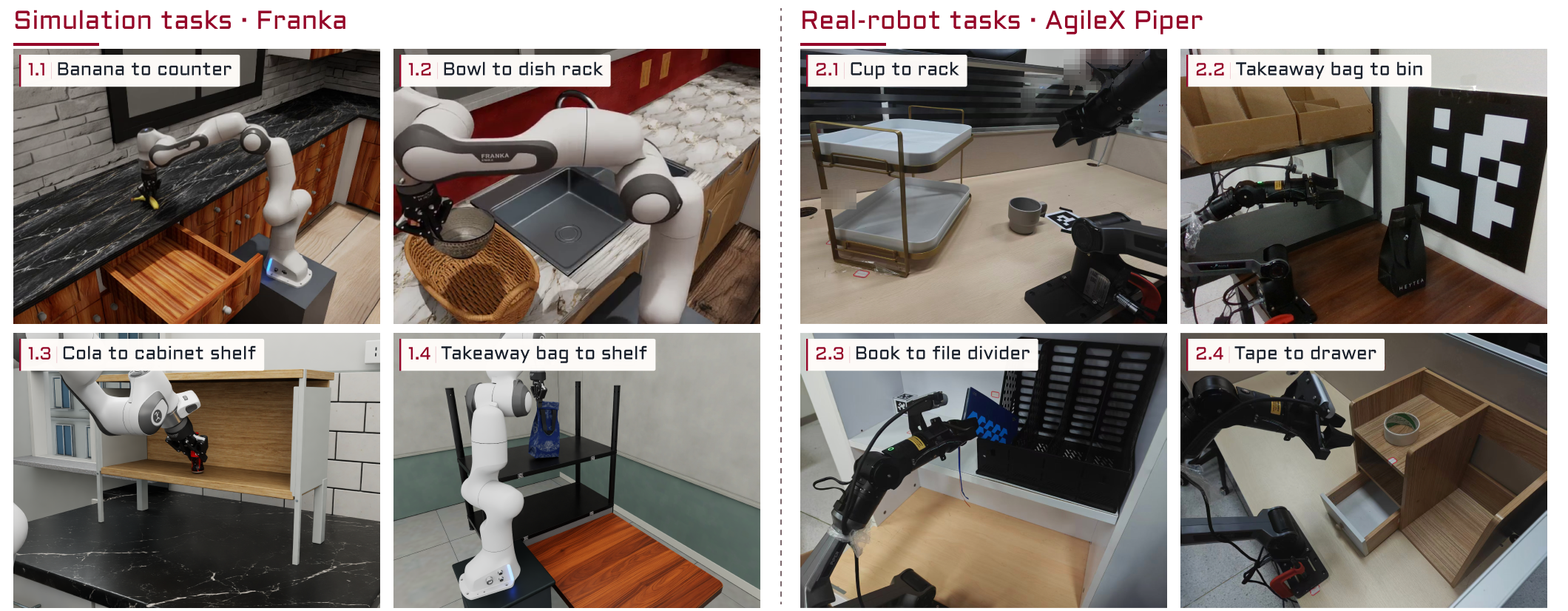}\par
\caption{\textbf{Simulation and real-robot benchmark.} Four Franka tasks in Isaac Lab-Arena (1.1--1.4) and four physical AgileX Piper tasks (2.1--2.4) evaluate single-view R2S2R across occluded containers, recessed shelves and racks, and articulated drawers.}
\label{fig:simulation}
\end{figure*}
\paragraph{Tasks and inputs}
Beyond open tabletops, we evaluate \method{} across four simulated and four physical manipulation tasks spanning occluded interiors, multilevel supports, and articulated fixtures (Fig.~\ref{fig:simulation}).
In Isaac Lab-Arena~\cite{isaaclabarena2025}, a Franka arm (Robotiq 2F-85) performs four tasks: retrieving a banana from an articulated drawer to the counter, transferring a bowl from a recessed sink to a dish rack, placing a cola bottle from the counter into a cabinet, and placing a bag from a table onto a shelf.
On an AgileX Piper arm, physical evaluations span four tasks: placing a cup on a two-tier rack, stowing a bag in a deep bin, slotting a book into an upright file box, and placing tape into a sliding drawer and then closing the drawer.
Every task takes a single calibrated RGB-D image (Sec.~\ref{sec:method-setup}), rendered by the ground-truth simulator in simulated tasks for closed-loop evaluation.

\noindent\textbf{Baselines and policy training.}\enspace
\label{sec:VLA policy}
We compare \method{} with three R2S2R baselines under a common single-view protocol: WorldComposer~\cite{lu2026worldcomposer} (using Marble's single-image mode), RoboSnap~\cite{zhang2026robosnap}, and GS-Playground~\cite{gsplayground2026code}, all metric-registered to the input RGB-D frame; in simulation, \textbf{Reference} (\textbf{Ref.}) trains on ground-truth observations as a privileged reference.
We post-train $\pi_{0.5}$~\cite{physicalintelligence2025pi05} (full-parameter via RLinf~\cite{yu2025rlinf}) and GR00T N1.7~\cite{nvidia2025gr00tn1,nvidia2026gr00tn17} (frozen vision encoder) for 4{,}000 steps (batch size 64) on matched servers per task (full protocols in the supplementary material).

\subsection{Q1: Proxy geometry and trajectory replay}
\label{sec:exp-geometry}
\paragraph{Task-relevant surface accuracy}
Across 18 task-critical surfaces (with two primary supports A/B per task reported in Table~\ref{tab:geometry}), we sample $N=4{,}096$ points uniformly by surface area---covering visible and occluded interaction regions---and cast normal rays ($\le 30^\circ$ hit tolerance).
With $d_i$ denoting point $i$'s closest hit distance in meters ($d_i=\infty$ if missed), we measure 10\,mm agreement $C_{10}$ (\%) and capped error $E_{\mathrm{cap}}$ (mm), with $c=100/N$:
{\small\begin{equation}
C_{10}=c\textstyle\sum_i\mathbf{1}[d_i\le 0.01],\; E_{\mathrm{cap}}=10c\textstyle\sum_i\min(d_i,0.1).
\end{equation}}
Single-view baseline meshes miss or distort self-occluded planes (drawer floors, sink basins, and shelf cavities), whereas \method{} recovers these supports (Table~\ref{tab:geometry}).

\noindent\textbf{Fixed-trajectory physical replay.}\enspace
In 50-trajectory open-loop PhysX replay per task from shared initial states, \method{} reaches 99.0\% replay success, whereas baselines fail due to missing supports or collisions---even when isolated object meshes align well (\eg, RoboSnap fits the dish rack on \textit{Sink} B at 87.30\% but distorts basin A, yielding 0\% replay; Table~\ref{tab:geometry}).

\begin{table*}[!t]
\centering
\footnotesize
\setlength{\tabcolsep}{4.2pt}
\caption{\textbf{Wrist-observation visual fidelity.} Direct wrist-background comparison against ground-truth backgrounds across 10 fixed trajectories per task ($320\times240$). Proxy-guided video generation consistently outperforms prior R2S2R baselines across all metrics.}
\label{tab:render-quality}
\begin{tabular*}{\textwidth}{@{}l@{\extracolsep{\fill}}ccc ccc ccc >{\columncolor{ourshl}}c >{\columncolor{ourshl}}c >{\columncolor{ourshl}}c@{}}
\toprule
\multirow{2}{*}{\textbf{Task}}
& \multicolumn{3}{c}{\shortstack{\textbf{WorldComposer}\\[-1pt]{\scriptsize Marble}}}
& \multicolumn{3}{c}{\shortstack{\textbf{RoboSnap}\\[-1pt]{\scriptsize Lyra 2.0}}}
& \multicolumn{3}{c}{\shortstack{\textbf{GS-Playground}\\[-1pt]{\scriptsize AnySplat}}}
& \multicolumn{3}{c@{}}{\cellcolor{ourshl}\shortstack{\textbf{\method{}}\\[-1pt]{\scriptsize Video generation}}} \\
\cmidrule(lr){2-4}\cmidrule(lr){5-7}\cmidrule(lr){8-10}\cmidrule(l){11-13}
& \textbf{PSNR}\,$\uparrow$ & \textbf{SSIM}\,$\uparrow$ & \textbf{LPIPS}\,$\downarrow$
& \textbf{PSNR}\,$\uparrow$ & \textbf{SSIM}\,$\uparrow$ & \textbf{LPIPS}\,$\downarrow$
& \textbf{PSNR}\,$\uparrow$ & \textbf{SSIM}\,$\uparrow$ & \textbf{LPIPS}\,$\downarrow$
& \textbf{PSNR}\,$\uparrow$ & \textbf{SSIM}\,$\uparrow$ & \textbf{LPIPS}\,$\downarrow$ \\
\midrule
Drawer (Banana) & 13.87 & 0.31 & 0.56 & 14.84 & 0.33 & 0.55 & 11.85 & 0.14 & 0.64 & \textbf{19.11} & \textbf{0.45} & \textbf{0.30} \\
Sink (Bowl) & 13.19 & 0.39 & 0.37 & 10.73 & 0.33 & 0.65 & 9.00 & 0.22 & 0.61 & \textbf{18.30} & \textbf{0.49} & \textbf{0.22} \\
Cabinet (Cola) & 15.91 & 0.56 & 0.32 & 14.61 & 0.54 & 0.46 & 12.11 & 0.27 & 0.58 & \textbf{18.09} & \textbf{0.64} & \textbf{0.23} \\
Shelf (Bag) & 13.73 & 0.48 & 0.58 & 13.58 & 0.53 & 0.55 & 11.60 & 0.30 & 0.67 & \textbf{18.48} & \textbf{0.73} & \textbf{0.16} \\
\midrule
\textbf{Mean} & 14.18 & 0.44 & 0.46 & 13.44 & 0.43 & 0.55 & 11.14 & 0.23 & 0.63 & \cellcolor{ourshldark}\textbf{18.50} & \cellcolor{ourshldark}\textbf{0.58} & \cellcolor{ourshldark}\textbf{0.23} \\
\bottomrule
\end{tabular*}
\end{table*}

\begin{table*}[!t]
\centering
\footnotesize
\setlength{\tabcolsep}{2.2pt}
\caption{\textbf{Closed-loop policy success (\%) in simulation.} Evaluated over 50 shared initial states per task with trajectories fixed (shared actions and foregrounds; only wrist backgrounds vary; \textbf{Ref.}: privileged reference trained on ground-truth observations). Policies trained on \textbf{\method{}} observations outperform the best baseline by +37.0 and +46.5 percentage points on $\pi_{0.5}$ (78.5\%) and GR00T N1.7 (69.5\%), approaching \textbf{Ref.} (bold marks the best single-view method; 95\% CIs in Supp.~Table~S6).}
\label{tab:main}
\begin{tabular*}{\textwidth}{@{}l@{\extracolsep{\fill}}cccc>{\columncolor{ourshl}}c cccc>{\columncolor{ourshl}}c@{}}
\toprule
& \multicolumn{5}{c}{\textbf{$\boldsymbol{\pi}_{0.5}$}~\cite{physicalintelligence2025pi05}}
& \multicolumn{5}{c@{}}{\textbf{GR00T N1.7}~\cite{nvidia2026gr00tn17}} \\
\cmidrule(lr){2-6}\cmidrule(l){7-11}
\textbf{Task} & \textbf{Ref.} & \textbf{WorldComp.} & \textbf{RoboSnap} & \textbf{GS-Playground} & \textbf{\method{}} & \textbf{Ref.} & \textbf{WorldComp.} & \textbf{RoboSnap} & \textbf{GS-Playground} & \textbf{\method{}} \\
\midrule
Drawer (Banana) & 92 & 40 & 64 & 80 & \textbf{90} & 96 & 0 & 22 & 6 & \textbf{86} \\
Sink (Bowl) & 80 & 66 & 14 & 26 & \textbf{74} & 80 & 28 & 36 & 28 & \textbf{68} \\
Cabinet (Cola) & 76 & 44 & 6 & 36 & \textbf{68} & 60 & 64 & 16 & 4 & \textbf{66} \\
Shelf (Bag) & 90 & 16 & 24 & 12 & \textbf{82} & 60 & 0 & 2 & 0 & \textbf{58} \\
\midrule
\textbf{Mean} & 84.5 & 41.5 & 27.0 & 38.5 & \cellcolor{ourshldark}\textbf{78.5} & 74.0 & 23.0 & 19.0 & 9.5 & \cellcolor{ourshldark}\textbf{69.5} \\
\bottomrule
\end{tabular*}
\end{table*}

\begin{figure}[!t]
\centering
\includegraphics[width=0.84\linewidth]{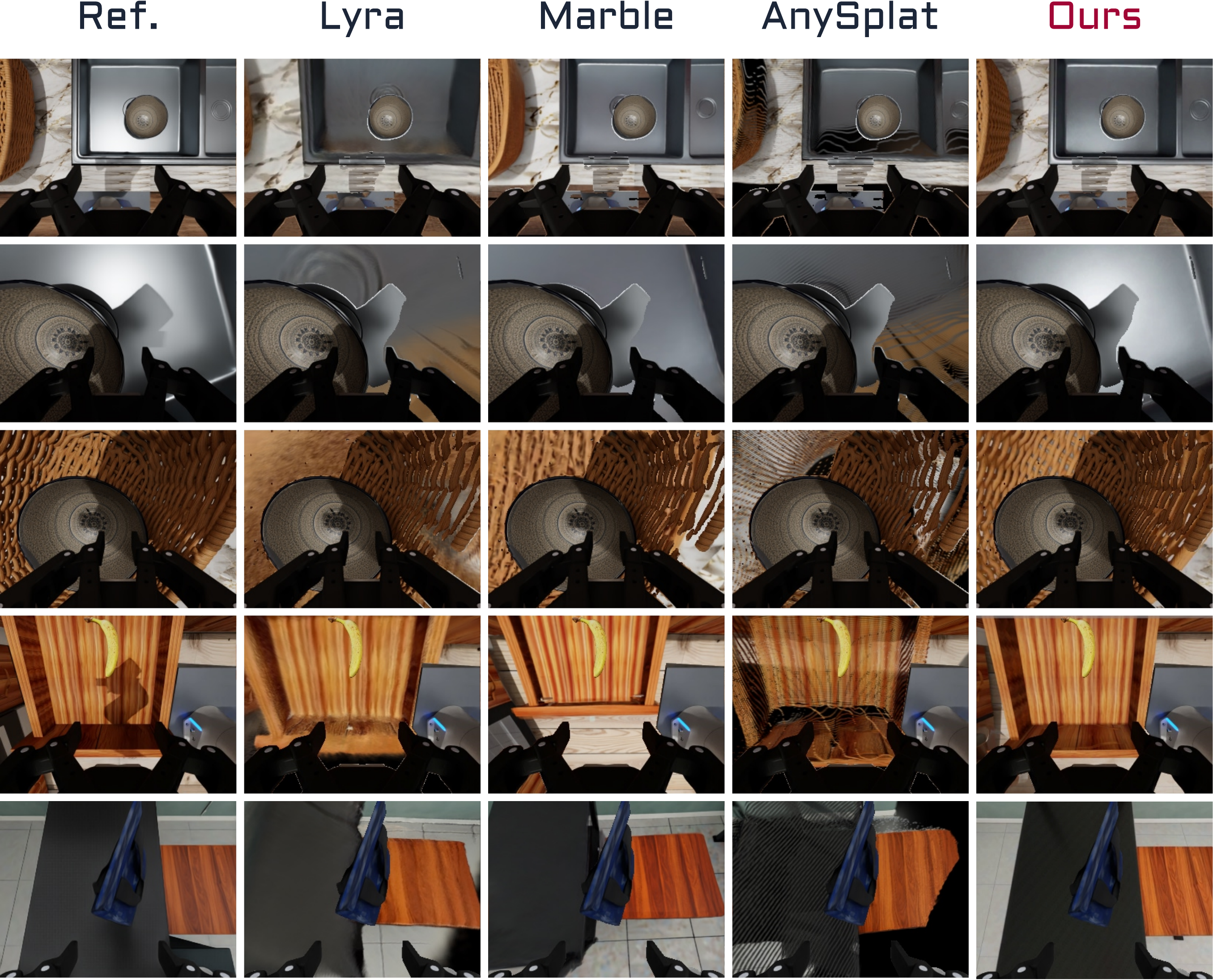}\par
\caption{\textbf{Close-range wrist-observation comparison.} Rows 1--3: \textit{Sink}; 4: \textit{Drawer}; 5: \textit{Shelf}. Lyra (RoboSnap), Marble (WorldComposer), and AnySplat (GS-Playground) produce holes, blur, and floaters, whereas \textbf{\method{} (Ours)} turns coarse proxy renderings into high-fidelity observations matching \textbf{Ref.}}
\label{fig:q2-background-comparison}
\end{figure}

\subsection{Q2: Observation fidelity and policy training}
\label{sec:exp-render-policy}
To isolate observation quality from Q1's trajectory errors, all methods fix the same 50 reference trajectories (states and actions) per task and composite shared foregrounds onto each method's wrist background (direct foreground compositing for all methods; no masked repair) to form demonstrations, which we use to post-train $\pi_{0.5}$ and GR00T N1.7. The baseline backends are Marble for WorldComposer, Lyra 2.0 for RoboSnap, and AnySplat for GS-Playground (Table~\ref{tab:render-quality}; Fig.~\ref{fig:q2-background-comparison}).

\noindent\textbf{Wrist-observation fidelity.}
\label{sec:exp-recon}
Over 10 fixed trajectories per task, we directly compare wrist backgrounds against ground-truth simulator backgrounds with PSNR, SSIM, and LPIPS. \method{} achieves the best score on every task and metric, halving mean LPIPS relative to the best baseline WorldComposer (0.23 vs.\ 0.46; Table~\ref{tab:render-quality}).
As the wrist camera moves away from the capture pose into recessed regions (Fig.~\ref{fig:q2-background-comparison}), sparse-view 3D reconstructions produce holes, blur, and floaters (\eg, the missing drawer floor in WorldComposer's Marble backend and floaters in GS-Playground's AnySplat backend), whereas video generation turns coarse proxy renderings into high-fidelity observations matching \textbf{Ref.}

\noindent\textbf{Downstream policy post-training.}
\label{sec:exp-policy}
Evaluated from 50 held-out initial states per task (shared across methods), policies trained on our generated observations outperform the best baseline by 37.0 ($\pi_{0.5}$) and 46.5 (GR00T N1.7) percentage points, approaching policies trained on ground-truth observations (\textbf{Ref.}; Table~\ref{tab:main}).
Our generated observations thus remove the visual bottleneck on both backbones.

\subsection{Q3: Long-horizon spatial consistency}
\label{sec:exp-consistency}
Because generated observations pair directly with simulated states and actions for policy post-training (Sec.~\ref{sec:method-policy}), they must follow wrist-camera trajectories over long horizons without spatial drift.
At matched poses, we measure pixel alignment against ground-truth wrist backgrounds ($320\times240$) via RoMa~v2~\cite{edstedt2025romav2}.

\begin{table}[!htb]
\centering
\footnotesize
\setlength{\tabcolsep}{0.9pt}
\caption{\textbf{Matched-pose comparison with recent world and video models.} Background PSNR (dB) and RoMa~v2~\cite{edstedt2025romav2} pixel offset (px) for Atlas, Gemini Omni~1.2 Flash (Omni), and \method{} over 342 matched wrist poses.}
\label{tab:video-consistency}
\begin{tabular*}{\linewidth}{@{}l@{\extracolsep{\fill}}cccc>{\columncolor{ourshl}}c>{\columncolor{ourshl}}c@{}}
\toprule
& \multicolumn{2}{c}{\textbf{Atlas}~\cite{worldlabs2026atlas}} & \multicolumn{2}{c}{\textbf{Omni}~\cite{google2026geminiomni}} & \multicolumn{2}{c@{}}{\cellcolor{ourshl}\textbf{\method{}}} \\
\cmidrule(lr){2-3}\cmidrule(lr){4-5}\cmidrule(l){6-7}
\textbf{Task} & \textbf{PSNR}\,$\uparrow$ & \textbf{Offset}\,$\downarrow$ & \textbf{PSNR}\,$\uparrow$ & \textbf{Offset}\,$\downarrow$ & \textbf{PSNR}\,$\uparrow$ & \textbf{Offset}\,$\downarrow$ \\
\midrule
Drawer (Banana) & 15.89 & \textbf{2.73} & 11.44 & 104.94 & \textbf{18.67} & 6.83 \\
Sink (Bowl) & 10.68 & 127.34 & 9.58 & 58.62 & \textbf{16.63} & \textbf{4.84} \\
Cabinet (Cola) & \textbf{19.66} & 3.87 & 12.82 & \textbf{2.05} & 17.95 & 5.16 \\
Shelf (Bag) & 14.24 & 60.79 & 13.16 & \textbf{1.36} & \textbf{22.39} & 4.88 \\
\midrule
\textbf{Mean} & 15.12 & 48.68 & 11.75 & 41.74 & \cellcolor{ourshldark}\textbf{18.91} & \cellcolor{ourshldark}\textbf{5.43} \\
\bottomrule
\end{tabular*}
\end{table}

\begin{figure}[!htb]
\centering
\includegraphics[width=0.84\linewidth]{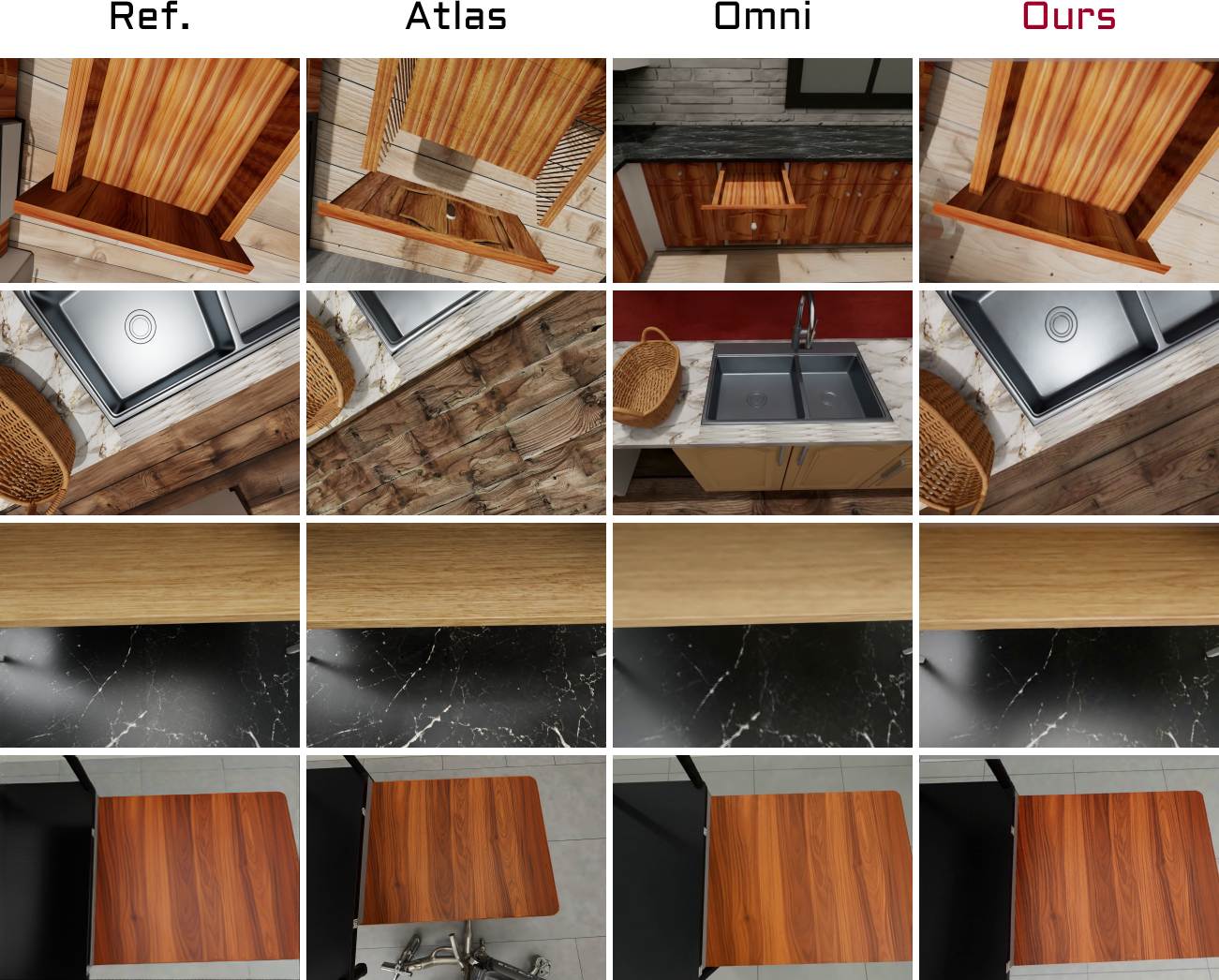}\par
\caption{\textbf{Spatial alignment at close-range wrist views.} Top to bottom: \textit{Drawer}, \textit{Sink}, \textit{Cabinet}, and \textit{Shelf}. As the camera moves away from the capture pose, \textbf{Atlas}~\cite{worldlabs2026atlas} suffers spatial drift (rows 2, 4) or hallucinated clutter (rows 1, 4) and \textbf{Omni} reverts toward the capture pose in occluded interiors (rows 1, 2), whereas \textbf{\method{} (Ours)} preserves scene boundaries matching \textbf{Ref.}}
\label{fig:q3-four}
\end{figure}

\begingroup
\clubpenalty=10000
\noindent\textbf{Long-horizon alignment vs.\ world and video models.}
Compared with pose-conditioned Atlas~\cite{worldlabs2026atlas} (RGB-D and target camera poses) and video-conditioned Omni~\cite{google2026geminiomni} (input image and proxy renderings; Table~\ref{tab:video-consistency}), each baseline aligns only on some tasks: Atlas on \textit{Drawer} and \textit{Cabinet} (2.73/3.87\,px) but drifts on \textit{Sink} and \textit{Shelf} (127.34/60.79\,px), while Omni aligns on \textit{Cabinet} and \textit{Shelf} (2.05/1.36\,px) but reverts toward the capture pose on \textit{Drawer} and \textit{Sink} (104.94/58.62\,px).
Their aligned cases mostly lie on front-visible surfaces covered by the input depth; Atlas also hallucinates drawer contents and floor clutter (Fig.~\ref{fig:q3-four}, rows 1, 4), and Omni trails our PSNR by over 5\,dB on every task.
Guided by coarse proxy renderings, \method{} is the only method below 7\,px on every task; averaged over four tasks (342 matched wrist poses), it cuts mean pixel offset by $9.0\times$ over Atlas (5.43\,px vs.\ 48.68\,px) and improves PSNR (18.91 vs.\ 15.12\,dB).
We also compare additional models (\eg, RoboRender~\cite{huang2026roborender} and FixAnything~\cite{vuong2026fixanything}); results and evaluation details are provided in the supplementary material.\par
\endgroup

\subsection{Q4: Real-robot policy deployment}
\label{sec:exp-real}

For each physical workspace, we capture one RGB-D image with a RealSense D435; for the baselines, we capture the same view with the arm removed, and all baseline reconstructions are scale-corrected and ICP-registered to our scene before data synthesis.
Each method synthesizes 100 demonstrations per task (ours with masked foreground repair) to train $\pi_{0.5}$, evaluated over 20 rollouts per task on AgileX Piper (Table~\ref{tab:real}).
\method{} reaches 73.8\% mean success, outperforming the best baseline WorldComposer (42.5\%) by 31.3 percentage points.
WorldComposer fares better on open fixtures (\textit{Rack}, \textit{File box}) where appearance dominates, but all baselines degrade on recessed or articulated fixtures (\textit{Bin}, \textit{Drawer}).
On the two-stage \textit{Drawer} task, baselines score at most 2.5/20: distorted backgrounds break tape placement, and unrecovered drawer joints prevent closing.

\begin{table}[!t]
\centering
\scriptsize
\setlength{\tabcolsep}{2.4pt}
\caption{\textbf{Real-robot policy deployment.} Successful rollouts (out of 20) on AgileX Piper ($\pi_{0.5}$ trained on 100 full demonstrations/task from one RGB-D image). On \textit{Drawer}, placing the tape counts 0.5 and placing then closing the drawer counts 1. \textbf{\method{}} reaches 73.8\% mean success, $1.7\times$ the best baseline.}
\label{tab:real}
\begin{tabular*}{\linewidth}{@{}l@{\extracolsep{\fill}}ccc>{\columncolor{ourshl}}c@{}}
\toprule
\textbf{Task} & \textbf{WorldComp.} & \textbf{RoboSnap} & \textbf{GS-Play.} & \textbf{\method{}} \\
\midrule
Rack (Cup) & 13 & 12 & 10 & \textbf{17} \\
Bin (Bag) & 7 & 6 & 2 & \textbf{14} \\
File box (Book) & 12 & 9 & 6 & \textbf{16} \\
Drawer (Tape) & 2 & 2.5 & 1.5 & \textbf{12} \\
\midrule
\textbf{Mean success (\%)} & 42.5 & 36.9 & 24.4 & \cellcolor{ourshldark}\textbf{73.8} \\
\bottomrule
\end{tabular*}
\end{table}

\subsection{Ablations and synthesis cost}
\label{sec:exp-ablation}

\begin{table}[!t]
\centering
\scriptsize
\setlength{\tabcolsep}{2.5pt}
\caption{\textbf{Proxy completion ablation.} Open-loop replay success (\%, 50 trajectories/task) on raw depth (\textbf{Obs.}) vs.\ completed proxies (\textbf{Comp.}), showing completion is critical under occlusion.}
\label{tab:geometry-ablation}
\begin{tabular*}{\linewidth}{@{}l@{\extracolsep{\fill}}c>{\columncolor{ourshl}}cc@{}}
\toprule
\textbf{Task} & \textbf{Obs.} & \textbf{Comp.} & \textbf{$\Delta$} \\
\midrule
Drawer (Banana) & 86 & \textbf{100} & $+14$ \\
Sink (Bowl) & 62 & \textbf{100} & $+38$ \\
Cabinet (Cola) & 90 & \textbf{98} & $+8$ \\
Shelf (Bag) & \textbf{98} & \textbf{98} & $0$ \\
\midrule
\textbf{Mean} & 84.0 & \cellcolor{ourshldark}\textbf{99.0} & $+15.0$ \\
\bottomrule
\end{tabular*}
\vspace{0.4em}
\caption{\textbf{Observation-generation ablation.} Closed-loop success (\%, 50 initial states/task) with coarse proxy renderings (\textbf{Proxy-only}) vs.\ generated observations (\textbf{Full}) under fixed trajectories, bridging close-range domain shift.}
\label{tab:ablation}
\begin{tabular*}{\linewidth}{@{}l@{\extracolsep{\fill}}c>{\columncolor{ourshl}}cc c>{\columncolor{ourshl}}cc@{}}
\toprule
& \multicolumn{3}{c}{\textbf{$\boldsymbol{\pi}_{0.5}$}} & \multicolumn{3}{c@{}}{\textbf{GR00T N1.7}} \\
\cmidrule(lr){2-4}\cmidrule(l){5-7}
\textbf{Task} & \textbf{Proxy-only} & \textbf{Full} & \textbf{$\Delta$} & \textbf{Proxy-only} & \textbf{Full} & \textbf{$\Delta$} \\
\midrule
Drawer (Banana) & 56 & \textbf{90} & $+34$ & 2 & \textbf{86} & $+84$ \\
Sink (Bowl) & 36 & \textbf{74} & $+38$ & 40 & \textbf{68} & $+28$ \\
Cabinet (Cola) & 56 & \textbf{68} & $+12$ & 56 & \textbf{66} & $+10$ \\
Shelf (Bag) & 20 & \textbf{82} & $+62$ & 46 & \textbf{58} & $+12$ \\
\midrule
\textbf{Mean} & 42.0 & \cellcolor{ourshldark}\textbf{78.5} & $+36.5$ & 36.0 & \cellcolor{ourshldark}\textbf{69.5} & $+33.5$ \\
\bottomrule
\end{tabular*}
\end{table}

\noindent\textbf{Proxy geometry completion.}\enspace
Comparing 50-trajectory replay on raw depth meshes (\textbf{Obs.}) vs.\ VLM-completed proxies (\textbf{Comp.}; Table~\ref{tab:geometry-ablation}), raw depth suffices only when supports are directly visible (\textit{Shelf}), whereas occluded supports (\textit{Sink}) suffer frequent misses.

\noindent\textbf{Observation generation.}
With trajectories fixed, training on coarse proxy renderings (\textbf{Proxy-only}) vs.\ generated observations (\textbf{Full}; Table~\ref{tab:ablation}) shows that untextured proxy surfaces induce close-range domain shift on both backbones, which video generation resolves. Conditioning the same video model on raw point-cloud renders instead of our proxies yields holes and floaters (Supp.~Sec.~A).

\noindent\textbf{Synthesis cost.}
A proxy and three seed trajectories average \$4.63 ($\sim$18\,min) per scene, and two-stage denoising adds \$0.012 per 15\,s wrist clip ($\sim$108\,s on one RTX~5090). At 100 demonstrations per scene, the estimated synthesis cost averages less than \$0.06 per 15-second demonstration across the four Piper tasks (Fig.~\ref{fig:problem}), equivalent to about \$14 per hour of wrist-camera data. For context, Zhang et al.~\cite{zhang2026datafarm} report a full-service teleoperation quote of \$117 per usable hour of data in China.

\section{Conclusion}
\label{sec:conclusion}
We presented \method{}, an R2S2R framework decoupling simulation from visual synthesis via a coarse yet reliable proxy scene.
Modeling trial-verified proxy geometry, augmenting seed skills, and generating observations from proxy renders, \method{} resolves occluded interaction failures and close-range artifacts without multi-view scene reconstruction.
On four Piper tasks, \method{} reaches $1.7\times$ the strongest real-robot baseline (73.8\% vs.\ 42.5\%) and approaches privileged training on $\pi_{0.5}$ and GR00T N1.7.
Transparent and deformable objects remain future work.

{\small
\bibliographystyle{ieeenat_fullname}
\bibliography{references}

\begin{thebibliography}{77}
\providecommand{\natexlab}[1]{#1}
\providecommand{\url}[1]{\texttt{#1}}
\expandafter\ifx\csname urlstyle\endcsname\relax
  \providecommand{\doi}[1]{doi: #1}\else
  \providecommand{\doi}{doi: \begingroup \urlstyle{rm}\Url}\fi

\bibitem[Amin et~al.(2026)Amin, Aniceto, Balakrishna, Black, Conley, Connors, Darpinian, Dhabalia, Carlo, Driess, et~al.]{physicalintelligence2025pistar06}
Ali Amin, Raichelle Aniceto, Ashwin Balakrishna, Kevin Black, Ken Conley, Grace~B. Connors, James Darpinian, Karan Dhabalia, Jared~Di Carlo, Danny Driess, et~al.
\newblock {$\pi^{*}_{0.6}$}: A {VLA} that learns from experience.
\newblock In \emph{Proceedings of Robotics: Science and Systems (RSS)}, 2026.

\bibitem[Black et~al.(2025{\natexlab{a}})Black, Brown, Darpinian, Dhabalia, Driess, Esmail, Equi, Finn, Fusai, Galliker, et~al.]{physicalintelligence2025pi05}
Kevin Black, Noah Brown, James Darpinian, Karan Dhabalia, Danny Driess, Adnan Esmail, Michael~Robert Equi, Chelsea Finn, Niccolo Fusai, Manuel~Y. Galliker, et~al.
\newblock {$\pi_{0.5}$}: A vision-language-action model with open-world generalization.
\newblock In \emph{Conference on Robot Learning (CoRL)}, pages 17--40, 2025{\natexlab{a}}.

\bibitem[Black et~al.(2025{\natexlab{b}})Black, Brown, Driess, Esmail, Equi, Finn, Fusai, Groom, Hausman, Ichter, et~al.]{black2024pi0}
Kevin Black, Noah Brown, Danny Driess, Adnan Esmail, Michael Equi, Chelsea Finn, Niccolo Fusai, Lachy Groom, Karol Hausman, Brian Ichter, et~al.
\newblock {$\pi_0$}: A vision-language-action flow model for general robot control.
\newblock In \emph{Proceedings of Robotics: Science and Systems (RSS)}, 2025{\natexlab{b}}.

\bibitem[Brohan et~al.(2023)Brohan, Brown, Carbajal, Chebotar, Dabis, Finn, Gopalakrishnan, Hausman, Herzog, Hsu, et~al.]{brohan2022rt1}
Anthony Brohan, Noah Brown, Justice Carbajal, Yevgen Chebotar, Joseph Dabis, Chelsea Finn, Keerthana Gopalakrishnan, Karol Hausman, Alex Herzog, Jasmine Hsu, et~al.
\newblock {RT-1}: Robotics transformer for real-world control at scale.
\newblock In \emph{Proceedings of Robotics: Science and Systems (RSS)}, 2023.

\bibitem[Bu et~al.(2025)Bu, Cai, Chen, Cui, Ding, Feng, Gao, He, Hu, Huang, et~al.]{bu2025agibot}
Qingwen Bu, Jisong Cai, Li Chen, Xiuqi Cui, Yan Ding, Siyuan Feng, Shenyuan Gao, Xindong He, Xuan Hu, Xu Huang, et~al.
\newblock {AgiBot World Colosseo}: A large-scale manipulation platform for scalable and intelligent embodied systems.
\newblock In \emph{IEEE/RSJ International Conference on Intelligent Robots and Systems (IROS)}, pages 3549--3556, 2025.

\bibitem[Carion et~al.(2026)Carion, Gustafson, Hu, Debnath, Hu, Sur{\'\i}s, Ryali, Alwala, Khedr, Huang, et~al.]{carion2026sam3}
Nicolas Carion, Laura Gustafson, Yuan-Ting Hu, Shoubhik Debnath, Ronghang Hu, D{\'\i}dac Sur{\'\i}s, Chaitanya Ryali, Kalyan~Vasudev Alwala, Haitham Khedr, Andrew Huang, et~al.
\newblock {SAM 3}: Segment anything with concepts.
\newblock In \emph{International Conference on Learning Representations (ICLR)}, 2026.

\bibitem[Chen et~al.(2025{\natexlab{a}})Chen, Chen, Chen, Cai, Liu, Li, Liang, Lin, Ge, Gu, et~al.]{chen2025robotwin2}
Tianxing Chen, Zanxin Chen, Baijun Chen, Zijian Cai, Yibin Liu, Zixuan Li, Qiwei Liang, Xianliang Lin, Yiheng Ge, Zhenyu Gu, et~al.
\newblock {RoboTwin 2.0}: A scalable data generator and benchmark with strong domain randomization for robust bimanual robotic manipulation.
\newblock \emph{arXiv preprint arXiv:2506.18088}, 2025{\natexlab{a}}.

\bibitem[Chen et~al.(2026)Chen, Chu, Gleize, Liang, Sax, Tang, Wang, Guo, Hardin, Li, et~al.]{chen2026sam3d}
Xingyu Chen, Fu-Jen Chu, Pierre Gleize, Kevin~J. Liang, Alexander Sax, Hao Tang, Weiyao Wang, Michelle Guo, Thibaut Hardin, Xiang Li, et~al.
\newblock {SAM 3D}: {3Dfy} anything in images.
\newblock In \emph{Proceedings of the IEEE/CVF Conference on Computer Vision and Pattern Recognition (CVPR)}, pages 7220--7232, 2026.

\bibitem[Chen et~al.(2025{\natexlab{b}})Chen, Tian, Liu, Zhou, Li, and Zhao]{chen2025conrft}
Yuhui Chen, Shuai Tian, Shugao Liu, Yingting Zhou, Haoran Li, and Dongbin Zhao.
\newblock {ConRFT}: A reinforced fine-tuning method for {VLA} models via consistency policy.
\newblock In \emph{Proceedings of Robotics: Science and Systems (RSS)}, 2025{\natexlab{b}}.

\bibitem[Chi et~al.(2023)Chi, Feng, Du, Xu, Cousineau, Burchfiel, and Song]{chi2023diffusion}
Cheng Chi, Siyuan Feng, Yilun Du, Zhenjia Xu, Eric Cousineau, Benjamin Burchfiel, and Shuran Song.
\newblock Diffusion policy: Visuomotor policy learning via action diffusion.
\newblock In \emph{Proceedings of Robotics: Science and Systems (RSS)}, 2023.

\bibitem[Chi et~al.(2024)Chi, Xu, Pan, Cousineau, Burchfiel, Feng, Tedrake, and Song]{chi2024umi}
Cheng Chi, Zhenjia Xu, Chuer Pan, Eric Cousineau, Benjamin Burchfiel, Siyuan Feng, Russ Tedrake, and Shuran Song.
\newblock Universal manipulation interface: In-the-wild robot teaching without in-the-wild robots.
\newblock In \emph{Proceedings of Robotics: Science and Systems (RSS)}, 2024.

\bibitem[Dai et~al.(2025)Dai, Wong, Jiang, Wang, Gokmen, Zhang, Wu, and Fei-Fei]{dai2025acdc}
Tianyuan Dai, Josiah Wong, Yunfan Jiang, Chen Wang, Cem Gokmen, Ruohan Zhang, Jiajun Wu, and Li Fei-Fei.
\newblock Automated creation of digital cousins for robust policy learning.
\newblock In \emph{Conference on Robot Learning (CoRL)}, pages 4912--4943, 2025.

\bibitem[de~Lutio et~al.(2026)de~Lutio, Fischer, Chang, Zhang, Wu, Ren, Shen, Tothova, Gojcic, and Turki]{artifixer}
Riccardo de Lutio, Tobias Fischer, Yen-Yu Chang, Yuxuan Zhang, Jay~Zhangjie Wu, Xuanchi Ren, Tianchang Shen, Katarina Tothova, Zan Gojcic, and Haithem Turki.
\newblock {ArtiFixer}: Enhancing and extending {3D} reconstruction with auto-regressive diffusion models.
\newblock In \emph{ACM SIGGRAPH Conference Papers}, 2026.

\bibitem[Edstedt et~al.(2025)Edstedt, Nordstr{\"o}m, Zhang, B{\"o}kman, Astermark, Larsson, Heyden, Kahl, Wadenb{\"a}ck, and Felsberg]{edstedt2025romav2}
Johan Edstedt, David Nordstr{\"o}m, Yushan Zhang, Georg B{\"o}kman, Jonathan Astermark, Viktor Larsson, Anders Heyden, Fredrik Kahl, M{\aa}rten Wadenb{\"a}ck, and Michael Felsberg.
\newblock {RoMa v2}: Harder better faster denser feature matching.
\newblock \emph{arXiv preprint arXiv:2511.15706}, 2025.

\bibitem[Fang et~al.(2025)Fang, Yang, Zhu, Zheng, Bertasius, Szafir, and Ding]{fang2025rebot}
Yu Fang, Yue Yang, Xinghao Zhu, Kaiyuan Zheng, Gedas Bertasius, Daniel Szafir, and Mingyu Ding.
\newblock {ReBot}: Scaling robot learning with real-to-sim-to-real robotic video synthesis.
\newblock In \emph{IEEE/RSJ International Conference on Intelligent Robots and Systems (IROS)}, 2025.

\bibitem[Fu et~al.(2026)Fu, Yu, El-Refai, Kou, Xue, Huang, Xiao, Wang, Fei-Fei, Shi, et~al.]{fu2026capx}
Max Fu, Justin Yu, Karim El-Refai, Ethan Kou, Haoru Xue, Huang Huang, Wenli Xiao, Guanzhi Wang, Li Fei-Fei, Guanya Shi, et~al.
\newblock {CaP-X}: A framework for benchmarking and improving coding agents for robot manipulation.
\newblock \emph{arXiv preprint arXiv:2603.22435}, 2026.

\bibitem[Fu et~al.(2024)Fu, Zhao, and Finn]{fu2024mobilealoha}
Zipeng Fu, Tony~Z. Zhao, and Chelsea Finn.
\newblock {Mobile ALOHA}: Learning bimanual mobile manipulation using low-cost whole-body teleoperation.
\newblock In \emph{Conference on Robot Learning (CoRL)}, 2024.

\bibitem[Garrett et~al.(2024)Garrett, Mandlekar, Wen, and Fox]{garrett2025skillmimicgen}
Caelan~Reed Garrett, Ajay Mandlekar, Bowen Wen, and Dieter Fox.
\newblock {SkillMimicGen}: Automated demonstration generation for efficient skill learning and deployment.
\newblock In \emph{Conference on Robot Learning (CoRL)}, 2024.

\bibitem[Gong et~al.(2025)Gong, Zhang, Shang, Minniti, Patel, Pepe, Yan, Gundogdu, Kapelyukh, Abbas, et~al.]{gong2025anytask}
Ran Gong, Xiaohan Zhang, Jinghuan Shang, Maria~Vittoria Minniti, Jigarkumar Patel, Valerio Pepe, Riedana Yan, Ahmet Gundogdu, Ivan Kapelyukh, Ali Abbas, et~al.
\newblock {AnyTask}: An automated task and data generation framework for advancing sim-to-real policy learning.
\newblock \emph{arXiv preprint arXiv:2512.17853}, 2025.

\bibitem[{Google DeepMind}(2026)]{google2026geminiomni}
{Google DeepMind}.
\newblock {Gemini Omni 1.2 Flash} model card.
\newblock \url{https://deepmind.google/models/model-cards/gemini-omni-1-2-flash/}, 2026.

\bibitem[Gu et~al.(2026)Gu, Kang, Lin, Wang, Wu, Xie, Huang, Ge, Gong, Li, et~al.]{gu2025igen}
Chenghao Gu, Haolan Kang, Junchao Lin, Jinghe Wang, Duo Wu, Shuzhao Xie, Fanding Huang, Junchen Ge, Ziyang Gong, Letian Li, et~al.
\newblock {IGen}: Scalable data generation for robot learning from open-world images.
\newblock In \emph{Proceedings of the IEEE/CVF Conference on Computer Vision and Pattern Recognition (CVPR)}, 2026.

\bibitem[Han et~al.(2026)Han, Liu, Chen, Yu, Lyu, Tian, Wang, Zhang, and Pang]{han2025re3sim}
Xiaoshen Han, Minghuan Liu, Yilun Chen, Junqiu Yu, Xiaoyang Lyu, Yang Tian, Bolun Wang, Weinan Zhang, and Jiangmiao Pang.
\newblock {Re$^3$Sim}: Generating high-fidelity simulation data via {3D}-photorealistic real-to-sim for robotic manipulation.
\newblock In \emph{IEEE International Conference on Robotics and Automation (ICRA)}, 2026.

\bibitem[Hu et~al.(2026)Hu, Mihajlovic, Duong, Lipson, Dong, Delaunoy, Richter, and Koltun]{hu2026depthpro2}
Peiyun Hu, Marko Mihajlovic, Lyndon Duong, Lahav Lipson, Wei Dong, Ama{\"e}l Delaunoy, Stephan~R. Richter, and Vladlen Koltun.
\newblock {Depth Pro 2}: Sharp and temporally consistent metric monocular depth.
\newblock \emph{arXiv preprint arXiv:2611.26603}, 2026.

\bibitem[Hua et~al.(2024)Hua, Liu, Macaluso, Lin, Zhang, Xu, and Wang]{hua2024gensim2}
Pu Hua, Minghuan Liu, Annabella Macaluso, Yunfeng Lin, Weinan Zhang, Huazhe Xu, and Lirui Wang.
\newblock {GenSim2}: Scaling robot data generation with multi-modal and reasoning {LLMs}.
\newblock In \emph{Conference on Robot Learning (CoRL)}, 2024.

\bibitem[Huang et~al.(2026)Huang, Ai, Chen, Wang, Du, Liu, Yang, Fei-Fei, and Wu]{huang2026roborender}
Huang Huang, Wensi Ai, Ziyu Chen, Youhui Wang, Zijian Du, Yang Liu, Jiaolong Yang, Li Fei-Fei, and Jiajun Wu.
\newblock {RoboRender}: Robot-oriented video generation for visual sim-to-real transfer.
\newblock \emph{arXiv preprint arXiv:2610.09254}, 2026.

\bibitem[Huang et~al.(2023)Huang, Wang, Zhang, Li, Wu, and Fei-Fei]{huang2023voxposer}
Wenlong Huang, Chen Wang, Ruohan Zhang, Yunzhu Li, Jiajun Wu, and Li Fei-Fei.
\newblock {VoxPoser}: Composable 3{D} value maps for robotic manipulation with language models.
\newblock In \emph{Conference on Robot Learning (CoRL)}, 2023.

\bibitem[Huang et~al.(2024)Huang, Wang, Li, Zhang, and Fei-Fei]{huang2024rekep}
Wenlong Huang, Chen Wang, Yunzhu Li, Ruohan Zhang, and Li Fei-Fei.
\newblock {ReKep}: Spatio-temporal reasoning of relational keypoint constraints for robotic manipulation.
\newblock In \emph{Conference on Robot Learning (CoRL)}, 2024.

\bibitem[Jain et~al.(2025)Jain, Zhang, Arora, Chen, Torne, Irshad, Zakharov, Wang, Levine, Finn, et~al.]{jain2025polaris}
Arhan Jain, Mingtong Zhang, Kanav Arora, William Chen, Marcel Torne, Muhammad~Zubair Irshad, Sergey Zakharov, Yue Wang, Sergey Levine, Chelsea Finn, et~al.
\newblock {PolaRiS}: Scalable real-to-sim evaluations for generalist robot policies.
\newblock \emph{arXiv preprint arXiv:2512.16881}, 2025.

\bibitem[Jia et~al.(2026)Jia, Zhang, Zhang, Wu, Yu, Wang, Jiang, Li, Cao, Yu, et~al.]{gsplayground2026code}
Yufei Jia, Heng Zhang, Ziheng Zhang, Junzhe Wu, Mingrui Yu, Zifan Wang, Dixuan Jiang, Zheng Li, Chenyu Cao, Zhuoyuan Yu, et~al.
\newblock {GS-Playground}: A high-throughput photorealistic simulator for vision-informed robot learning.
\newblock In \emph{Proceedings of Robotics: Science and Systems (RSS)}, 2026.

\bibitem[Jiang et~al.(2025{\natexlab{a}})Jiang, Mao, Xu, Lu, Ren, Jin, Xu, Yu, Pang, Zhao, Lin, and Dai]{jiang2025anysplat}
Lihan Jiang, Yucheng Mao, Linning Xu, Tao Lu, Kerui Ren, Yichen Jin, Xudong Xu, Mulin Yu, Jiangmiao Pang, Feng Zhao, Dahua Lin, and Bo Dai.
\newblock {AnySplat}: Feed-forward {3D} {Gaussian} {Splatting} from unconstrained views.
\newblock \emph{ACM Transactions on Graphics}, 44\penalty0 (6):\penalty0 257:1--257:16, 2025{\natexlab{a}}.

\bibitem[Jiang et~al.(2025{\natexlab{b}})Jiang, Xie, Lin, Xu, Wan, Mandlekar, Fan, and Zhu]{jiang2025dexmimicgen}
Zhenyu Jiang, Yuqi Xie, Kevin Lin, Zhenjia Xu, Weikang Wan, Ajay Mandlekar, Linxi Fan, and Yuke Zhu.
\newblock {DexMimicGen}: Automated data generation for bimanual dexterous manipulation via imitation learning.
\newblock In \emph{IEEE International Conference on Robotics and Automation (ICRA)}, 2025{\natexlab{b}}.

\bibitem[Jing et~al.(2025)Jing, Yang, Ao, Xiao, Jiang, and Bai]{jing2025humanoidgen}
Zhi Jing, Siyuan Yang, Jicong Ao, Ting Xiao, Yugang Jiang, and Chenjia Bai.
\newblock {HumanoidGen}: Data generation for bimanual dexterous manipulation via {LLM} reasoning.
\newblock \emph{arXiv preprint arXiv:2507.00833}, 2025.

\bibitem[Khazatsky et~al.(2024)Khazatsky, Pertsch, Nair, Balakrishna, Dasari, Karamcheti, Nasiriany, Srirama, Chen, Ellis, et~al.]{khazatsky2024droid}
Alexander Khazatsky, Karl Pertsch, Suraj Nair, Ashwin Balakrishna, Sudeep Dasari, Siddharth Karamcheti, Soroush Nasiriany, Mohan Srirama, Lawrence~Yunliang Chen, Kirsty Ellis, et~al.
\newblock {DROID}: A large-scale in-the-wild robot manipulation dataset.
\newblock In \emph{Proceedings of Robotics: Science and Systems (RSS)}, 2024.

\bibitem[Kim et~al.(2024)Kim, Pertsch, Karamcheti, Xiao, Balakrishna, Nair, Rafailov, Foster, Lam, Sanketi, et~al.]{kim2024openvla}
Moo~Jin Kim, Karl Pertsch, Siddharth Karamcheti, Ted Xiao, Ashwin Balakrishna, Suraj Nair, Rafael Rafailov, Ethan~P. Foster, Grace Lam, Pannag~R. Sanketi, et~al.
\newblock {OpenVLA}: An open-source vision-language-action model.
\newblock In \emph{Conference on Robot Learning (CoRL)}, 2024.

\bibitem[Kim et~al.(2025)Kim, Finn, and Liang]{kim2025oft}
Moo~Jin Kim, Chelsea Finn, and Percy Liang.
\newblock Fine-tuning vision-language-action models: Optimizing speed and success.
\newblock In \emph{Proceedings of Robotics: Science and Systems (RSS)}, 2025.

\bibitem[Li et~al.(2024{\natexlab{a}})Li, Hsu, Gu, Pertsch, Mees, Walke, Fu, Lunawat, Sieh, Kirmani, et~al.]{li2024simplerenv}
Xuanlin Li, Kyle Hsu, Jiayuan Gu, Karl Pertsch, Oier Mees, Homer~Rich Walke, Chuyuan Fu, Ishikaa Lunawat, Isabel Sieh, Sean Kirmani, et~al.
\newblock Evaluating real-world robot manipulation policies in simulation.
\newblock In \emph{Conference on Robot Learning (CoRL)}, 2024{\natexlab{a}}.

\bibitem[Li et~al.(2024{\natexlab{b}})Li, Li, Zhang, Zhang, Jia, Wang, Fan, Tseng, and Wang]{li2024robogsim}
Xinhai Li, Jialin Li, Ziheng Zhang, Rui Zhang, Fan Jia, Tiancai Wang, Haoqiang Fan, Kuo-Kun Tseng, and Ruiping Wang.
\newblock {RoboGSim}: A {Real2Sim2Real} robotic {Gaussian} splatting simulator.
\newblock \emph{arXiv preprint arXiv:2411.11839}, 2024{\natexlab{b}}.

\bibitem[Lin et~al.(2025)Lin, Ragunath, McAlinden, Prasad, Wu, Zhu, and Bohg]{lin2025cpgen}
Kevin Lin, Varun Ragunath, Andrew McAlinden, Aaditya Prasad, Jimmy Wu, Yuke Zhu, and Jeannette Bohg.
\newblock Constraint-preserving data generation for visuomotor policy learning.
\newblock \emph{arXiv preprint arXiv:2508.03944}, 2025.

\bibitem[Liu et~al.(2025)Liu, Wu, Li, Tan, Chen, Wang, Xu, Su, and Zhu]{liu2024rdt1b}
Songming Liu, Lingxuan Wu, Bangguo Li, Hengkai Tan, Huayu Chen, Zhengyi Wang, Ke Xu, Hang Su, and Jun Zhu.
\newblock {RDT-1B}: A diffusion foundation model for bimanual manipulation.
\newblock In \emph{International Conference on Learning Representations (ICLR)}, 2025.

\bibitem[Lu et~al.(2026{\natexlab{a}})Lu, Shen, Wang, Liu, Xu, Xie, Xu, Jiang, Yang, Xie, et~al.]{lu2026worldcomposer}
Jasper Lu, Zhenhao Shen, Yuanfei Wang, Shugao Liu, Shengqiang Xu, Shawn Xie, Jingkai Xu, Feng Jiang, Jade Yang, Chen Xie, et~al.
\newblock {WorldComposer}: Generative high-fidelity simulation with digital cousins for generalizable robot learning and evaluation.
\newblock In \emph{Advances in Neural Information Processing Systems (NeurIPS)}, 2026{\natexlab{a}}.

\bibitem[Lu et~al.(2026{\natexlab{b}})Lu, Wu, Kou, Lin, Fu, Xiao, Mandlekar, Xu, Shi, Goldberg, et~al.]{lu2026aspire}
Runyu Lu, Yubo Wu, Ethan Kou, Haotian Lin, Letian Fu, Wenli Xiao, Ajay Mandlekar, Yinzhen Xu, Guanya Shi, Ken Goldberg, et~al.
\newblock {ASPIRE}: Agentic skills discovery for robotics.
\newblock \emph{arXiv preprint arXiv:2607.00272}, 2026{\natexlab{b}}.
\newblock Also presented at the {CoRL} 2026 Workshop on Agentic Robotics.

\bibitem[Luo et~al.(2025)Luo, Xu, Wu, and Levine]{luo2025hilserl}
Jianlan Luo, Charles Xu, Jeffrey Wu, and Sergey Levine.
\newblock Precise and dexterous robotic manipulation via human-in-the-loop reinforcement learning.
\newblock \emph{Science Robotics}, 10\penalty0 (105):\penalty0 eads5033, 2025.

\bibitem[Maddukuri et~al.(2025)Maddukuri, Jiang, Chen, Nasiriany, Xie, Fang, Huang, Wang, Xu, Chernyadev, et~al.]{maddukuri2025simandreal}
Abhiram Maddukuri, Zhenyu Jiang, Lawrence~Yunliang Chen, Soroush Nasiriany, Yuqi Xie, Yu Fang, Wenqi Huang, Zu Wang, Zhenjia Xu, Nikita Chernyadev, et~al.
\newblock Sim-and-real co-training: A simple recipe for vision-based robotic manipulation.
\newblock In \emph{Proceedings of Robotics: Science and Systems (RSS)}, 2025.

\bibitem[Mandlekar et~al.(2023)Mandlekar, Nasiriany, Wen, Akinola, Narang, Fan, Zhu, and Fox]{mandlekar2023mimicgen}
Ajay Mandlekar, Soroush Nasiriany, Bowen Wen, Iretiayo Akinola, Yashraj Narang, Linxi Fan, Yuke Zhu, and Dieter Fox.
\newblock {MimicGen}: A data generation system for scalable robot learning using human demonstrations.
\newblock In \emph{Conference on Robot Learning (CoRL)}, pages 1820--1864, 2023.

\bibitem[Mu et~al.(2025)Mu, Chen, Chen, Peng, Lan, Gao, Liang, Yu, Zou, Xu, et~al.]{mu2025robotwin}
Yao Mu, Tianxing Chen, Zanxin Chen, Shijia Peng, Zhiqian Lan, Zeyu Gao, Zhixuan Liang, Qiaojun Yu, Yude Zou, Mingkun Xu, et~al.
\newblock {RoboTwin}: Dual-arm robot benchmark with generative digital twins.
\newblock In \emph{Proceedings of the IEEE/CVF Conference on Computer Vision and Pattern Recognition (CVPR)}, 2025.

\bibitem[{NVIDIA}(2026)]{nvidia2026gr00tn17}
{NVIDIA}.
\newblock {Isaac GR00T N1.7}: A foundation model for generalist robots.
\newblock \url{https://github.com/NVIDIA/Isaac-GR00T}, 2026.

\bibitem[{NVIDIA} et~al.(2025){NVIDIA}, Bjorck, Casta{\~n}eda, Cherniadev, Da, Ding, Fan, Fang, Fox, Hu, et~al.]{nvidia2025gr00tn1}
{NVIDIA}, Johan Bjorck, Fernando Casta{\~n}eda, Nikita Cherniadev, Xingye Da, Runyu Ding, Linxi Fan, Yu Fang, Dieter Fox, Fengyuan Hu, et~al.
\newblock {GR00T N1}: An open foundation model for generalist humanoid robots.
\newblock \emph{arXiv preprint arXiv:2503.14734}, 2025.

\bibitem[{NVIDIA Isaac Lab-Arena Contributors}(2025)]{isaaclabarena2025}
{NVIDIA Isaac Lab-Arena Contributors}.
\newblock {Isaac Lab-Arena}: Composable environment creation and policy evaluation for robotics simulation.
\newblock \url{https://github.com/isaac-sim/IsaacLab-Arena}, 2025.

\bibitem[{Octo Model Team} et~al.(2024){Octo Model Team}, Ghosh, Walke, Pertsch, Black, Mees, Dasari, Hejna, Xu, Luo, et~al.]{octo2024}
{Octo Model Team}, Dibya Ghosh, Homer Walke, Karl Pertsch, Kevin Black, Oier Mees, Sudeep Dasari, Joey Hejna, Charles Xu, Jianlan Luo, et~al.
\newblock {Octo}: An open-source generalist robot policy.
\newblock In \emph{Proceedings of Robotics: Science and Systems (RSS)}, 2024.

\bibitem[{Open X-Embodiment Collaboration}(2024)]{openx2023}
{Open X-Embodiment Collaboration}.
\newblock Open {X-Embodiment}: Robotic learning datasets and {RT-X} models.
\newblock In \emph{IEEE International Conference on Robotics and Automation (ICRA)}, 2024.

\bibitem[Qureshi et~al.(2025)Qureshi, Garg, Yandun, Held, Kantor, and Silwal]{qureshi2024splatsim}
Mohammad~Nomaan Qureshi, Sparsh Garg, Francisco Yandun, David Held, George Kantor, and Abhisesh Silwal.
\newblock {SplatSim}: Zero-shot {Sim2Real} transfer of {RGB} manipulation policies using {Gaussian} splatting.
\newblock In \emph{IEEE International Conference on Robotics and Automation (ICRA)}, 2025.

\bibitem[Ranawaka et~al.(2026)Ranawaka, Wong, Pai, Chu, Dai, Moghani, Yin, Jiang, Durbano, Huynh, et~al.]{ranawaka2026simfoundry}
Nadun Ranawaka, Josiah Wong, Wei-Lin Pai, Wei-Teng Chu, Tianyuan Dai, Masoud Moghani, Hang Yin, Yunfan Jiang, Wesley Durbano, Brandon Huynh, et~al.
\newblock {SimFoundry}: Modular and automated scene generation for policy learning and evaluation.
\newblock In \emph{Conference on Robot Learning (CoRL)}, 2026.

\bibitem[Shen et~al.(2026)Shen, Bahmani, He, Srinivasan, Cao, Ren, Li, Wang, Sharp, Gojcic, et~al.]{shen2026lyra2}
Tianchang Shen, Sherwin Bahmani, Kai He, Sangeetha~Grama Srinivasan, Tianshi Cao, Jiawei Ren, Ruilong Li, Zian Wang, Nicholas Sharp, Zan Gojcic, et~al.
\newblock {Lyra 2.0}: Explorable generative {3D} worlds.
\newblock In \emph{ACM SIGGRAPH Asia Conference Papers}, 2026.

\bibitem[Sundaralingam et~al.(2023)Sundaralingam, Hari, Fishman, Garrett, Wyk, Blukis, Millane, Oleynikova, Handa, Ramos, et~al.]{sundaralingam2023curobo}
Balakumar Sundaralingam, Siva Kumar~Sastry Hari, Adam Fishman, Caelan Garrett, Karl~Van Wyk, Valts Blukis, Alexander Millane, Helen Oleynikova, Ankur Handa, Fabio Ramos, et~al.
\newblock {cuRobo}: Parallelized collision-free minimum-jerk robot motion generation.
\newblock \emph{arXiv preprint arXiv:2310.17274}, 2023.

\bibitem[Tan et~al.(2026)Tan, Sun, Qin, Adai, Fu, Zhou, Zhang, Xu, Zhu, Shen, et~al.]{tan2026lingbotdepth}
Bin Tan, Changjiang Sun, Xiage Qin, Hanat Adai, Zelin Fu, Tianxiang Zhou, Han Zhang, Yinghao Xu, Xing Zhu, Yujun Shen, et~al.
\newblock Masked depth modeling for spatial perception.
\newblock \emph{arXiv preprint arXiv:2601.17895}, 2026.

\bibitem[Tobin et~al.(2017)Tobin, Fong, Ray, Schneider, Zaremba, and Abbeel]{tobin2017domain}
Josh Tobin, Rachel Fong, Alex Ray, Jonas Schneider, Wojciech Zaremba, and Pieter Abbeel.
\newblock Domain randomization for transferring deep neural networks from simulation to the real world.
\newblock In \emph{IEEE/RSJ International Conference on Intelligent Robots and Systems (IROS)}, pages 23--30, 2017.

\bibitem[{Viggle AI}(2026)]{viggle2026meridian}
{Viggle AI}.
\newblock Meridian: A new perspective on space and time.
\newblock \url{https://huggingface.co/Viggle/Meridian}, 2026.

\bibitem[Villasevil et~al.(2024)Villasevil, Simeonov, Li, Chan, Chen, Gupta, and Agrawal]{torne2024rialto}
Marcel~Torne Villasevil, Anthony Simeonov, Zechu Li, April Chan, Tao Chen, Abhishek Gupta, and Pulkit Agrawal.
\newblock Reconciling reality through simulation: A real-to-sim-to-real approach for robust manipulation.
\newblock In \emph{Proceedings of Robotics: Science and Systems (RSS)}, 2024.

\bibitem[Vuong et~al.(2026)Vuong, Ramanan, and Narasimhan]{vuong2026fixanything}
Khiem Vuong, Deva Ramanan, and Srinivasa~G. Narasimhan.
\newblock {FixAnything}: 3{D}-consistent rendering refinement via video generative priors.
\newblock In \emph{Proceedings of the European Conference on Computer Vision (ECCV)}, 2026.

\bibitem[Walke et~al.(2023)Walke, Black, Zhao, Vuong, Zheng, Hansen-Estruch, He, Myers, Kim, Du, et~al.]{walke2023bridgedata}
Homer~Rich Walke, Kevin Black, Tony~Z. Zhao, Quan Vuong, Chongyi Zheng, Philippe Hansen-Estruch, Andre~Wang He, Vivek Myers, Moo~Jin Kim, Max Du, et~al.
\newblock {BridgeData V2}: A dataset for robot learning at scale.
\newblock In \emph{Conference on Robot Learning (CoRL)}, 2023.

\bibitem[Wang et~al.(2024)Wang, Xian, Chen, Wang, Wang, Fragkiadaki, Erickson, Held, and Gan]{wang2024robogen}
Yufei Wang, Zhou Xian, Feng Chen, Tsun-Hsuan Wang, Yian Wang, Katerina Fragkiadaki, Zackory Erickson, David Held, and Chuang Gan.
\newblock {RoboGen}: Towards unleashing infinite data for automated robot learning via generative simulation.
\newblock In \emph{International Conference on Machine Learning (ICML)}, 2024.

\bibitem[Wen et~al.(2024)Wen, Yang, Kautz, and Birchfield]{wen2024foundationpose}
Bowen Wen, Wei Yang, Jan Kautz, and Stan Birchfield.
\newblock {FoundationPose}: Unified {6D} pose estimation and tracking of novel objects.
\newblock In \emph{Proceedings of the IEEE/CVF Conference on Computer Vision and Pattern Recognition (CVPR)}, pages 17868--17879, 2024.

\bibitem[{World Labs}(2026)]{worldlabs2026atlas}
{World Labs}.
\newblock {Atlas}: A world model for spatial intelligence.
\newblock \url{https://www.worldlabs.ai/blog/atlas}, 2026.

\bibitem[Xia et~al.(2025)Xia, Su, Memmel, Jain, Yu, Mbiziwo-Tiapo, Farhadi, Gupta, Wang, and Ma]{xia2025drawer}
Hongchi Xia, Entong Su, Marius Memmel, Arhan Jain, Raymond Yu, Numfor Mbiziwo-Tiapo, Ali Farhadi, Abhishek Gupta, Shenlong Wang, and Wei-Chiu Ma.
\newblock {DRAWER}: Digital reconstruction and articulation with environment realism.
\newblock In \emph{Proceedings of the IEEE/CVF Conference on Computer Vision and Pattern Recognition (CVPR)}, 2025.

\bibitem[Xu et~al.(2026)Xu, Springenberg, Equi, Amin, Esmail, Levine, and Ke]{xu2026rltoken}
Charles Xu, Jost~Tobias Springenberg, Michael Equi, Ali Amin, Adnan Esmail, Sergey Levine, and Liyiming Ke.
\newblock {RL Token}: Bootstrapping online {RL} with vision-language-action models.
\newblock In \emph{Conference on Robot Learning (CoRL)}, 2026.

\bibitem[Xue et~al.(2025)Xue, Deng, Chen, Wang, Yuan, and Xu]{xue2025demogen}
Zhengrong Xue, Shuying Deng, Zhenyang Chen, Yixuan Wang, Zhecheng Yuan, and Huazhe Xu.
\newblock {DemoGen}: Synthetic demonstration generation for data-efficient visuomotor policy learning.
\newblock In \emph{Proceedings of Robotics: Science and Systems (RSS)}, 2025.

\bibitem[Yeshwanth et~al.(2023)Yeshwanth, Liu, Nie{\ss}ner, and Dai]{yeshwanth2023scannetpp}
Chandan Yeshwanth, Yueh-Cheng Liu, Matthias Nie{\ss}ner, and Angela Dai.
\newblock {ScanNet++}: A high-fidelity dataset of 3{D} indoor scenes.
\newblock In \emph{Proceedings of the IEEE/CVF International Conference on Computer Vision (ICCV)}, pages 12--22, 2023.

\bibitem[Yin et~al.(2026)Yin, Huang, Yang, Wang, Zhao, Xu, Sun, Hou, Li, Wu, et~al.]{yin2026geniesim30}
Chenghao Yin, Da Huang, Di Yang, Jichao Wang, Nanshu Zhao, Chen Xu, Wenjun Sun, Linjie Hou, Zhijun Li, Junhui Wu, et~al.
\newblock {Genie Sim 3.0}: A high-fidelity comprehensive simulation platform for humanoid robot.
\newblock \emph{arXiv preprint arXiv:2601.02078}, 2026.

\bibitem[Yu et~al.(2026)Yu, Wang, Guo, Lin, Xu, Zang, Zhang, Wu, Zhu, Hu, et~al.]{yu2025rlinf}
Chao Yu, Yuanqing Wang, Zhen Guo, Hao Lin, Si Xu, Hongzhi Zang, Quanlu Zhang, Yongji Wu, Chunyang Zhu, Junhao Hu, et~al.
\newblock {RLinf}: Flexible and efficient large-scale reinforcement learning via macro-to-micro flow transformation.
\newblock In \emph{20th USENIX Symposium on Operating Systems Design and Implementation (OSDI 26)}, pages 829--846, 2026.

\bibitem[Ze et~al.(2024)Ze, Zhang, Zhang, Hu, Wang, and Xu]{ze2024dp3}
Yanjie Ze, Gu Zhang, Kangning Zhang, Chenyuan Hu, Muhan Wang, and Huazhe Xu.
\newblock 3{D} diffusion policy: Generalizable visuomotor policy learning via simple 3{D} representations.
\newblock In \emph{Proceedings of Robotics: Science and Systems (RSS)}, 2024.

\bibitem[Zhang et~al.(2026{\natexlab{a}})Zhang, Ma, Lv, Wang, Ruan, Si, Zhang, Chen, Chen, Liu, et~al.]{zhang2026datafarm}
Kewei Zhang, Juncheng Ma, Guodong Lv, Duomin Wang, Feixiang Ruan, Ruiyang Si, Chuanrui Zhang, Yuxuan Chen, Hao Chen, Yichen Liu, et~al.
\newblock {PyRUA-DataFarm}: {LLM} agent as a cost-efficient teleoperator for real-ready robot data.
\newblock \emph{arXiv preprint arXiv:2611.05320}, 2026{\natexlab{a}}.

\bibitem[Zhang et~al.(2026{\natexlab{b}})Zhang, Yi, Zhong, Zhou, Zhu, Wang, Xu, Zhang, and Shen]{zhang2026robosnap}
Shujie Zhang, Jingkun Yi, Weipeng Zhong, Zirui Zhou, Yangkun Zhu, Hanqing Wang, Xudong Xu, Weinan Zhang, and Chunhua Shen.
\newblock {RoboSnap}: One-shot real-to-sim scene generation for generalizable robot learning and evaluation.
\newblock In \emph{Conference on Robot Learning (CoRL)}, 2026{\natexlab{b}}.

\bibitem[Zhang et~al.(2026{\natexlab{c}})Zhang, Cao, Wang, Zuo, Wu, Zhu, and Guo]{zhang2026worldstereo}
Yisu Zhang, Chenjie Cao, Tengfei Wang, Xuhui Zuo, Junta Wu, Jianke Zhu, and Chunchao Guo.
\newblock {WorldStereo}: Bridging camera-guided video generation and scene reconstruction via {3D} geometric memories.
\newblock In \emph{Proceedings of the IEEE/CVF Conference on Computer Vision and Pattern Recognition (CVPR)}, pages 40327--40339, 2026{\natexlab{c}}.

\bibitem[Zhao et~al.(2025)Zhao, Mao, Chow, Shangguan, Shi, Xue, Zheng, Weng, You, Seita, et~al.]{zhao2025rola}
Siheng Zhao, Jiageng Mao, Wei Chow, Zeyu Shangguan, Tianheng Shi, Rong Xue, Yuxi Zheng, Yijia Weng, Yang You, Daniel Seita, et~al.
\newblock Robot learning from any images.
\newblock In \emph{Conference on Robot Learning (CoRL)}, pages 4226--4245, 2025.

\bibitem[Zhao et~al.(2023)Zhao, Kumar, Levine, and Finn]{zhao2023act}
Tony~Z. Zhao, Vikash Kumar, Sergey Levine, and Chelsea Finn.
\newblock Learning fine-grained bimanual manipulation with low-cost hardware.
\newblock In \emph{Proceedings of Robotics: Science and Systems (RSS)}, 2023.

\bibitem[Zhou et~al.(2026)Zhou, Yu, Feng, Zhou, Tian, and Yuan]{zhou2026uniworldview}
Haiyang Zhou, Wangbo Yu, Chaoran Feng, Xunyu Zhou, Yonghong Tian, and Li Yuan.
\newblock {UniWorld-View}: Large-baseline view synthesis via video diffusion models.
\newblock \emph{arXiv preprint arXiv:2608.04701}, 2026.

\bibitem[Zitkovich et~al.(2023)Zitkovich, Yu, Xu, Xu, Xiao, Xia, Wu, Wohlhart, Welker, Wahid, et~al.]{brohan2023rt2}
Brianna Zitkovich, Tianhe Yu, Sichun Xu, Peng Xu, Ted Xiao, Fei Xia, Jialin Wu, Paul Wohlhart, Stefan Welker, Ayzaan Wahid, et~al.
\newblock {RT-2}: Vision-language-action models transfer web knowledge to robotic control.
\newblock In \emph{Conference on Robot Learning (CoRL)}, 2023.

\end{thebibliography}
}

\clearpage
\setcounter{dbltopnumber}{4}
\renewcommand{\dblfloatpagefraction}{0.80}
\renewcommand{\dbltopfraction}{0.95}
\renewcommand{\bottomfraction}{0.85}
\renewcommand{\textfraction}{0.04}
\setlength{\dbltextfloatsep}{10pt plus 2pt minus 2pt}
\setlength{\dblfloatsep}{10pt plus 2pt minus 2pt}
\appendix
\setcounter{figure}{0}
\setcounter{table}{0}
\setcounter{equation}{0}
\renewcommand{\thefigure}{S\arabic{figure}}
\renewcommand{\thetable}{S\arabic{table}}
\renewcommand{\theequation}{S\arabic{equation}}

\maketitlesupplementary

\newcounter{suppbox}
\renewcommand{\thesuppbox}{S\arabic{suppbox}}

\begin{table*}[!b]
\centering
\footnotesize
\renewcommand{\arraystretch}{1.13}
\newcommand{\tabstwobody}{
\toprule
 & & \multicolumn{2}{c}{\textbf{Denoise (s)}\,$\downarrow$} & & \multicolumn{2}{c}{\textbf{Vs.\ BF16}\,$\uparrow$} & \\
\cmidrule(lr){3-4}\cmidrule(lr){6-7}
\textbf{GPU Server} & \textbf{Precision, Kernel \& Backend} & \textbf{5\,s Win.} & \textbf{15\,s Clip} & \textbf{VRAM (GiB)} & \textbf{PSNR} & \textbf{SSIM} & \textbf{15\,s (\$)} \\
\midrule
1$\times$RTX 5090 & NVFP4/FP8 + SDPA & 68.2 & 344.5 & 26.6 & 41.3 & 0.990 & 0.037 \\
 & NVFP4/FP8 + SageAttention3$^{\dagger}$ & 42.6 & 215.3 & 30.5 & 36.4 & 0.978 & 0.023 \\
 & NVFP4/FP8 + SageAttention2 & 36.0 & 182.0 & 26.6 & 42.0 & 0.990 & 0.020 \\
\specialrule{\lightrulewidth}{0.35ex}{0pt}
\rowcolor{ourshl}\multicolumn{1}{@{}>{\columncolor{ourshl}[0pt][\tabcolsep]}l}{\rule{0pt}{2.30ex}\textbf{1$\times$RTX 5090 (Ours)}} & NVFP4/FP8 + SolAttn ($\tau{=}1.3$) & 21.4 & 108.0 & 26.7 & 35.2 & 0.968 & \multicolumn{1}{>{\columncolor{ourshl}[\tabcolsep][0pt]}r@{}}{\textbf{0.012}} \\[0.30ex]
\specialrule{\lightrulewidth}{0pt}{0.35ex}
 & Full NVFP4 + SageAttention2$^{\dagger}$ & 31.0 & 156.5 & 20.8 & 34.4 & 0.966 & 0.017 \\
 & Full NVFP4 + SolAttn ($\tau{=}1.3$)$^{\dagger}$ & 17.5 & 88.2 & 20.8 & 30.1 & 0.941 & 0.010 \\
\cmidrule[0.20pt]{1-8}
1$\times$RTX PRO 6000 & NVFP4/FP8 + SolAttn ($\tau{=}0$, Diffusers) & 23.4 & 118.3 & 32.8 & 38.4 & 0.986 & 0.039 \\
 & NVFP4/FP8 + SolAttn ($\tau{=}0$, vLLM-Omni) & 21.1 & 106.4 & 26.9 & 42.5 & 0.991 & 0.035 \\
\cmidrule[0.20pt]{1-8}
4$\times$RTX 5880 Ada & BF16 + cuDNN (FSDP) & 172.3 & 870.7 & 30.7 & \textit{Ref.} & \textit{Ref.} & 0.610 \\
 & INT8 W8A8 + Fused LoRA + Sage2++ (TP4) & 34.6 & 174.9 & 17.6 & 47.5 & 0.995 & 0.122 \\
1$\times$RTX 5880 Ada & INT8 W8A8 + SageAttention2 (TP1) & 71.2 & 359.9 & 36.0 & 45.7 & 0.994 & 0.063 \\
\cmidrule[0.20pt]{1-8}
4$\times$RTX A6000 & BF16 + FlashAttn + Compile (FSDP/SP4) & 51.6 & 260.8 & 28.6 & 51.0 & 0.997 & 0.157 \\
 & BF16 + Torch SDPA (Omni/TP4) & 51.6 & 261.1 & 21.7 & 52.7 & 0.997 & 0.157 \\
 & INT8 W8A8 + Fused LoRA + Sage2 (TP4) & 47.0 & 237.6 & 17.6 & 46.3 & 0.994 & 0.143 \\
\bottomrule
}
\caption{\textbf{Speed--fidelity--cost trade-offs for Meridian inference (\mbox{$832{\times}480$}).} 3-step denoising latency ($\sim$5\,s window, 15\,s clip), peak VRAM, fidelity vs.\ BF16 (PSNR, SSIM), and cloud cost across GPUs, kernels, and backends; shaded row is our default.}
\label{tab:generation-runtime}
{\setlength{\tabcolsep}{0pt}\sbox0{\begin{tabular}{@{}llrrrrrr@{}}\tabstwobody\end{tabular}}\setlength{\tabcolsep}{\dimexpr(\textwidth-\wd0)/14\relax}\begin{tabular}{@{}llrrrrrr@{}}\tabstwobody\end{tabular}}
\par\vspace{2.5pt}
\parbox{\textwidth}{\scriptsize \textit{Ref.}: 4$\times$RTX~5880~Ada BF16 baseline (PSNR in dB); SolAttn ($\tau$): block-sparse attention ($\tau{=}0$: dense); TP/SP: tensor/sequence parallelism; $^{\dagger}$screened out.}

\end{table*}

\section{Video Generation}

\subsection{Proxy Geometry vs.\ Raw Point Clouds}

\begin{figure*}[!p]
\centering
\includegraphics[width=\textwidth,height=0.92\textheight,keepaspectratio]{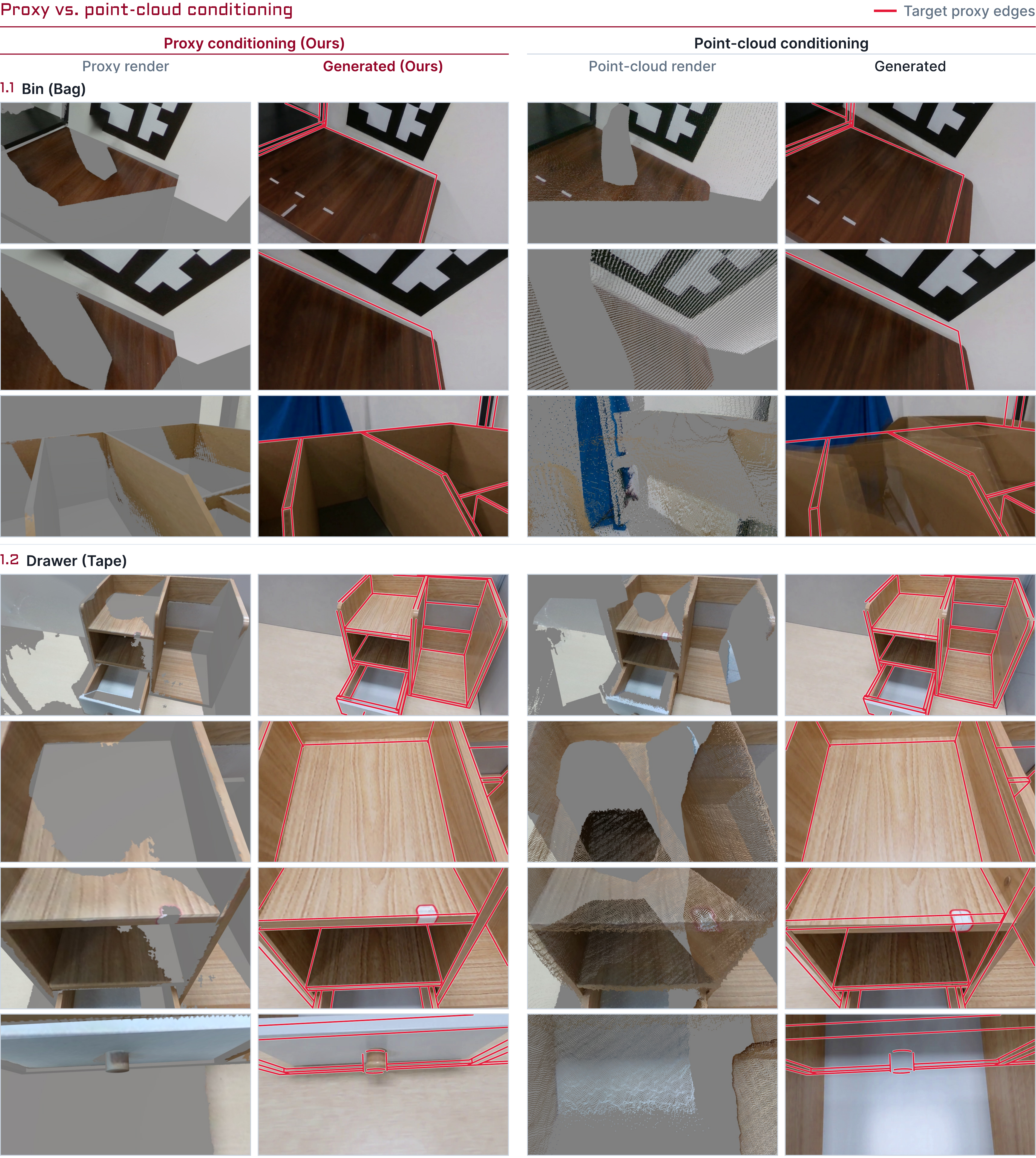}
\caption{\textbf{Proxy geometry vs.\ point-cloud conditioning on real trajectories.} With $I_0$, wrist poses, and Meridian~\cite{viggle2026meridian} fixed, proxy conditioning (\textbf{Ours}, left) achieves closer trajectory adherence, higher visual fidelity, and less distortion than raw point clouds (right).}
\label{fig:floaters}
\end{figure*}

Our proxy scene also provides cleaner conditioning for video generation than point clouds. Fig.~\ref{fig:floaters} isolates this effect under a fixed initial RGB-D frame, wrist trajectory, and video model, varying only the rendered geometric input.
The raw point cloud leaves occluded regions empty away from the capture pose and stays static during drawer closure. Background points leak through sparse foreground walls, creating floating fragments and warped dividers in the generated frames (right).
Our articulated proxy panels instead occlude background clutter and follow the moving drawer across the rollout, keeping generated container walls and drawer fronts aligned with the target red edges (left).

\subsection{Additional Video Generation Baselines}
\label{sec:app-additional-models}

\begin{figure*}[!p]
\centering
\includegraphics[width=\textwidth,height=0.92\textheight,keepaspectratio]{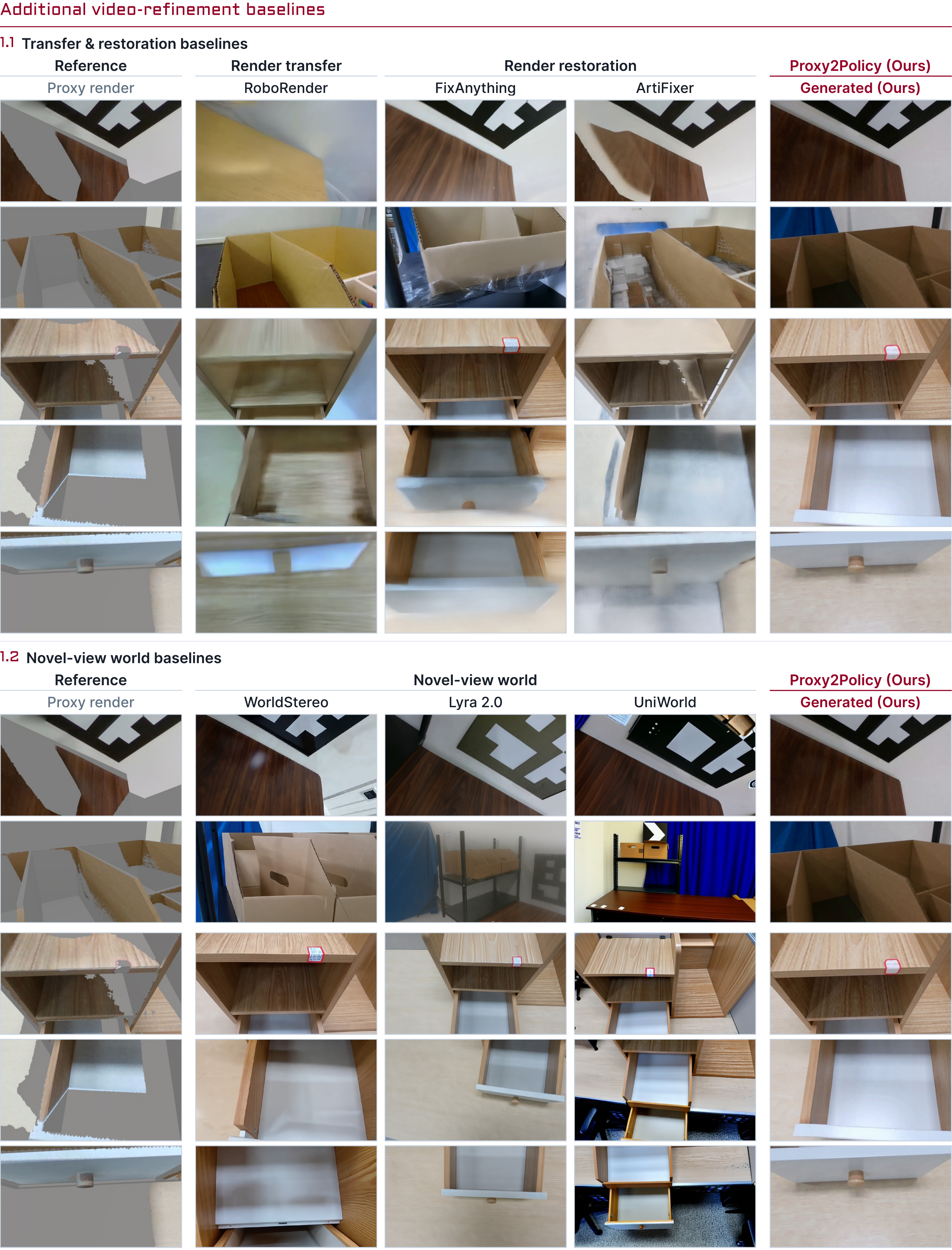}
\caption{\textbf{Qualitative comparison with additional baselines on real wrist trajectories.} On \textit{Bin (Bag)} and \textit{Drawer (Tape)} (\textit{UniWorld}: UniWorld-View~\cite{zhou2026uniworldview}), competing methods exhibit pose drift and blur, whereas \method{} maintains aligned wrist views and high-fidelity rendering throughout the entire real-world manipulation trajectory.}
\label{fig:real-baselines}
\end{figure*}

Beyond Atlas~\cite{worldlabs2026atlas} and Gemini Omni~1.2 Flash~\cite{google2026geminiomni} (Table~\ref{tab:video-consistency}), we test six baselines across three families: sim-to-real visual transfer (RoboRender~\cite{huang2026roborender}), 3D-consistent rendering refinement (FixAnything~\cite{vuong2026fixanything}, ArtiFixer~\cite{artifixer}), and camera-guided novel-view generation (WorldStereo~\cite{zhang2026worldstereo}, UniWorld-View~\cite{zhou2026uniworldview}, Lyra~2.0~\cite{shen2026lyra2}).
Unlike RoboSnap's exported 3DGS in Sec.~\ref{sec:exp-render-policy}, here we evaluate Lyra~2.0 in its native video mode on \textit{Bin (Bag)} and \textit{Drawer (Tape)} (Fig.~\ref{fig:real-baselines}).

\newpage

\subsection{Video Generation Details}
\label{sec:app-video-details}
\label{sec:app-video-settings}
\label{sec:app-video-prompts}

Stage~03 builds on Meridian~\cite{viggle2026meridian}, a geometry-guided re-camera video model on MiniMax-H3 distributed as two LoRA adapters over the frozen DiT backbone: a geometry-conditioning adapter (\texttt{teacher\_lora}) and a 3-step distilled adapter (\texttt{turbo\_lora}).
Each pass takes two video inputs---appearance reference \texttt{<Video 1>} ($I_0$ or $A_i$) and target-view proxy render \texttt{<Video 2>}---together with the five-field prompt template in Box~\ref{box:meridian-prompt}.
Table~\ref{tab:generation-runtime} compares precision, attention kernels, and runtime against the BF16 reference; we adopt mixed NVFP4/FP8 quantization with SolAttn ($\tau{=}1.3$) on a single RTX~5090, accelerating denoising by $3.19\times$ over SDPA while retaining $0.968$ SSIM.

\subsection{Wrist-Observation Fidelity and Spatial Drift}
\label{sec:app-visual-protocol}
\noindent\textbf{Background visual fidelity (Q2).}
In Table~\ref{tab:render-quality}, wrist frames are paired by source step against simulator backgrounds as ground truth; PSNR uses pooled task RGB MSE, while SSIM and AlexNet LPIPS are averaged across frames.

\noindent\textbf{Spatial alignment and long-horizon drift (Q3).}
In Sec.~\ref{sec:exp-consistency}, RoMa~v2~\cite{edstedt2025romav2} matches $320{\times}240$ wrist backgrounds and retains correspondences with bidirectional confidence $\ge 0.5$ and cycle error $\le 1.5$\,px; offset averages their displacement and coverage measures the percentage of $320{\times}240$ pixels retained.
Evaluated at 5\,Hz across trajectory thirds (Table~\ref{tab:q3-thirds}), \method{} keeps final-third offset within $3.31$--$4.90$\,px while maintaining $63.8\%$--$93.9\%$ coverage.

\clearpage
\begin{table*}[!t]
\centering
\footnotesize
\renewcommand{\arraystretch}{1.12}
\caption{\textbf{Long-horizon spatial alignment across trajectory thirds.} Mean RoMa~v2~\cite{edstedt2025romav2} pixel offset and valid-match coverage (\% of $320{\times}240$ pixels) of \method{} against ground-truth wrist backgrounds over five trajectories per task.}
\label{tab:q3-thirds}
\begin{tabular*}{\textwidth}{@{}l@{\extracolsep{\fill}}ccc ccc@{}}
\toprule
& \multicolumn{3}{c}{\textbf{Offset (px)}\,$\downarrow$} & \multicolumn{3}{c@{}}{\textbf{Coverage (\%)}\,$\uparrow$} \\
\cmidrule(lr){2-4}\cmidrule(l){5-7}
\textbf{Task} & \textbf{Early} & \textbf{Mid} & \textbf{Final} & \textbf{Early} & \textbf{Mid} & \textbf{Final} \\
\midrule
Drawer (Banana) & 7.56 & 4.91 & 3.31 & 83.1 & 75.9 & 86.1 \\
Sink (Bowl) & 5.54 & 4.79 & 4.90 & 61.5 & 59.4 & 63.8 \\
Cabinet (Cola) & 5.18 & 3.43 & 3.74 & 86.9 & 94.5 & 93.9 \\
Shelf (Bag) & 5.44 & 3.88 & 4.75 & 80.1 & 59.7 & 75.4 \\
\bottomrule
\end{tabular*}

\par\vspace{14pt}

\refstepcounter{suppbox}\label{box:meridian-prompt}
\renewcommand{\arraystretch}{1.15}
\parbox{\textwidth}{\small\textbf{Box~\thesuppbox. Unified Meridian five-field prompt template ($p_A, p_B$).}}\par\vspace{4.5pt}
\begin{tabularx}{\textwidth}{@{}>{\ttfamily\raggedright\arraybackslash}p{0.20\textwidth}@{\hspace{14pt}}Y@{}}
\toprule
\normalfont\textbf{Prompt Field} & \textbf{Template Specification} \\
\midrule
subject\_definitions & \texttt{<Video 1>} defines the appearance of \texttt{<the scene>} (objects, materials, background, lighting); its camera motion and timing are ignored. \texttt{<Video 2>} renders \texttt{<the same scene>} from the target camera, specifying exact framing, layout, \texttt{<and moving parts>}, and mid-gray disocclusion holes. \\[2pt]
summary & \texttt{[video editing + viewpoint change]} Film the scene and lighting of \texttt{<Video 1>} strictly along the camera path and timing of \texttt{<Video 2>}, keeping visible surfaces and completing gray holes. \\[2pt]
retention\_analysis & \texttt{<Video 1>} (appearance): content and look only. \texttt{<Video 2>} (layout \& camera): \texttt{fully\_preserved} frame for frame, filling gray holes consistently with \texttt{<Video 1>} and cleaning jagged edges. \\[2pt]
detailed\_description & \texttt{[Shot 1]} One continuous uncut shot of \texttt{<the scene>} in \texttt{<Video 1>}, matching \texttt{<Video 2>} frame for frame in framing, speed, and pauses. \\[2pt]
overall\_soundscape & No music and no speech. \\
\bottomrule
\end{tabularx}
\end{table*}

\begin{figure*}[!b]
\centering
\includegraphics[width=\textwidth]{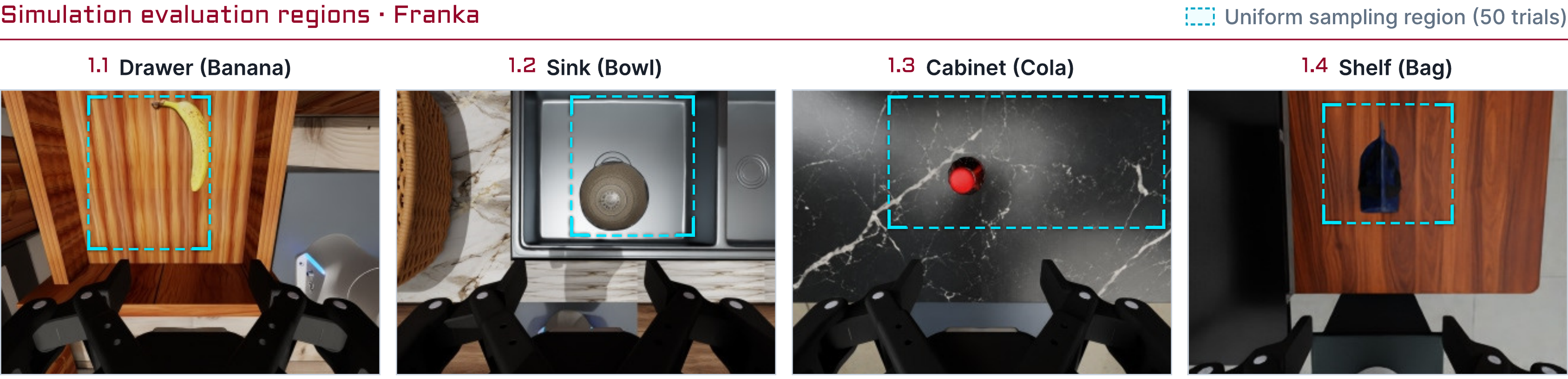}
\caption{\textbf{Simulated evaluation regions.} Calibrated initial wrist-camera views for the four simulated tasks; dashed cyan frames mark the regions over which the 50 shared held-out initial object poses are uniformly sampled across methods.}
\label{fig:eval-regions}
\end{figure*}

\section{Proxy Geometry and Physical Replay}
\label{sec:app-protocols}
\label{sec:app-q1-protocol}
\label{sec:app-geometry-ablation}

In Table~\ref{tab:geometry}, all baselines share the robot URDF and object meshes to isolate fixture collision geometry.
WorldComposer~\cite{lu2026worldcomposer} uses Marble's collision mesh, GS-Playground~\cite{gsplayground2026code} triangulates metric AnySplat~\cite{jiang2025anysplat} depth maps, and RoboSnap~\cite{zhang2026robosnap} follows its original reconstruction pipeline; all baseline collision meshes are registered to $\widehat D_0$ to measure how relative geometric error affects task execution.
The primary support pairs A/B denote drawer floor/counter (\textit{Drawer}), sink basin/dish-rack floor (\textit{Sink}), counter/cabinet shelf (\textit{Cabinet}), and table/shelf (\textit{Shelf}); open-loop replay in Tables~\ref{tab:geometry} and~\ref{tab:geometry-ablation} runs in CPU PhysX ($5$\,ms step, $50$\,Hz control).

\newpage

\section{Policy Training and Evaluation}
\label{sec:app-policy-training}

Tables~\ref{tab:training-settings} and~\ref{tab:eval-settings} list the post-training ($H,\delta$ in Eq.~\eqref{eq:action-pairing}) and closed-loop inference settings for $\pi_{0.5}$~\cite{physicalintelligence2025pi05,yu2025rlinf} and GR00T N1.7~\cite{nvidia2025gr00tn1,nvidia2026gr00tn17}.
Fig.~\ref{fig:eval-regions} shows the simulated evaluation regions, and Table~\ref{tab:policy-confidence} reports the 95\% confidence intervals for Table~\ref{tab:main}.
On physical \textit{Drawer (Tape)} (Table~\ref{tab:drawer-stages}), baselines fail to close the drawer ($0/20$) without joints; \method{} reaches $14/20$ placements and $10/20$ closures.

\clearpage

\begin{table*}[!p]
\centering
\footnotesize
\renewcommand{\arraystretch}{1.08}
\setlength{\tabcolsep}{4pt}
\caption{\textbf{Policy post-training hyperparameters.} Both policies train on wrist views and 8D absolute EEF actions across 4 GPUs.}
\label{tab:training-settings}
\begin{minipage}[t]{\columnwidth}
\centering
\begin{tabular*}{\linewidth}[t]{@{}l@{\extracolsep{\fill}}ll@{}}
\toprule
\textbf{Hyperparameter} & \textbf{$\boldsymbol{\pi}_{0.5}$}~\cite{physicalintelligence2025pi05} & \textbf{GR00T N1.7}~\cite{nvidia2025gr00tn1,nvidia2026gr00tn17} \\
\midrule
Total parameters & 3.35B & 3.14B \\
Trainable parameters & 3.35B (100\%) & 1.62B (51.5\%) \\
Vision encoder frozen & No & Yes \\
Wrist input size & $224{\times}224$ & Short edge 256 \\
State / Action dim. & 8D / 8D & 8D / 8D \\
Action space & Abs.\ EEF & Abs.\ EEF \\
Normalization & Z-score & $q_{01}/q_{99}$ \\
\cmidrule[0.20pt]{1-3}
Global batch size & 64 & 64 \\
Training steps & 4,000 & 4,000 \\
Precision & BF16 & BF16 \\
\bottomrule
\end{tabular*}
\end{minipage}\hfill
\begin{minipage}[t]{\columnwidth}
\centering
\begin{tabular*}{\linewidth}[t]{@{}l@{\extracolsep{\fill}}ll@{}}
\toprule
\textbf{Hyperparameter} & \textbf{$\boldsymbol{\pi}_{0.5}$} & \textbf{GR00T N1.7} \\
\midrule
Optimizer & AdamW & AdamW \\
Adam $\beta_1, \beta_2$ & 0.9, 0.95 & 0.9, 0.999 \\
Adam $\epsilon$ & $1{\times}10^{-8}$ & $1{\times}10^{-8}$ \\
Weight decay & $1{\times}10^{-10}$ & $1{\times}10^{-5}$ \\
Gradient clipping ($L_2$) & 1.0 & 1.0 \\
LR scheduler & Cosine & Cosine \\
Peak learning rate & $1{\times}10^{-5}$ & $2{\times}10^{-4}$ \\
End learning rate & $1{\times}10^{-6}$ & 0 \\
Warm-up steps & 100 & 200 \\
\cmidrule[0.20pt]{1-3}
Action chunk $H$ & 10 & 16 \\
Action stride $\delta$ & 1 & 5 \\
Training time ($4{\times}48$\,GB) & ${\sim}2.3$\,h & ${\sim}0.7$\,h \\
\bottomrule
\end{tabular*}
\end{minipage}

\par\vspace{12pt}

\begin{minipage}[t]{\columnwidth}
\centering
\footnotesize
\renewcommand{\arraystretch}{1.10}
\setlength{\tabcolsep}{4pt}
\caption{\textbf{Policy inference settings.} Closed-loop flow-matching denoising steps, chunk execution horizons, and RTC prefix settings.}
\label{tab:eval-settings}
\begin{tabular*}{\linewidth}{@{}l@{\extracolsep{\fill}}ll@{}}
\toprule
\textbf{Inference setting} & \textbf{$\boldsymbol{\pi}_{0.5}$}~\cite{physicalintelligence2025pi05} & \textbf{GR00T N1.7}~\cite{nvidia2025gr00tn1,nvidia2026gr00tn17} \\
\midrule
Precision & BF16 & BF16 \\
Denoising steps & 5 & 4 \\
Execution mode & Async RTC & Synchronous \\
Executed steps / chunk & 6 (of 10) & 6 (of 16) \\
RTC prefix delay $d$ & 2 & -- \\
RTC prefix clamping & Hard-clamped $[0{:}2]$ & -- \\
Target smoothing & -- & Causal ($\alpha{=}0.5$) \\
\bottomrule
\end{tabular*}
\end{minipage}\hfill
\begin{minipage}[t]{\columnwidth}
\centering
\footnotesize
\renewcommand{\arraystretch}{1.16}
\newcommand{\tabsdrawerbody}{
\toprule
\textbf{Stage} & \textbf{WorldComp.} & \textbf{RoboSnap} & \textbf{GS-Play.} & \multicolumn{1}{>{\columncolor{ourshl}[\tabcolsep][0pt]}c@{}}{\textbf{\method{}}} \\
\midrule
1. Place tape & 4 & 5 & 3 & \multicolumn{1}{>{\columncolor{ourshl}[\tabcolsep][0pt]}c@{}}{\textbf{14}} \\
2. Close drawer & 0 & 0 & 0 & \multicolumn{1}{>{\columncolor{ourshl}[\tabcolsep][0pt]}c@{}}{\textbf{10}} \\
\midrule
\textbf{Total score} & 2 & 2.5 & 1.5 & \multicolumn{1}{>{\columncolor{ourshldark}[\tabcolsep][0pt]}c@{}}{\textbf{12}} \\
\bottomrule
}
\caption{\textbf{Stage breakdown on physical \textit{Drawer (Tape)} (Table~\ref{tab:real}).} Successes out of 20 on Piper ($0.5$ credit per stage; $1.0$ for both).}
\label{tab:drawer-stages}
\setlength{\tabcolsep}{2.5pt}
\begin{tabularx}{\linewidth}{@{}Ycccc@{}}\tabsdrawerbody\end{tabularx}
\end{minipage}
\end{table*}

\begin{table*}[!p]
\centering
\footnotesize
\renewcommand{\arraystretch}{1.11}
\newcommand{\tabsconfbody}{
\toprule
\textbf{Policy} & \textbf{Task} & \textbf{Reference} & \textbf{WorldComposer} & \textbf{RoboSnap} & \textbf{GS-Playground} & \textbf{\method{}} \\
\midrule
\multirow{5}{*}{\textbf{\boldmath $\pi_{0.5}$}} & Drawer (Banana) & 81.2--96.8 & 27.6--53.8 & 50.1--75.9 & 67.0--88.8 & \textbf{78.6--95.7} \\
 & Sink (Bowl) & 67.0--88.8 & 52.2--77.6 & 7.0--26.2 & 15.9--39.6 & \textbf{60.4--84.1} \\
 & Cabinet (Cola) & 62.6--85.7 & 31.2--57.7 & 2.1--16.2 & 24.1--49.9 & \textbf{54.2--79.2} \\
 & Shelf (Bag) & 78.6--95.7 & 8.3--28.5 & 14.3--37.4 & 5.6--23.8 & \textbf{69.2--90.2} \\
\cmidrule[0.20pt]{2-7}
 & \textbf{Mean} & 79.5--89.5 & 35.1--47.9 & 21.6--32.4 & 32.7--44.3 & \textbf{72.9--84.1} \\
\midrule
\multirow{5}{*}{\textbf{GR00T N1.7}} & Drawer (Banana) & 86.5--98.9 & 0.0--7.1 & 12.8--35.2 & 2.1--16.2 & \textbf{73.8--93.0} \\
 & Sink (Bowl) & 67.0--88.8 & 17.5--41.7 & 24.1--49.9 & 17.5--41.7 & \textbf{54.2--79.2} \\
 & Cabinet (Cola) & 46.2--72.4 & 50.1--75.9 & 8.3--28.5 & 1.1--13.5 & \textbf{52.2--77.6} \\
 & Shelf (Bag) & 46.2--72.4 & 0.0--7.1 & 0.4--10.5 & 0.0--7.1 & \textbf{44.2--70.6} \\
\cmidrule[0.20pt]{2-7}
 & \textbf{Mean} & 68.2--79.8 & 18.4--27.6 & 13.8--24.2 & 5.7--13.3 & \textbf{63.2--75.8} \\
\bottomrule
}
\caption{\textbf{95\% confidence intervals for closed-loop policy success in simulation (completing Table~\ref{tab:main}).} Per-task entries report 95\% Wilson intervals (\%) over $n=50$ shared states; \textbf{Mean} reports the stratified 95\% interval across four tasks (bold: best single-view).}
\label{tab:policy-confidence}
{\setlength{\tabcolsep}{0pt}\sbox0{\begin{tabular}{@{}llccccc@{}}\tabsconfbody\end{tabular}}\setlength{\tabcolsep}{\dimexpr(\textwidth-\wd0)/12\relax}\begin{tabular}{@{}llccccc@{}}\tabsconfbody\end{tabular}}
\end{table*}

\begin{table*}[!p]
\centering
\footnotesize
\renewcommand{\arraystretch}{1.13}
\newcommand{\tabsvlmbody}{
\toprule
\textbf{VLM Backbone} & \textbf{Stage~01 Gate} & \textbf{Mean Mask IoU}\,$\uparrow$ & \textbf{Stage~02 Verified Rollouts}\,$\uparrow$ & \textbf{Mean Time (min)}\,$\downarrow$ \\
\midrule
GPT-5.6 Luna & 0/4 & 0.561 & 0/40 (0.0\%) & 43.7 \\
Gemini 3.8 Flash & 3/4 & 0.794 & 25/40 (62.5\%) & 89.2 \\
Gemini 4 Carbon & \textbf{4/4} & 0.876 & \textbf{40/40 (100\%)} & 61.1 \\
Gemini 4 Neon & \textbf{4/4} & \textbf{0.906} & \textbf{40/40 (100\%)} & 55.5 \\
\specialrule{\lightrulewidth}{0.35ex}{0pt}
\rowcolor{ourshl}\multicolumn{1}{@{}>{\columncolor{ourshl}[0pt][\tabcolsep]}l}{\rule{0pt}{2.30ex}\textbf{GPT-6 Astra (Ours)}} & \textbf{4/4} & 0.896 & \textbf{40/40 (100\%)} & \multicolumn{1}{>{\columncolor{ourshl}[\tabcolsep][0pt]}r@{}}{\textbf{23.3}} \\[0.30ex]
\specialrule{\heavyrulewidth}{0pt}{0pt}
}
\caption{\textbf{Stage~01--02 VLM backbone ablation on AgileX Piper.} Stage~01 proxy-gate pass count (/4), mean Mask IoU, Stage~02 PhysX-verified rollouts (/40; 10 poses/task), and mean end-to-end session time including RTX verification across four tasks (shaded: default).}
\label{tab:vlm-ablation}
{\setlength{\tabcolsep}{0pt}\sbox0{\begin{tabular}{@{}lcccr@{}}\tabsvlmbody\end{tabular}}\setlength{\tabcolsep}{\dimexpr(\textwidth-\wd0)/8\relax}\begin{tabular}{@{}lcccr@{}}\tabsvlmbody\end{tabular}}
\end{table*}

\clearpage

\section{VLM Backbone Ablation}
\label{sec:app-model-ablation}

\noindent Table~\ref{tab:vlm-ablation} evaluates five VLM backbones across the four physical AgileX Piper scenes from the same RGB-D inputs.
All three frontier models---GPT-6 Astra, Gemini~4 Neon, and Gemini~4 Carbon---pass the Stage~01 proxy gate on every scene and complete all $40/40$ Stage~02 rollouts. GPT-6 Astra cuts the mean runtime by over $2.3\times$.
By contrast, the lightweight Gemini~3.8 Flash model misses narrow clearances in the file box and the drawer, and GPT-5.6 Luna fails the Stage~01 alignment check on all four tasks.

\section{Full-Trajectory Synthesized Demonstrations}
\label{sec:app-traj-gallery}

\begin{figure*}[!p]
\centering
\includegraphics[width=\textwidth,height=0.92\textheight,keepaspectratio]{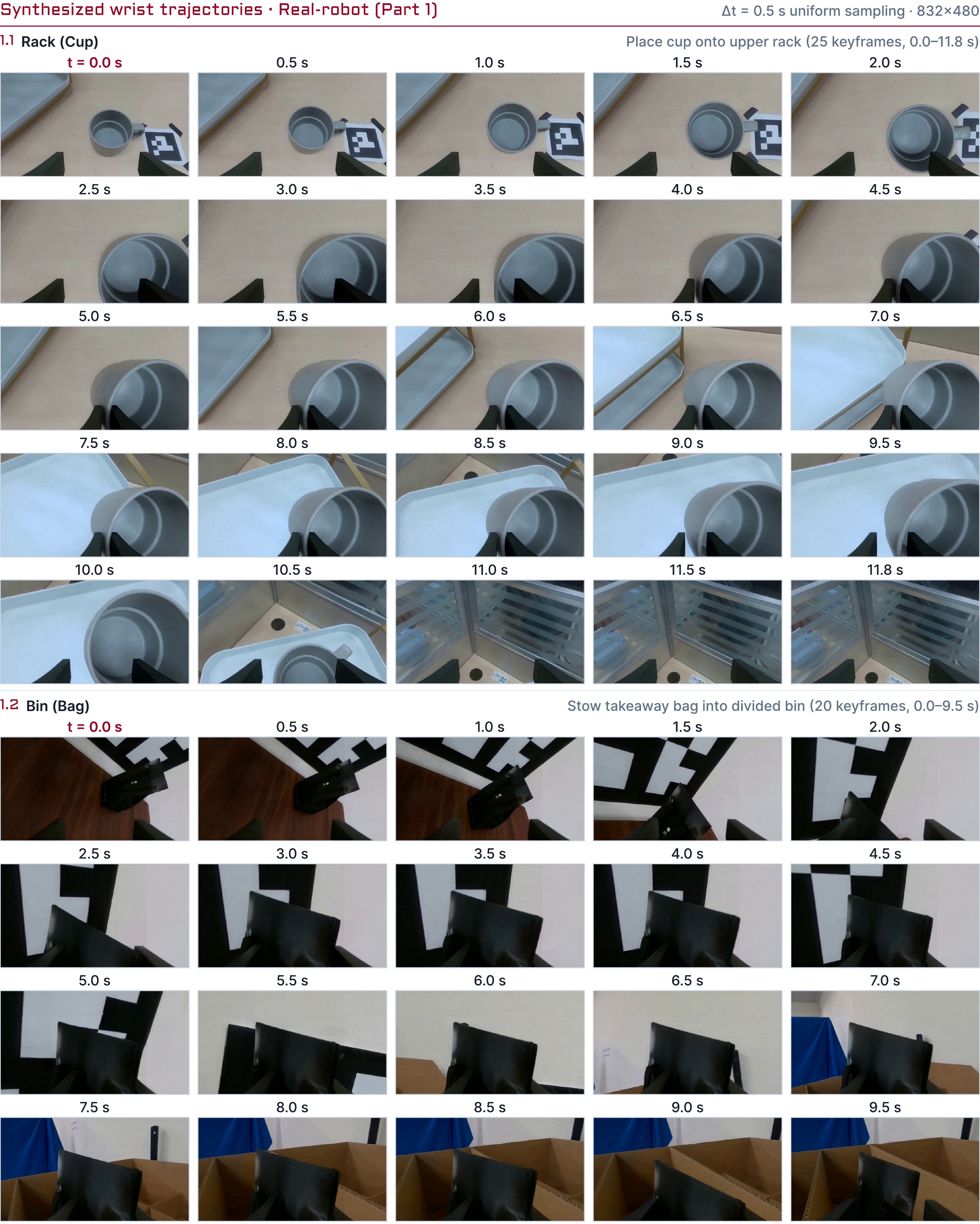}
\caption{\textbf{Synthesized wrist trajectories on AgileX Piper: \textit{Rack (Cup)} and \textit{Bin (Bag)}.} Complete wrist-view rollouts preserve two-tier rack clearance during cup placement and deep-bin wall boundaries during bag insertion without viewpoint drift.}
\label{fig:traj-real-1}
\end{figure*}

\begin{figure*}[!p]
\centering
\includegraphics[width=\textwidth,height=0.92\textheight,keepaspectratio]{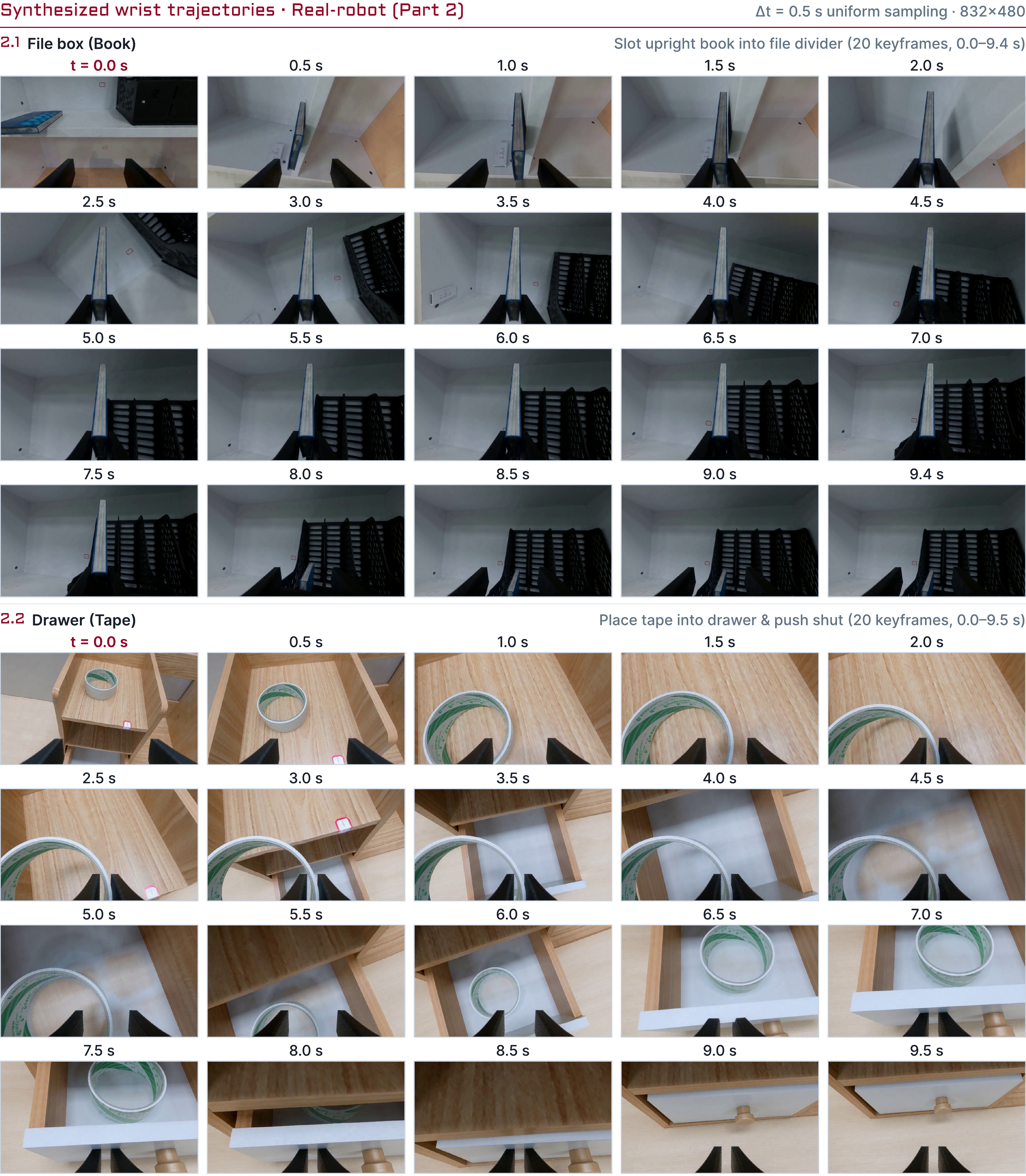}
\caption{\textbf{Synthesized wrist trajectories on AgileX Piper: \textit{File box (Book)} and \textit{Drawer (Tape)}.} Wrist rollouts maintain upright divider alignment during book slotting and consistent contact geometry across tape placement and articulated drawer closure.}
\label{fig:traj-real-2}
\end{figure*}

\begin{figure*}[!p]
\centering
\includegraphics[width=\textwidth,height=0.92\textheight,keepaspectratio]{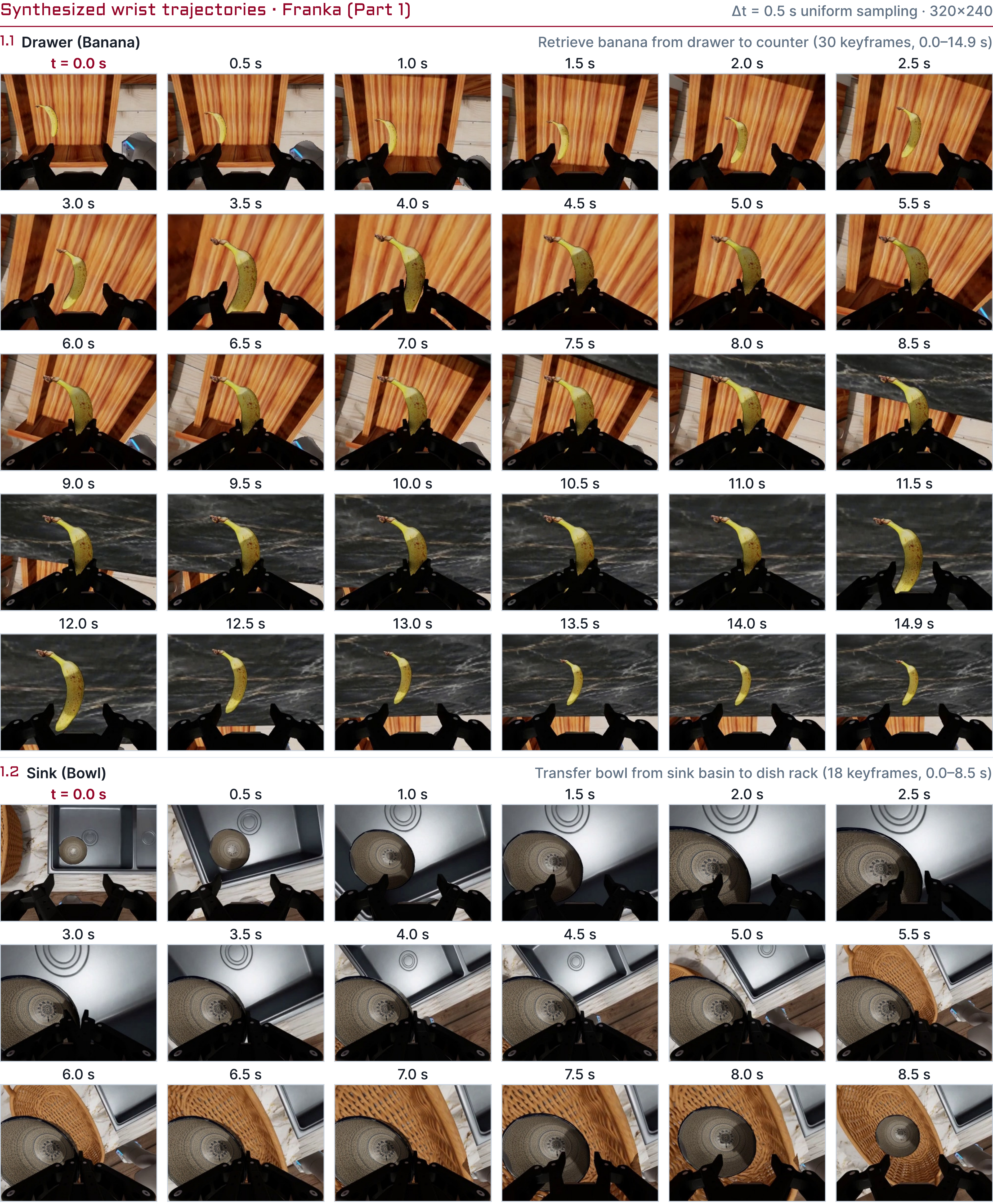}
\caption{\textbf{Synthesized wrist trajectories on simulated Franka: \textit{Drawer (Banana)} and \textit{Sink (Bowl)}.} Direct foreground compositing over Meridian wrist backgrounds preserves wood-grain drawer interiors and recessed sink-to-rack geometry across long horizons.}
\label{fig:traj-sim-1}
\end{figure*}

\begin{figure*}[!p]
\centering
\includegraphics[width=\textwidth,height=0.92\textheight,keepaspectratio]{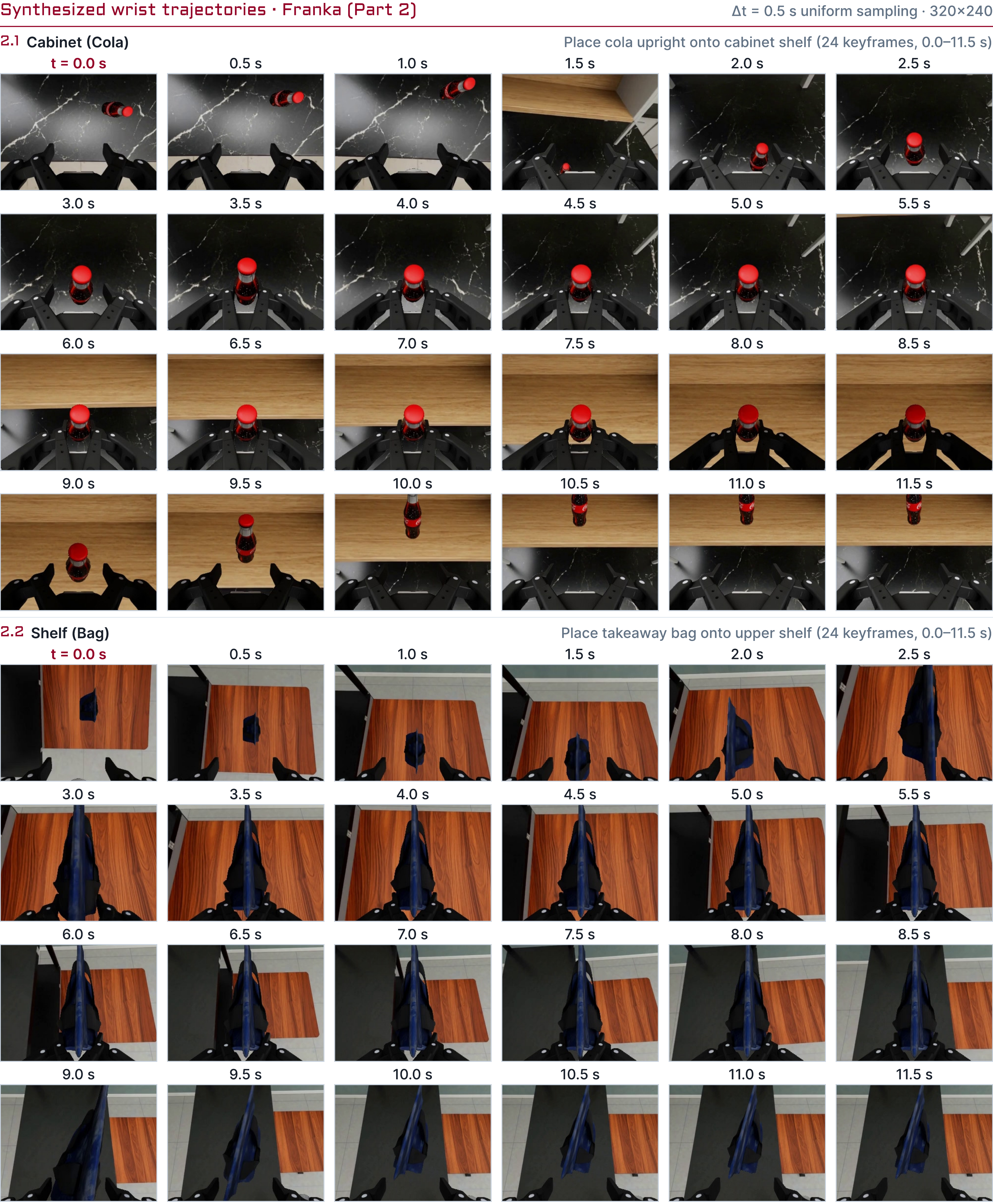}
\caption{\textbf{Synthesized wrist trajectories on simulated Franka: \textit{Cabinet (Cola)} and \textit{Shelf (Bag)}.} Synthesized wrist backgrounds maintain sharp shelf rims and occluded cabinet interiors throughout upright bottle placement and bag stowing.}
\label{fig:traj-sim-2}
\end{figure*}

Figs.~\ref{fig:traj-real-1}--\ref{fig:traj-sim-2} show synthesized wrist rollouts sampled every $0.5$\,s across all eight physical and simulated tasks.

\begin{table*}[!b]
\centering
\footnotesize
\setlength{\tabcolsep}{3pt}
\renewcommand{\arraystretch}{1.16}
\caption{\textbf{Zero-shot trajectory synthesis across single-view RGB-D and monocular RGB consumer captures with Mobile Franka.} Each robot-free capture is converted into a metric proxy scene with a docked Franka-Omron mobile manipulator.}
\label{tab:wild-generalization}
\newcommand{\tabswildbody}{
\toprule
\textbf{Wild Scene (Task)} & \textbf{Single-View Input} & \textbf{Interaction Type} & \textbf{IoU}\,$\uparrow$ & \textbf{1st-Batch PhysX} & \textbf{Accepted} \\
\midrule
Kitchen Sink (Bowl) & ScanNet++ RGB-D & Basin-to-dish pick-place & 0.825 & 10/10 (100\%) & 10/10 \\
Kitchen Corner (Cabinet) & ScanNet++ RGB-D & Revolute lower-door pull & 0.973 & 10/10 (100\%) & 10/10 \\
Laundry Room (Washer) & ScanNet++ RGB-D & Revolute porthole pull & 0.949 & 10/10 (100\%) & 10/10 \\
Office Desk (Mug) & ScanNet++ RGB-D & Handle pick-place in clutter & 0.916 & 8/10 (80\%) & 10/10 \\
\cmidrule[0.20pt]{1-6}
Filing Cabinet (Drawer) & Monocular RGB + Depth Pro~2 & Prismatic drawer pull & 0.964 & 10/10 (100\%) & 10/10 \\
Kitchen Stove (Drawer) & Monocular RGB + Depth Pro~2 & Prismatic drawer pull & 0.932 & 10/10 (100\%) & 10/10 \\
Toaster Oven (Door) & Monocular RGB + Depth Pro~2 & Revolute door closure \& retreat & 0.776 & 10/10 (100\%) & 10/10 \\
Kitchen Island (Pot Lid) & Monocular RGB + Depth Pro~2 & Knob lift \& towel place & 0.949 & 10/10 (100\%) & 10/10 \\
Dishwasher (Lower Rack) & Monocular RGB + Depth Pro~2 & Prismatic rack push-in & 0.752 & 9/10 (90\%) & 10/10 \\
Refrigerator (Freezer) & Monocular RGB + Depth Pro~2 & Prismatic drawer closure & 0.854 & 10/10 (100\%) & 10/10 \\
Coffee Desk (Vessel) & Monocular RGB + Depth Pro~2 & Vessel lift \& coffee-maker bypass & 0.893 & 10/10 (100\%) & 10/10 \\
Living Room (Metal Bowl) & Monocular RGB + Depth Pro~2 & Cluttered bowl relocation & 0.905 & 10/10 (100\%) & 10/10 \\
\specialrule{\lightrulewidth}{0.32ex}{0pt}
\rowcolor{ourshl}\multicolumn{1}{@{}>{\columncolor{ourshl}[0pt][\tabcolsep]}l}{\rule{0pt}{2.30ex}\textbf{Mean / Total (12 Scenes)}} & Consumer RGB-D \& RGB & Rigid \& articulated & 0.891 & \textbf{117/120 (97.5\%)} & \multicolumn{1}{>{\columncolor{ourshl}[\tabcolsep][0pt]}r@{}}{\textbf{120/120}} \\[0.30ex]
\specialrule{\heavyrulewidth}{0pt}{0pt}
}
{\setlength{\tabcolsep}{0pt}\sbox0{\begin{tabular}{@{}lllrrr@{}}\tabswildbody\end{tabular}}\setlength{\tabcolsep}{\dimexpr(\textwidth-\wd0)/10\relax}\begin{tabular}{@{}lllrrr@{}}\tabswildbody\end{tabular}}
\end{table*}

\section{In-the-Wild Generalization}
\label{sec:app-wild-generalization}

Beyond tabletop arms and our benchmark scenes, we further test whether \method{} generalizes to multi-view settings and broader in-the-wild scenes, and evaluate its viability on RGB-only image inputs.

\newpage

\subsection{Single-View RGB-D}
\label{sec:app-wild-rgbd}

\begin{figure*}[!p]
\centering
\includegraphics[width=\textwidth,height=0.92\textheight,keepaspectratio]{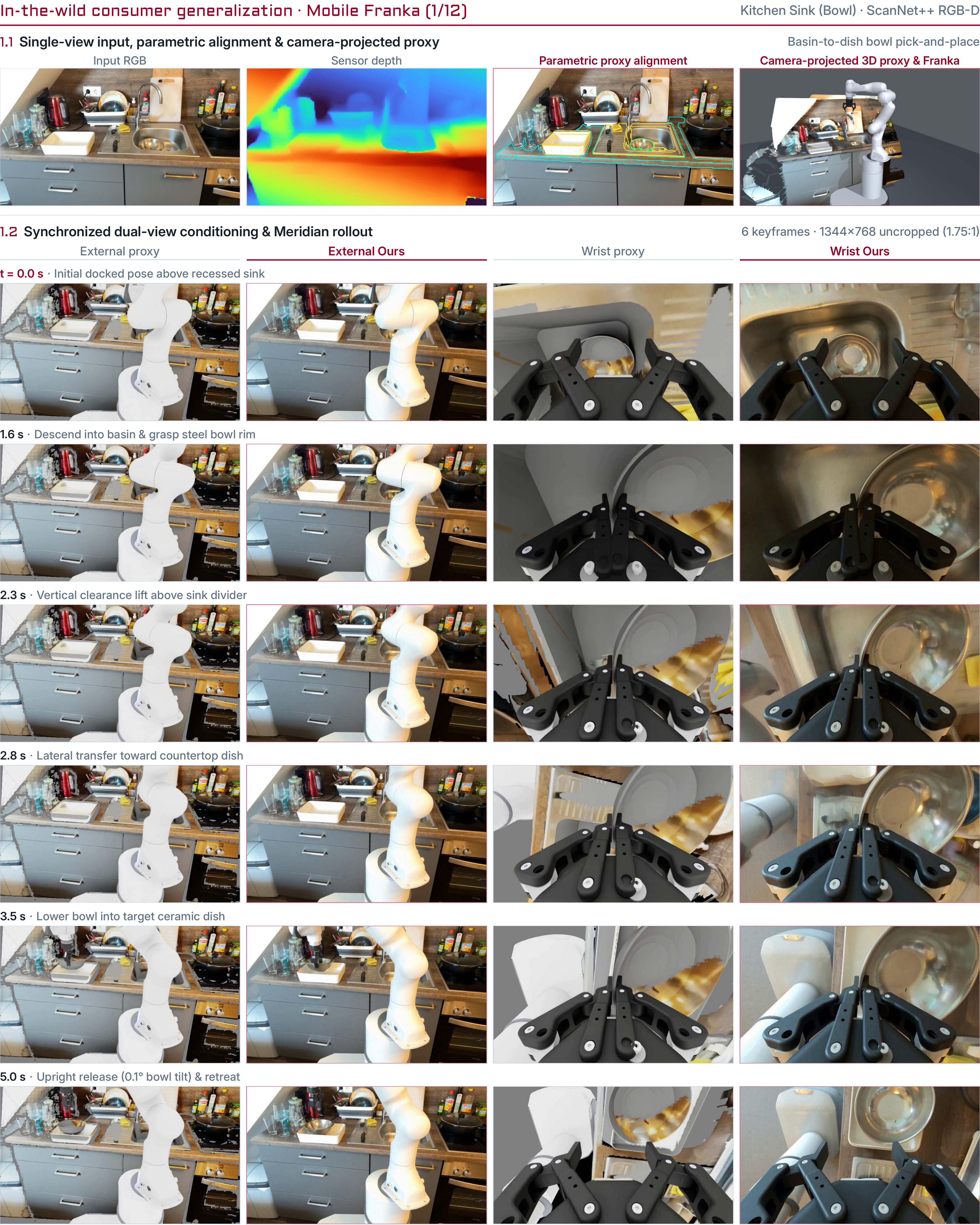}
\caption{\textbf{In-the-wild consumer generalization (1/12): \textit{Kitchen Sink (Bowl)}.} Parametric basin completion on a single ScanNet++ RGB-D frame enables collision-free bowl extraction and upright dish placement across synchronized external and wrist views.}
\label{fig:wild-01-sink}
\end{figure*}

\begin{figure*}[!p]
\centering
\includegraphics[width=\textwidth,height=0.92\textheight,keepaspectratio]{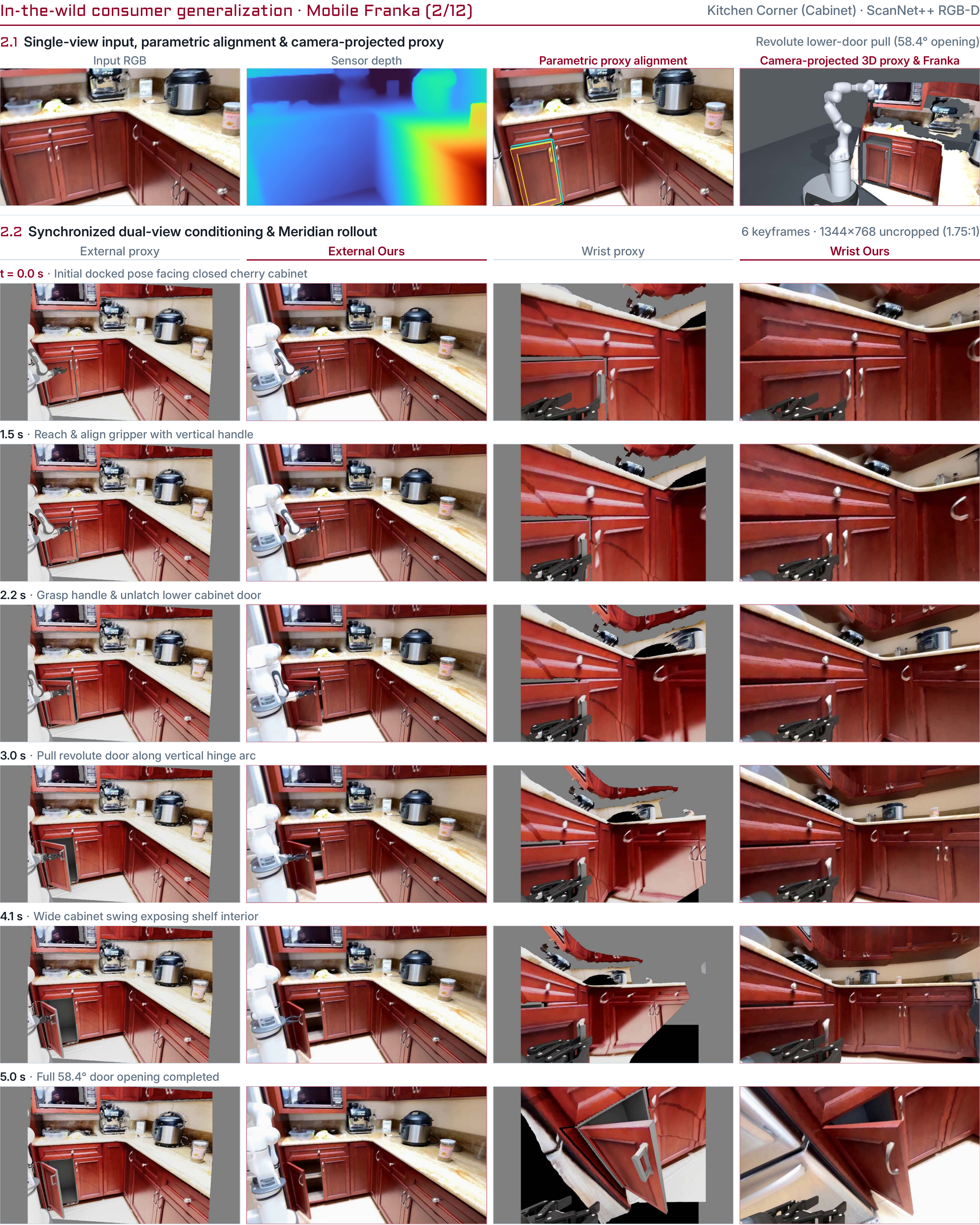}
\caption{\textbf{In-the-wild consumer generalization (2/12): \textit{Kitchen Corner (Cabinet)}.} Lower-hinge proxy geometry fitted from one ScanNet++ RGB-D capture supports wide revolute door opening and synthesizes plausible interior shelving in both views.}
\label{fig:wild-02-corner}
\end{figure*}

\begin{figure*}[!p]
\centering
\includegraphics[width=\textwidth,height=0.92\textheight,keepaspectratio]{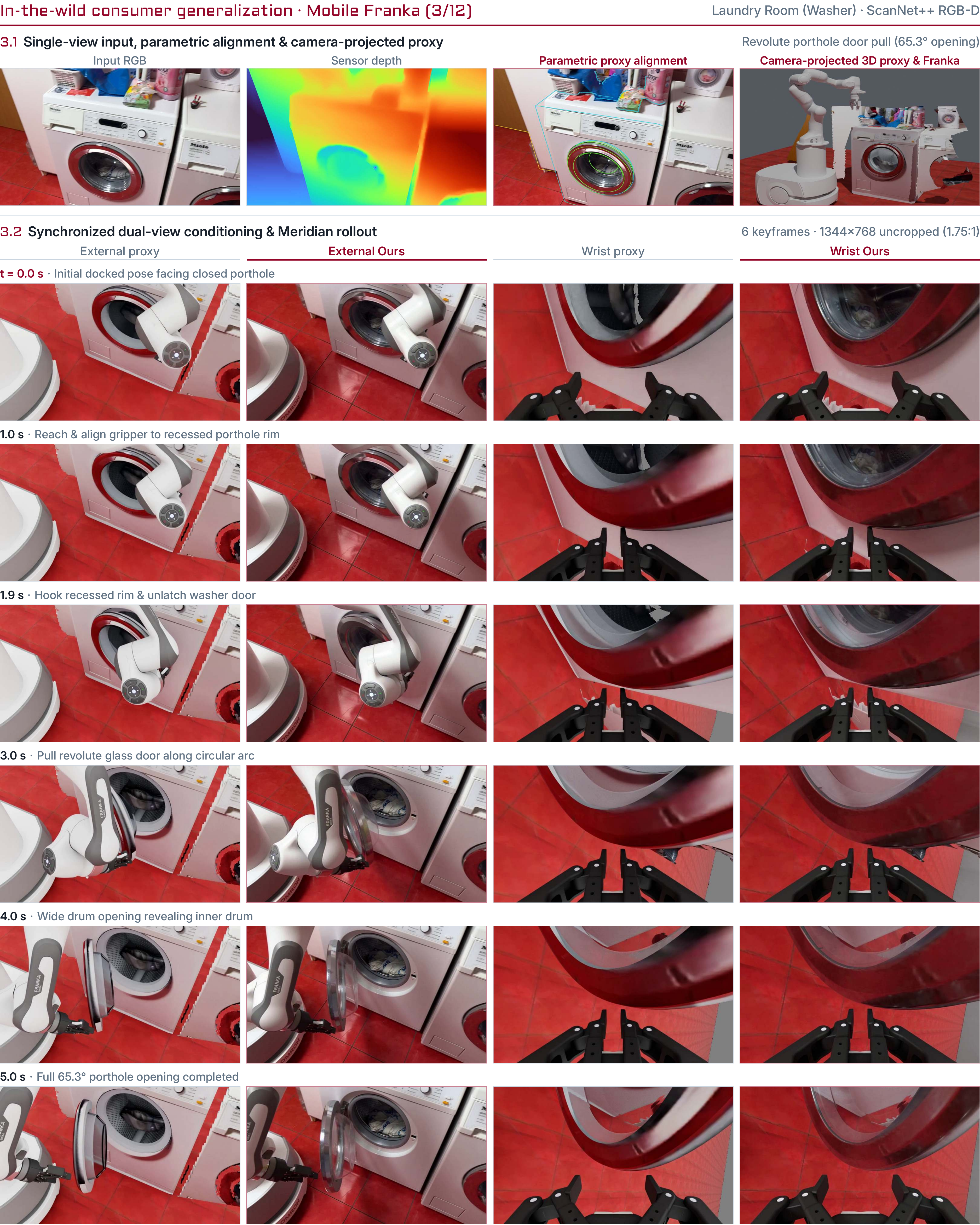}
\caption{\textbf{In-the-wild consumer generalization (3/12): \textit{Laundry Room (Washer)}.} Revolute porthole modeling from a single ScanNet++ RGB-D frame guides recessed-rim engagement and reveals a realistic drum interior under dual-view video synthesis.}
\label{fig:wild-03-washer}
\end{figure*}

\begin{figure*}[!p]
\centering
\includegraphics[width=\textwidth,height=0.92\textheight,keepaspectratio]{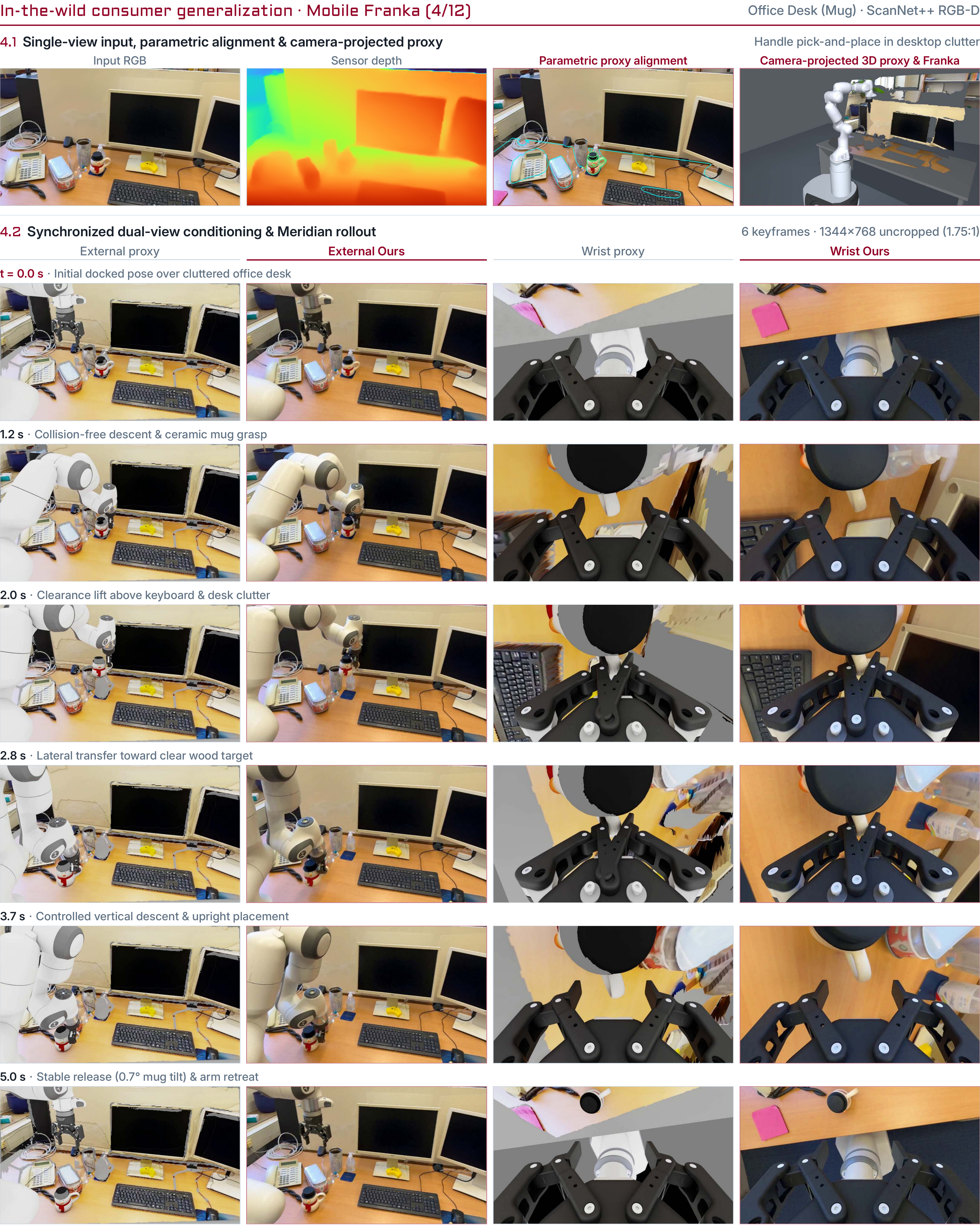}
\caption{\textbf{In-the-wild consumer generalization (4/12): \textit{Office Desk (Mug)}.} Desktop proxy construction from a single ScanNet++ RGB-D view enables handle grasping and upright ceramic mug relocation around keyboard and monitor clutter.}
\label{fig:wild-04-mug}
\end{figure*}

Across four robot-free ScanNet++~\cite{yeshwanth2023scannetpp} captures (Figs.~\ref{fig:wild-01-sink}--\ref{fig:wild-04-mug}; Table~\ref{tab:wild-generalization}, top), docking a Mobile Franka into each proxy scene achieves $0.916$ mean mask IoU and $40/40$ verified rollouts over 10 initial states per scene.

\subsection{Single-View RGB}
\label{sec:app-wild-rgb}

\begin{figure*}[!p]
\centering
\includegraphics[width=\textwidth,height=0.92\textheight,keepaspectratio]{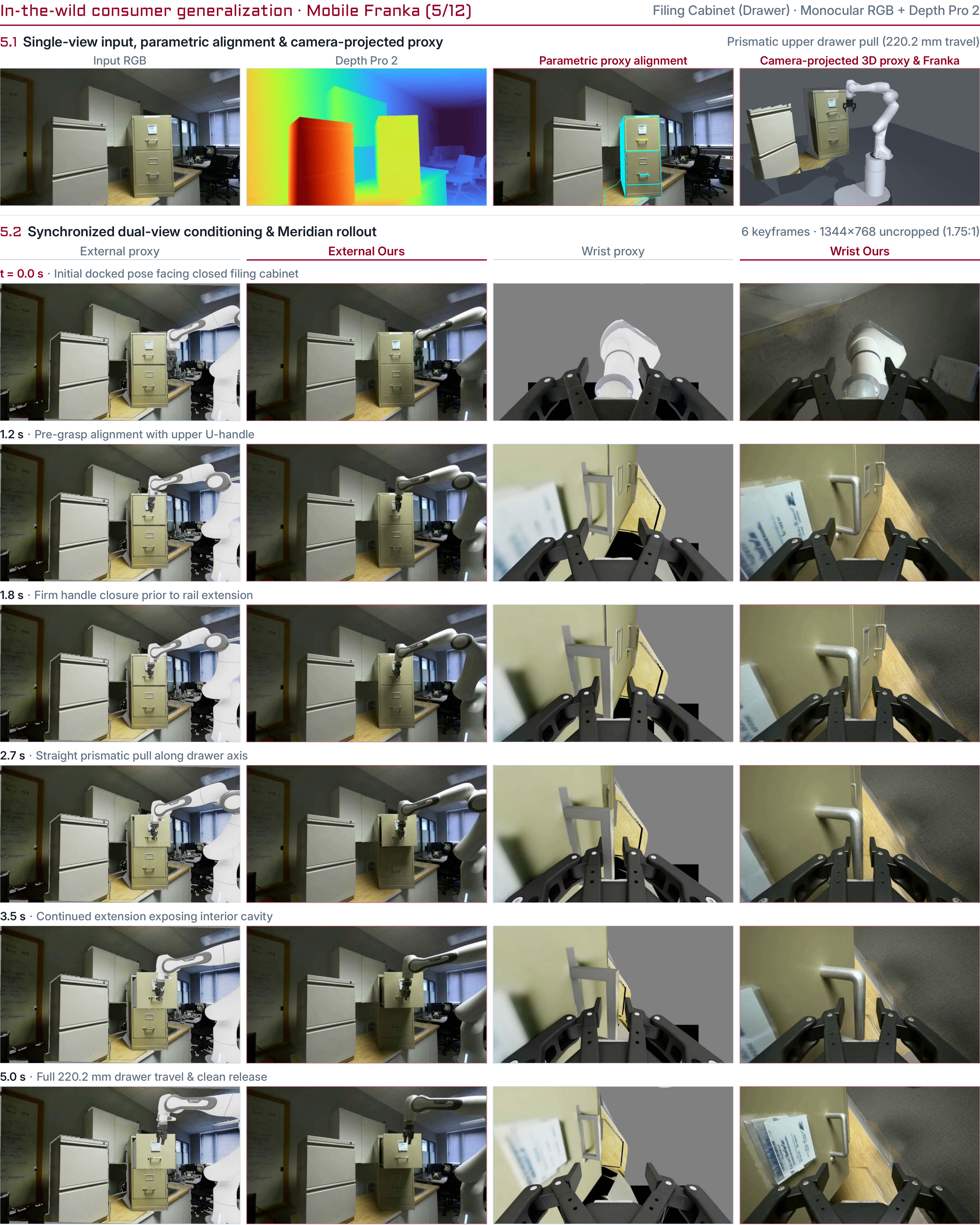}
\caption{\textbf{In-the-wild consumer generalization (5/12): \textit{Filing Cabinet (Drawer)}.} A monocular RGB photo paired with Depth Pro~2 metric depth recovers the upper prismatic rail and synthesizes clean interior cavity exposure during drawer pulling.}
\label{fig:wild-05-cabinet}
\end{figure*}

\begin{figure*}[!p]
\centering
\includegraphics[width=\textwidth,height=0.92\textheight,keepaspectratio]{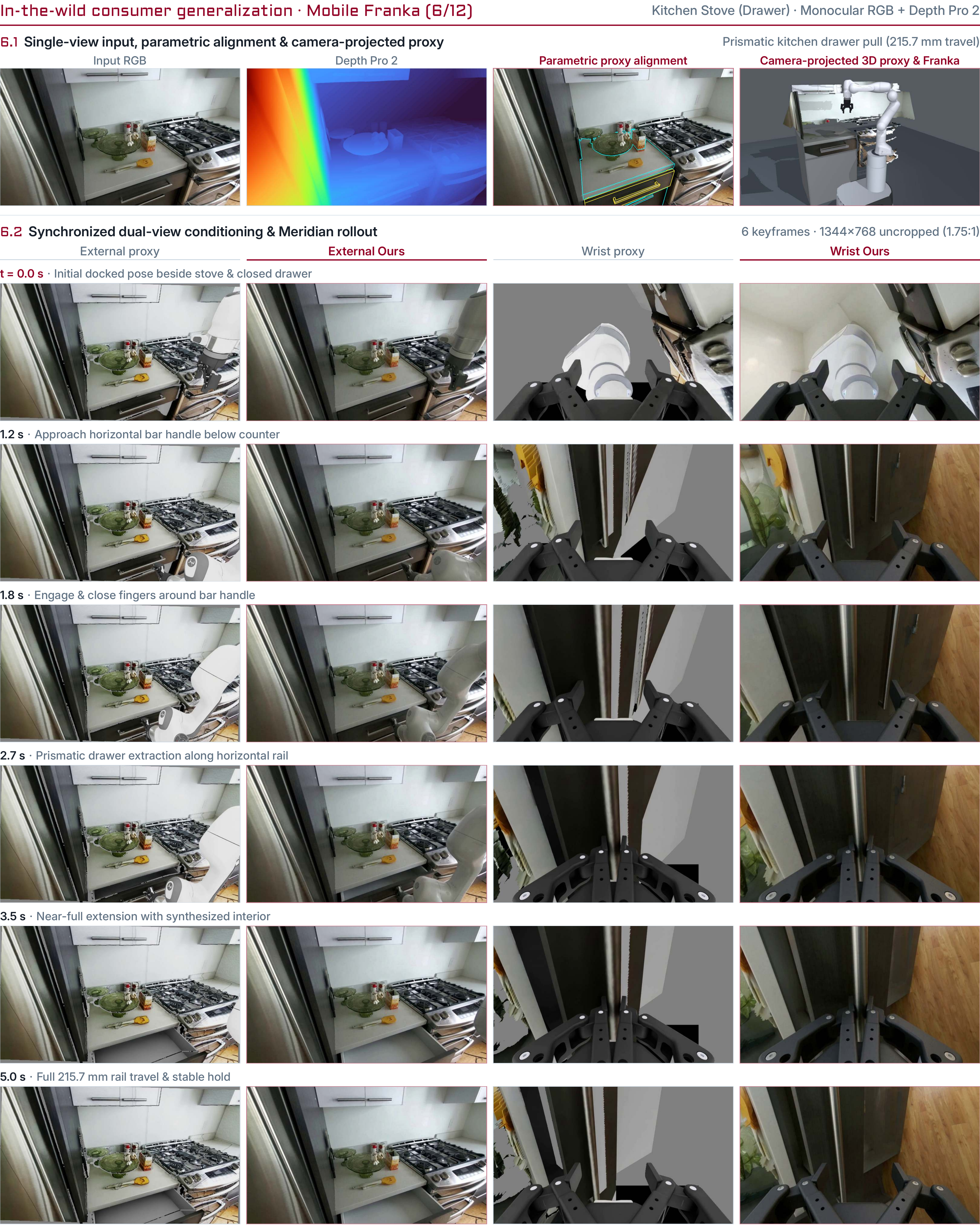}
\caption{\textbf{In-the-wild consumer generalization (6/12): \textit{Kitchen Stove (Drawer)}.} Monocular proxy fitting captures the under-counter drawer axis and completes occluded floor and cabinet-box surfaces consistently across external and wrist cameras.}
\label{fig:wild-06-stove}
\end{figure*}

\begin{figure*}[!p]
\centering
\includegraphics[width=\textwidth,height=0.92\textheight,keepaspectratio]{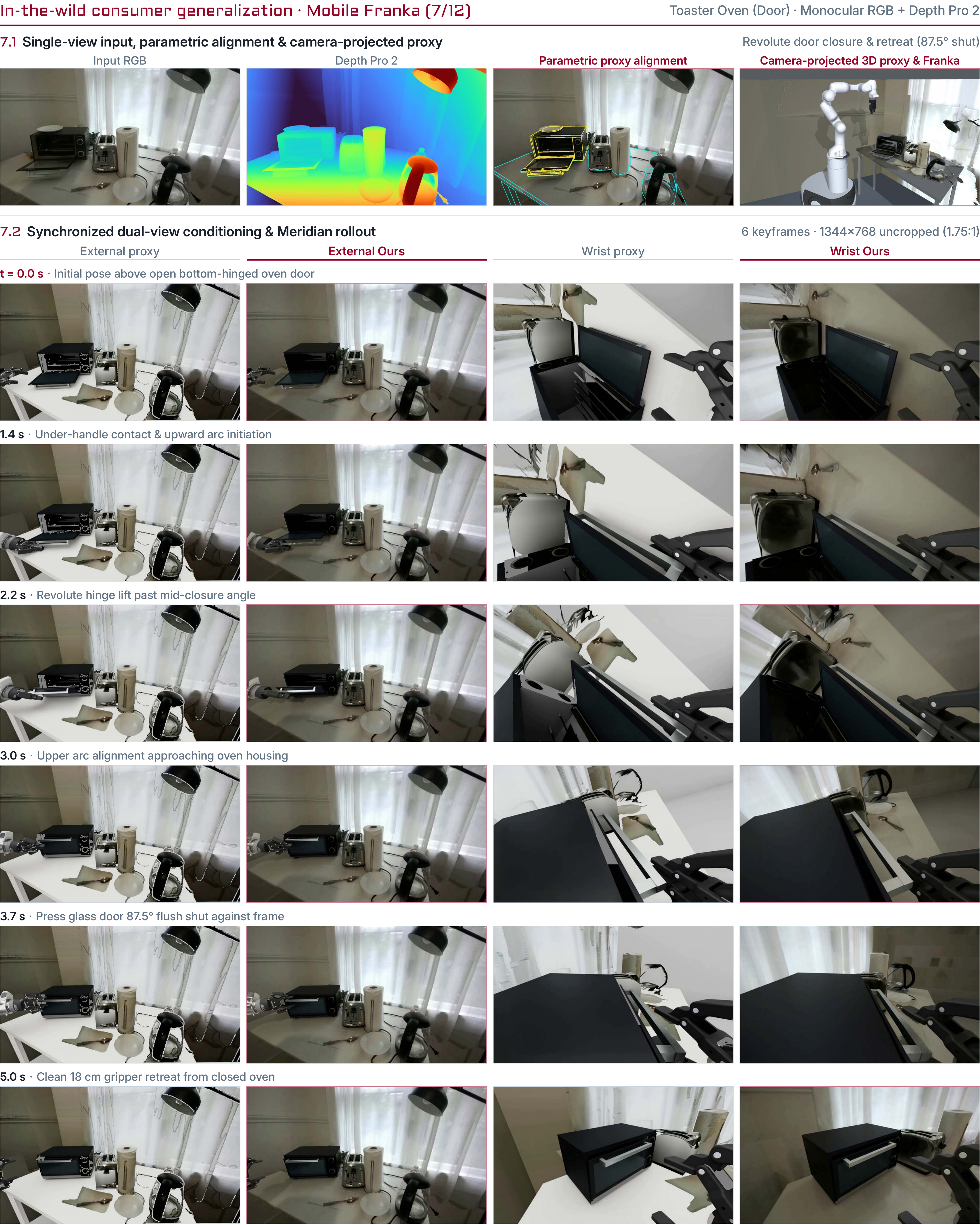}
\caption{\textbf{In-the-wild consumer generalization (7/12): \textit{Toaster Oven (Door)}.} Bottom-hinged door modeling from one RGB photo supports upward revolute closure until flush latching, followed by collision-free gripper retreat.}
\label{fig:wild-07-oven}
\end{figure*}

\begin{figure*}[!p]
\centering
\includegraphics[width=\textwidth,height=0.92\textheight,keepaspectratio]{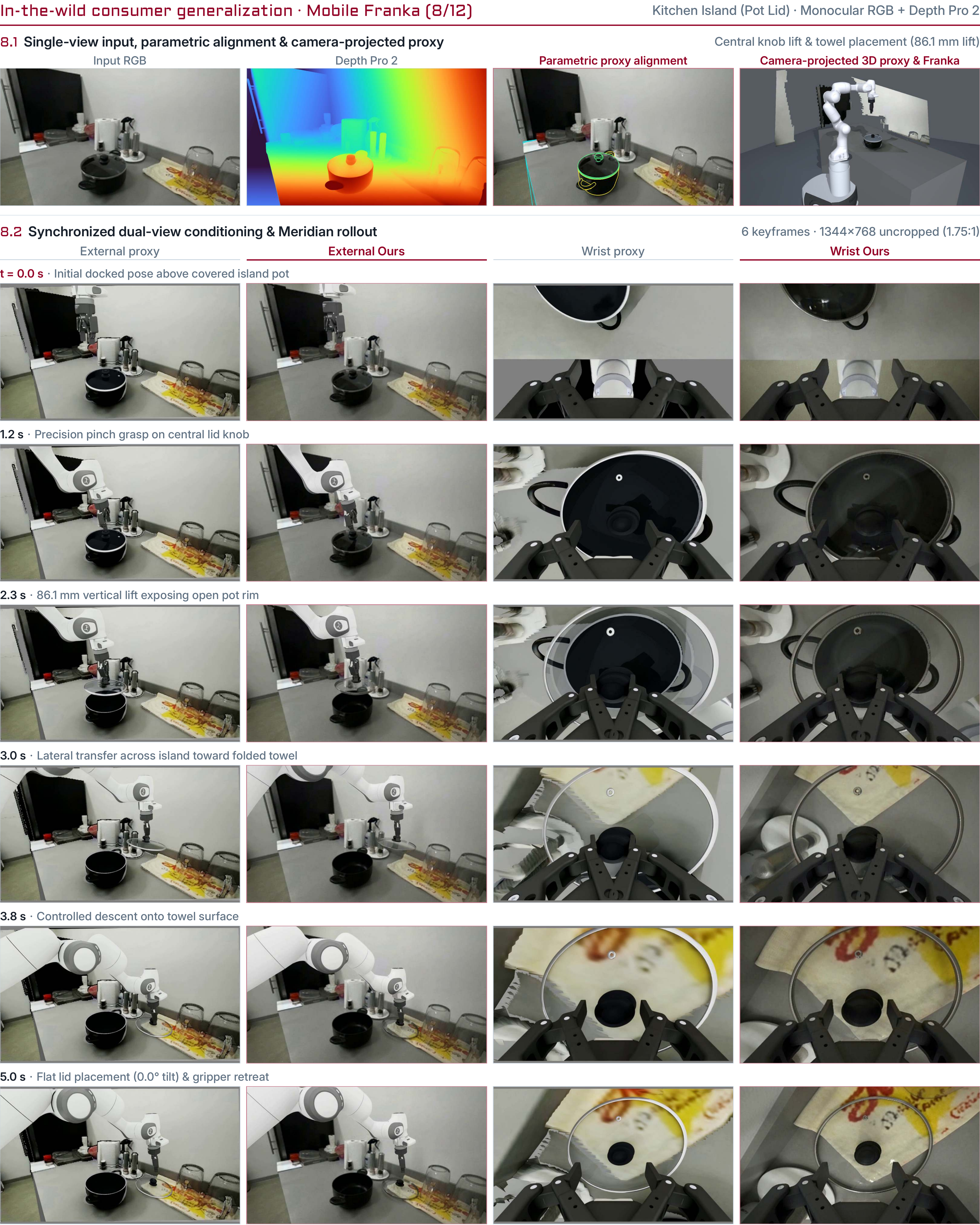}
\caption{\textbf{In-the-wild consumer generalization (8/12): \textit{Kitchen Island (Pot Lid)}.} Metric registration of the domed pot lid and central knob from one RGB capture enables vertical clearance lifting and flat placement onto the folded towel.}
\label{fig:wild-08-potlid}
\end{figure*}

\begin{figure*}[!p]
\centering
\includegraphics[width=\textwidth,height=0.92\textheight,keepaspectratio]{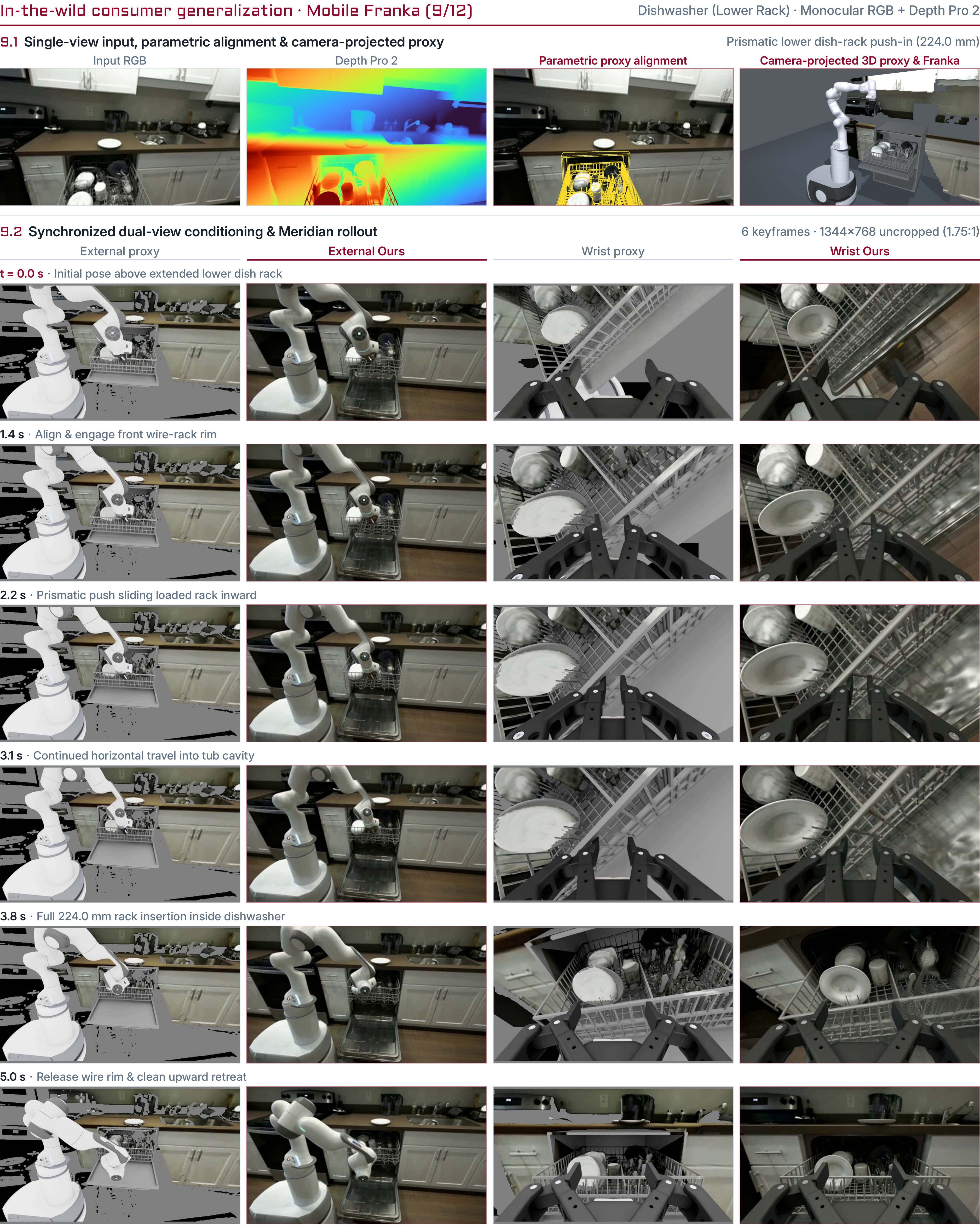}
\caption{\textbf{In-the-wild consumer generalization (9/12): \textit{Dishwasher (Lower Rack)}.} Prismatic wire-rack proxy fitting from one RGB photo guides horizontal insertion into the tub cavity while preserving dishware appearance across both views.}
\label{fig:wild-09-dishwasher}
\end{figure*}

\begin{figure*}[!p]
\centering
\includegraphics[width=\textwidth,height=0.92\textheight,keepaspectratio]{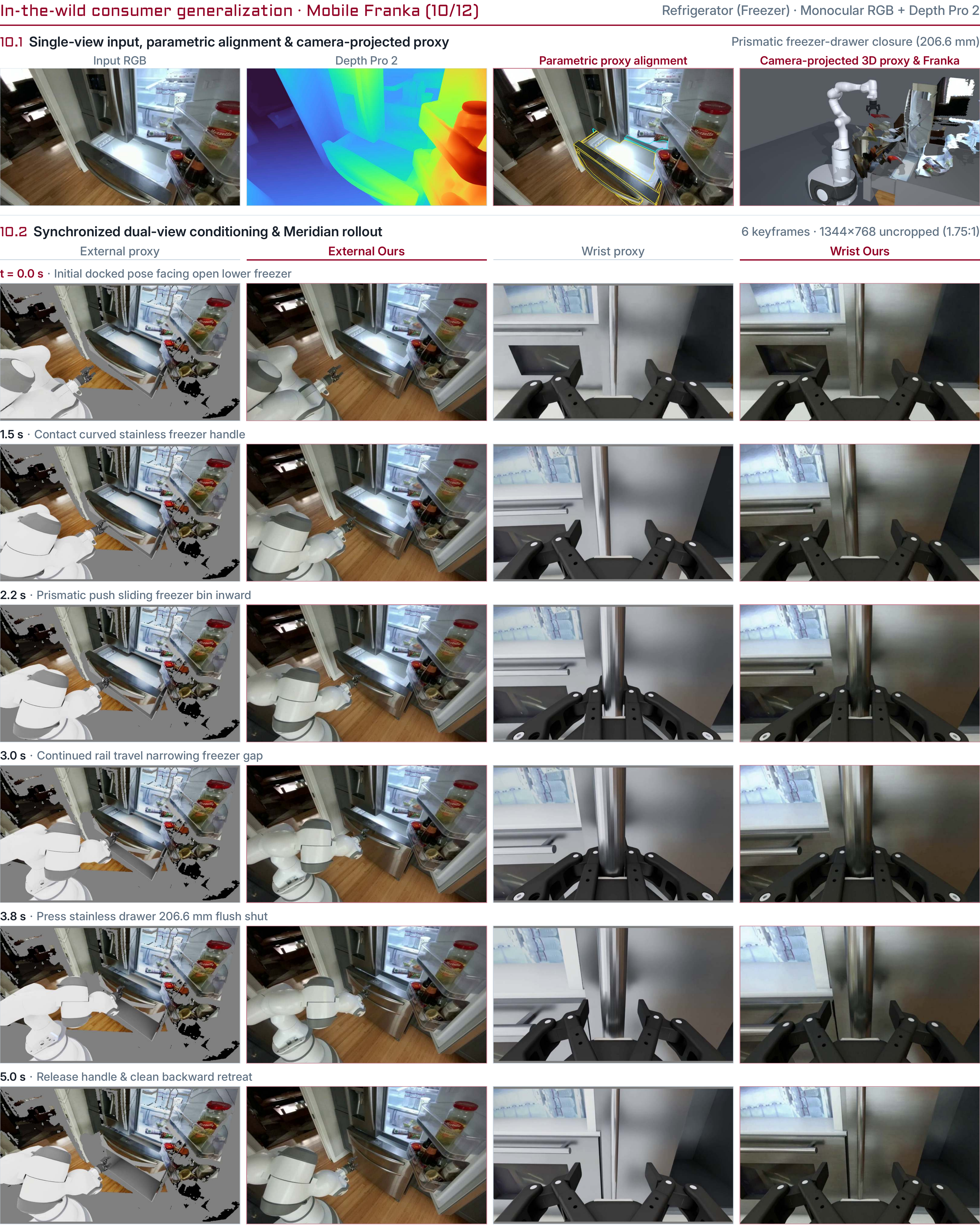}
\caption{\textbf{In-the-wild consumer generalization (10/12): \textit{Refrigerator (Freezer)}.} Lower freezer-rail reconstruction from a single RGB photo enables smooth prismatic drawer closure and backward arm retreat without appliance collision.}
\label{fig:wild-10-fridge}
\end{figure*}

\begin{figure*}[!p]
\centering
\includegraphics[width=\textwidth,height=0.92\textheight,keepaspectratio]{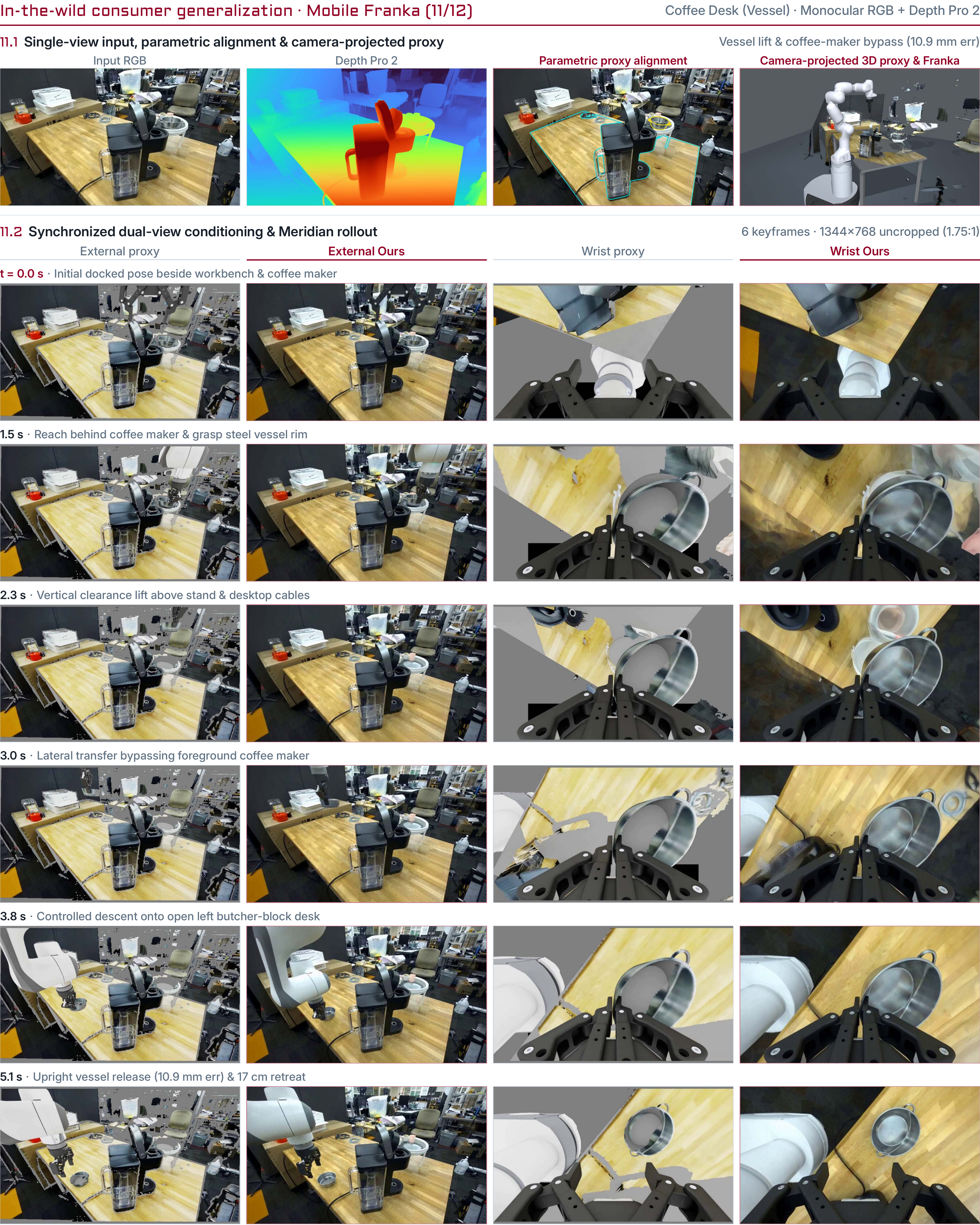}
\caption{\textbf{In-the-wild consumer generalization (11/12): \textit{Coffee Desk (Vessel)}.} Workbench and appliance proxy geometry recovered from one RGB photo guides collision-free vessel transfer around the foreground coffee maker.}
\label{fig:wild-11-coffee}
\end{figure*}

\begin{figure*}[!p]
\centering
\includegraphics[width=\textwidth,height=0.92\textheight,keepaspectratio]{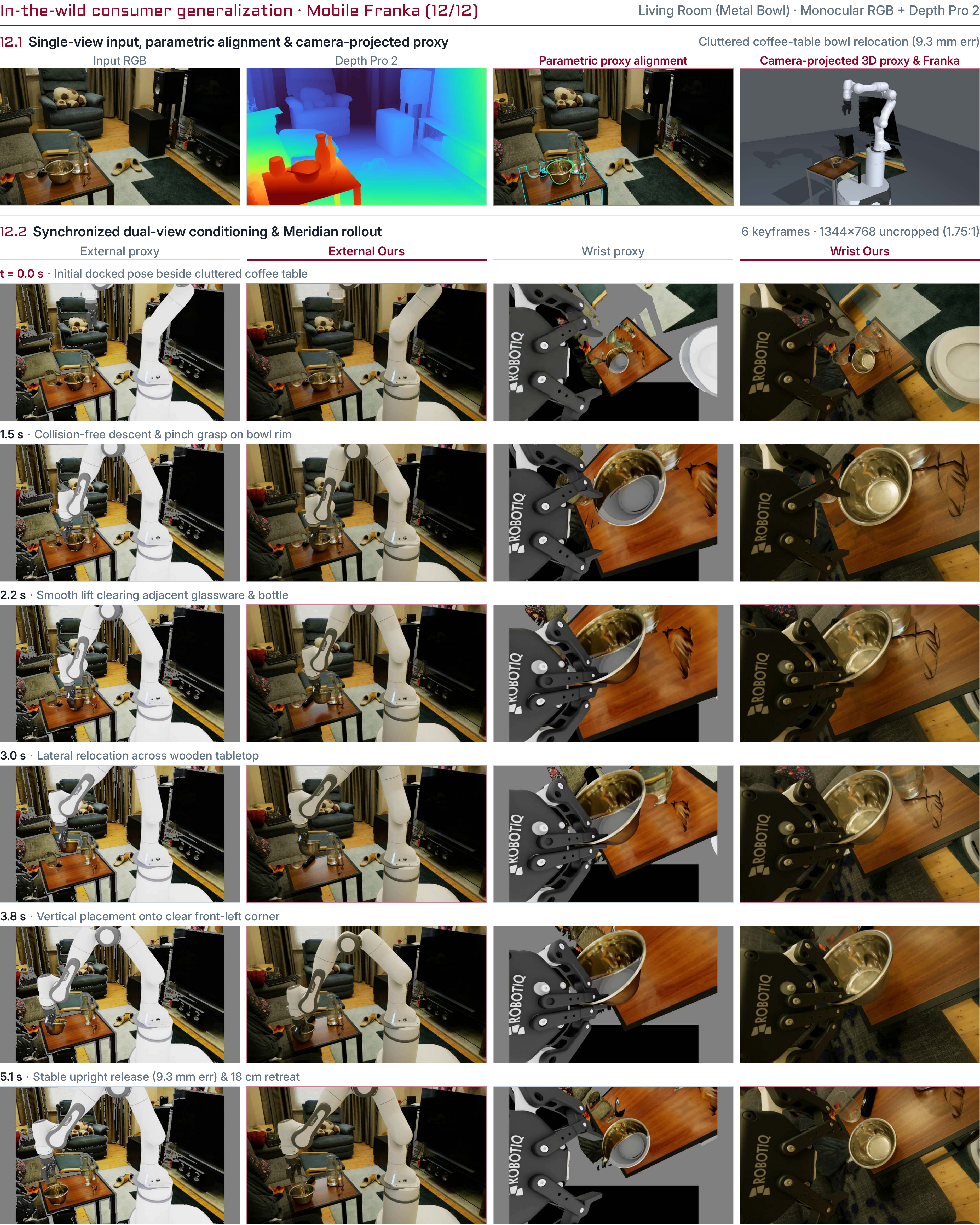}
\caption{\textbf{In-the-wild consumer generalization (12/12): \textit{Living Room (Metal Bowl)}.} Cluttered coffee-table proxy construction from a single RGB capture supports collision-free bowl relocation while maintaining surrounding room appearance.}
\label{fig:wild-12-bowl}
\end{figure*}

Casual monocular RGB photos paired with Depth Pro~2~\cite{hu2026depthpro2} metric depth across eight household scenes (Figs.~\ref{fig:wild-05-cabinet}--\ref{fig:wild-12-bowl}; Table~\ref{tab:wild-generalization}, bottom) reach $79/80$ ($98.8\%$) first-batch PhysX pass rate and $80/80$ verified rollouts without depth sensors.

\subsection{Video and Mobile Manipulation}
\label{sec:app-video-ext}

\begin{figure*}[!p]
\centering
\includegraphics[width=\textwidth,height=0.92\textheight,keepaspectratio]{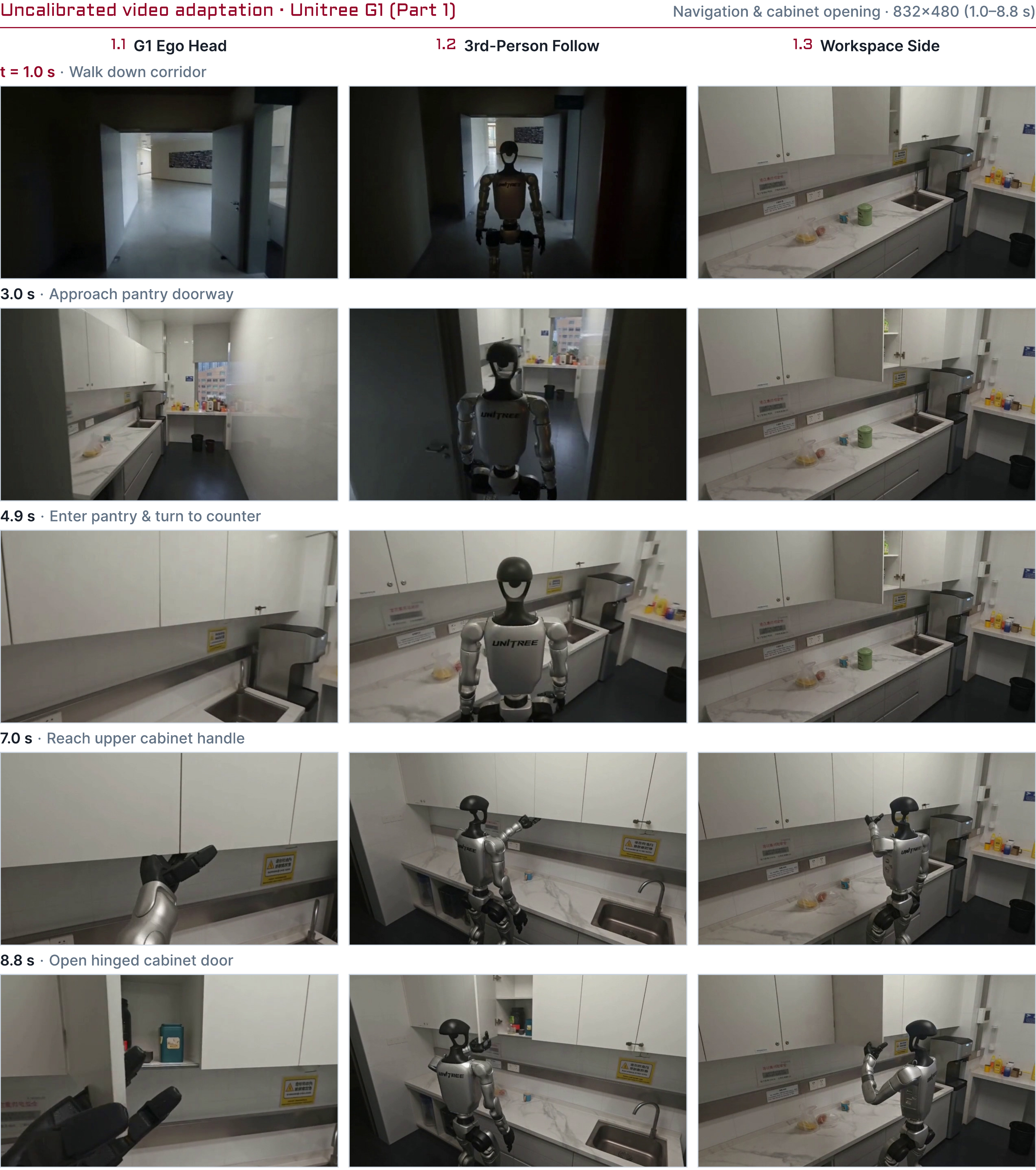}
\caption{\textbf{Uncalibrated video generalization (Part~1: Navigation and cabinet opening).} Reconstructed from a handheld pantry video, the articulated proxy guides a Unitree~G1 through navigation and cabinet opening across synchronized ego and third-person views.}
\label{fig:g1-pantry-part1}
\end{figure*}

\begin{figure*}[!p]
\centering
\includegraphics[width=\textwidth,height=0.92\textheight,keepaspectratio]{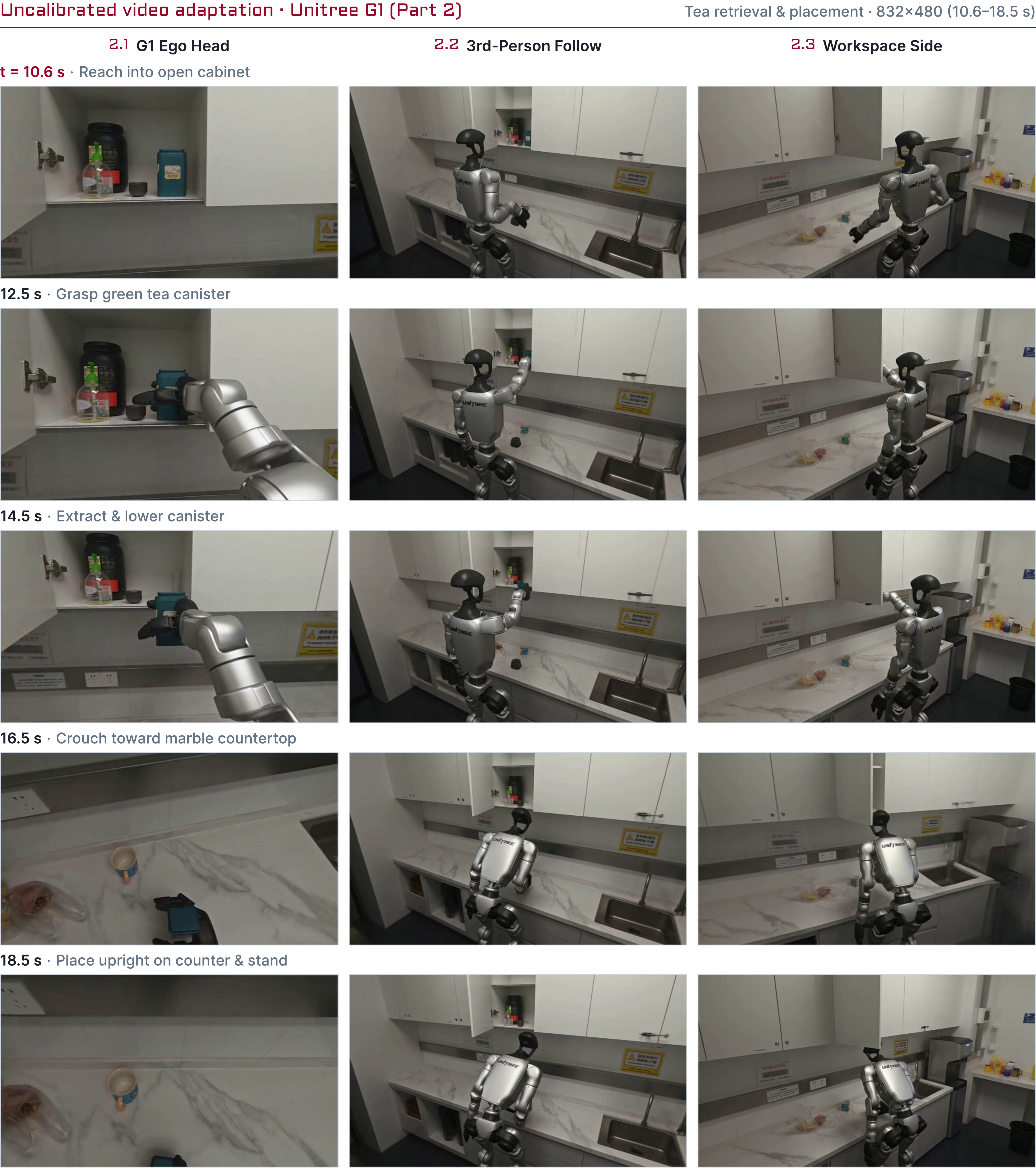}
\caption{\textbf{Uncalibrated video generalization (Part~2: Tea retrieval and countertop placement).} Continuing the whole-body rollout across all three views, the robot extracts the green tea canister with its right Dex3 hand and places it upright onto the marble counter.}
\label{fig:g1-pantry-part2}
\end{figure*}

An uncalibrated pantry video yields a metric articulated proxy of the corridor and cabinet.
On this proxy, we plan a 20\,s trajectory for a 43-DoF Unitree~G1 humanoid (dual Dex3 hands) that chains navigation, left-hand cabinet opening, right-hand tea-canister retrieval, and countertop placement.
Conditioned on walkthrough keyframes and $832{\times}480$ proxy renders, Meridian generates geometry-consistent egocentric and third-person views (Figs.~\ref{fig:g1-pantry-part1}--\ref{fig:g1-pantry-part2}).

\clearpage

\end{document}